\documentclass[11pt]{article}

\usepackage[preprint]{acl}

\usepackage{times}
\usepackage{latexsym}

\usepackage[T1]{fontenc}

\usepackage[utf8]{inputenc}

\usepackage{microtype}

\usepackage{inconsolata}

\usepackage{graphicx}

\usepackage{amsmath,amssymb,booktabs,multirow,tikz}

\title{Trust, Override, or Refine?\\Rethinking Actor--Verifier Collaboration for GUI Grounding}

\usepackage{latexml}
\iflatexml
\author{Qian Zha\\ Jilin University\\ \texttt{chaqian9923@mails.jlu.edu.cn}
\And
Jiaxing Zhao\\ Jilin University\\ \texttt{zhaojx9921@mails.jlu.edu.cn}
\And
Hanwen Wang\\ Jilin University\\ \texttt{wanghanwen@jlu.edu.cn}
\And
Shaoteng Liu\\ Northwestern Polytechnical University\\ \texttt{liushaoteng@live.com}
\And
Yuzhen Lei\\ Jilin University\\ \texttt{leiyz25@mails.jlu.edu.cn}
\And
Shuangxue Liu\\ Jilin University\\ \texttt{sxliu25@mails.jlu.edu.cn}
\And
Hongbin Xie\\ Peking University\\ \texttt{12131108@mail.sustech.edu.cn}\\ Corresponding author
\And
Xuan Song\\ Jilin University\\ \texttt{songxuan@jlu.edu.cn}\\ Corresponding author}
\else
\author{Qian Zha$^{1}$, Jiaxing Zhao$^{1}$, Hanwen Wang$^{1}$, Shaoteng Liu$^{3}$,\\
\bfseries Yuzhen Lei$^{1}$, Shuangxue Liu$^{1}$, Hongbin Xie$^{2,*}$, Xuan Song$^{1,*}$\\[3pt]
{\normalfont\small $^{1}$Jilin University \quad $^{2}$Peking University \quad $^{3}$Northwestern Polytechnical University}\\[2pt]
{\normalfont\footnotesize\ttfamily \{zhaojx9921,chaqian9923,leiyz25,sxliu25\}@mails.jlu.edu.cn \quad \{wanghanwen,songxuan\}@jlu.edu.cn}\\
{\normalfont\footnotesize\ttfamily 12131108@mail.sustech.edu.cn \quad liushaoteng@live.com}\quad {\normalfont\small $^{*}$Corresponding authors.}}
\fi

\begin{document}
\maketitle

\begin{abstract}
When should a graphical user interface (GUI) agent change its click after verification? A verifier can promote the intended control, move a correct click to a distractor, or rank a set of proposals that all miss the target. On 600 ScreenSpot-Pro instructions, reranking fixes 42 errors and introduces 26. In 310 of the 350 cases where both predictions fail, none of the initial proposals reaches the target. We introduce \textsc{Tor} (\textbf{T}rust, \textbf{O}verride, or \textbf{R}efine), a training-free policy that separates the decision to search from the decision to replace a click. A low top verifier score triggers a search at multiple scales. Otherwise, a challenger must outscore the original click at its exact location by a fixed margin. Across eight actors and four desktop benchmarks, \textsc{Tor} improves mean accuracy from 32.02\% with verifier reranking to 35.11\%, with gains for every actor. It searches on 26.45\% of predictions. On these inputs, search raises candidate coverage from 9.89\% to 30.90\% and accuracy from 5.70\% to 19.16\%. A separate replay with equal search budgets shows that selecting which inputs to refine contributes 1.02 percentage points over uniform sampling.
\end{abstract}

\begin{figure*}[t]
\centering
\includegraphics[width=\textwidth]{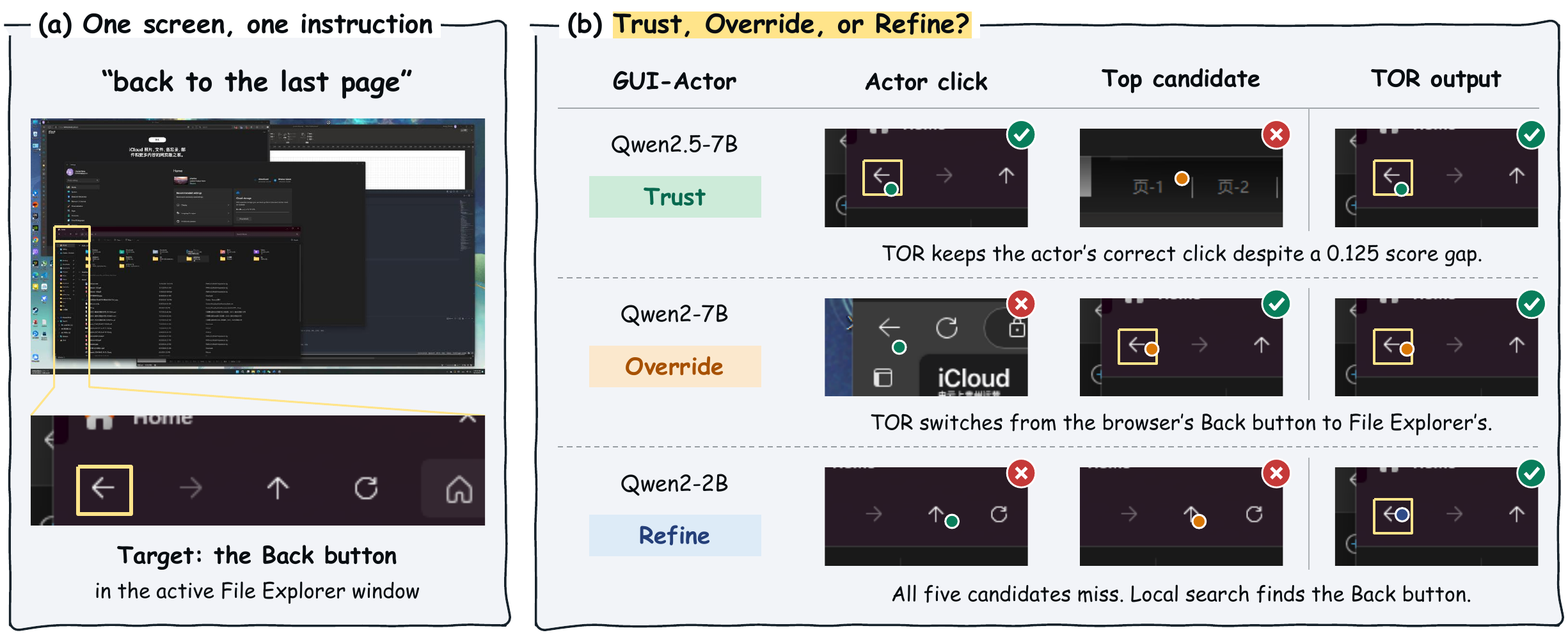}
\caption{Three GUI-Actor models on one instruction. \textsc{Tor} preserves a correct click, switches windows, or searches when all proposals miss. Yellow boxes mark the target.}
\label{fig:tor-motivation}
\end{figure*}

\section{Introduction}

A user asks a desktop agent to go ``back to the last page.'' Both the foreground file manager and a browser behind it have a Back button. A click on either arrow looks plausible in isolation. Only one acts on the window the user is addressing. The difficulty for an agent that has already proposed a click is deciding what additional visual evidence would justify changing its mind.

Figure~\ref{fig:tor-motivation} shows three predictions for this instruction on the same screen. One actor has already found the right button, but a verifier gives a competing proposal a slightly higher score. Following that preference would introduce an error. A second actor clicks the browser's Back button, and the verifier identifies the file manager's button among the alternatives. Here, replacing the click fixes the error. A third actor misses the target with all five proposals. Even a perfect ranking of those five locations would fail. The useful next step is to look again.

This distinction matters as GUI agents increasingly separate proposing actions from checking them. A grounding model can generate several plausible locations from attention peaks or repeated coordinate predictions. A verifier then scores the correspondence between each location and the instruction \citep{actor,gaia}. Choosing the highest score is appealing because it converts a difficult localization problem into a comparison among a few points. Yet the comparison has two limits. The original click can be absent from the ranked set, and a verifier may favor a visually plausible distractor \citep{cw}. The set itself can also omit the target, especially on high-resolution screens with small controls or overlapping windows \citep{pro,wdg}.

We study these limits by following individual clicks through verification. On 600 ScreenSpot-Pro examples, replacing the original prediction with the verifier's first choice produces 42 corrections and 26 new errors. These 16 net corrections hide a reversal. When the two scores are close, replacement loses accuracy. When the best proposal has a substantial lead, replacement helps. A different pattern emerges when we ask whether any proposed point reaches the target. The candidate miss rate falls from 90.9\% in the lowest top-score group to 10.0\% in the highest. A relative preference between points and the absolute support for a candidate set thus answer different empirical questions.

These observations motivate \textsc{Tor}, a policy for a frozen actor and verifier. Its first question is whether the current set contains a plausible answer. If even the top proposal scores poorly, the actor inspects a local crop, adapts a second crop to the spread of promising locations, and revisits the full screen at another resolution. The full-screen view allows recovery when the initial crop focused on the wrong window. Given a well-supported proposal, the second question is whether it improves enough on the original click to warrant a switch. The verifier scores the actor's exact click, and the policy requires a margin before replacing it. This preserves an explicit role for the original prediction even when the actor generates a different set of alternatives.

The two decisions also require different evaluations. A method can correct many mistakes while discarding nearly as many good clicks. Likewise, increased search can improve accuracy even if the agent selects inputs uniformly at random. We therefore count both directions of change and replay the same search procedure on different selections of inputs. Holding the number of searches fixed lets us measure whether the score identifies cases that benefit from a second look.

\paragraph{Contributions.}
First, we distinguish harmful replacement from missing candidates using paired predictions and candidate coverage. This separates failures that a better ranking could address from those that require additional locations.

Second, we show how a single verifier can support a three-action policy through a test of candidate quality followed by a margin test against the original click. We derive an equivalent switching cost, bound the effect of score perturbations on each action, and characterize when selective search can outperform a uniform allocation.

Third, we evaluate eight actors on four benchmarks, using each actor's own proposals throughout. The resulting 129,520 predictions show a mean gain of 3.09 percentage points over verifier reranking. On a matched comparison of four external actors, \textsc{Tor} corrects 764 errors while introducing 163, and preserves 431 more correct clicks than UI-Zoomer. At a fixed search budget, it also outperforms random allocation for all eight actors.

\section{Related Work}

\paragraph{From instructions to screen locations.}
Visual GUI agents must resolve expressions such as ``the second tab'' or ``the Back button in the active window'' into a location a user could click. SeeClick studies how grounding pretraining transfers to downstream GUI tasks \citep{seeclick}. UGround pairs interface elements with referring expressions at scale \citep{uground}, and OS-Atlas builds cross-platform supervision for action models \citep{atlas}. ShowUI reduces the visual computation needed to process a screenshot by exploiting redundancy among interface patches \citep{show}. GUI-G$^2$ assigns graded spatial rewards around target elements during training \citep{g2}. These approaches improve the predictions available to an agent. We study what an agent can do with those predictions after training.

Coordinate-generating actors can propose different locations across samples. GUI-Actor aligns an action token with visual patches, exposing multiple regions in one pass \citep{actor}. We score both types of proposals in screen coordinates and retain each actor's own candidates.

\paragraph{Verifying and revising a click.}
GUI-Actor reranks proposed regions with a grounding verifier \citep{actor}. GAIA improves an action critic through successive rounds of training \citep{gaia}. \citet{cw} show how distractors can attract high scores. We require a margin over the actor's exact click before switching and separately test whether any proposal has enough support.

\paragraph{Search over views and hypotheses.}
GUI-RC aggregates repeated predictions through a spatial voting grid \citep{rc}. RegionFocus explores image regions and provides visual landmarks to help an agent compare candidates \citep{rf}. UI-Zoomer combines agreement among samples with token confidence to trigger zooming, then uses positional variation and box extent to choose a crop size \citep{zoom}. Our search uses the verifier's best initial score to decide whether to acquire new views. Once search begins, the locations of the top local points determine how tightly to crop. This distinction lets us use the same rule with actors that expose attention maps and actors that generate coordinates.

PACE compares a current click with a zoomed prediction \citep{pace}. AdaGround adapts the zoom to estimated target size \citep{adaground}. MHVF verifies multiple spatial hypotheses to guide search \citep{mhvf}. We ask which inputs warrant another view before acquiring it.

\begin{figure*}[t]
\centering
\includegraphics[width=\textwidth]{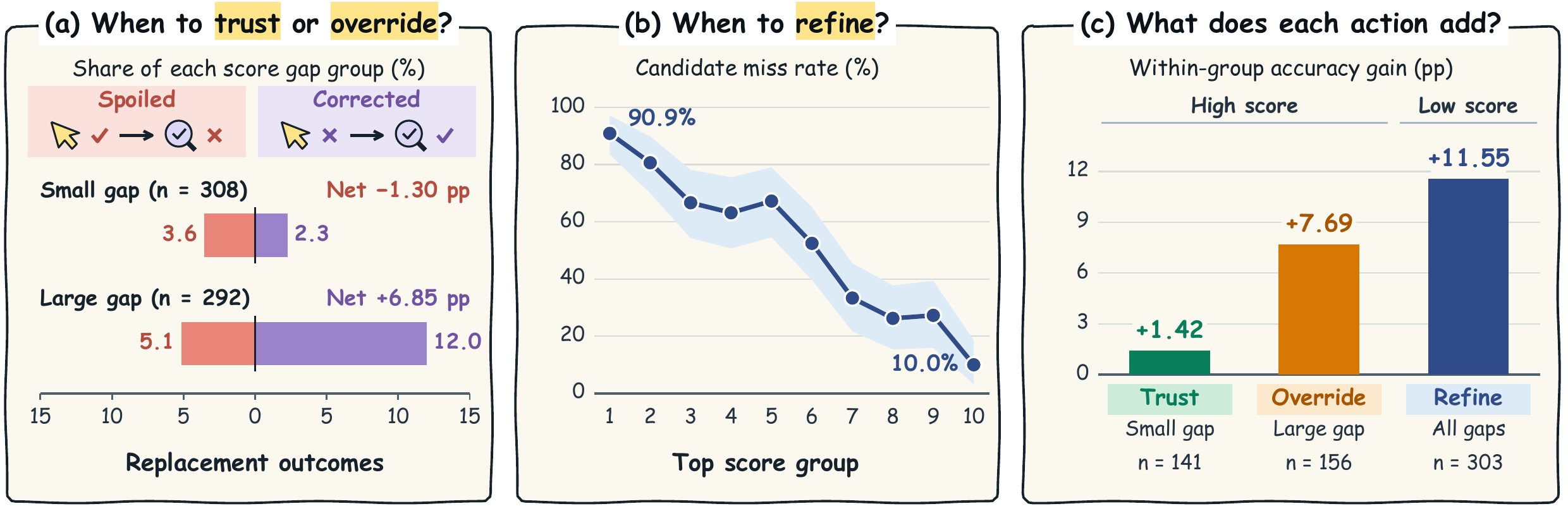}
\caption{ScreenSpot-Pro (600 examples). (a) Replacement outcomes by score gap. (b) Candidate miss rate by top score with 95\% bootstrap intervals clustered by screenshot. (c) Within-group gains for the splits in Figure~\ref{fig:dev600-tree}.}
\label{fig:dev600-evidence}
\end{figure*}

\paragraph{Allocating computation.}
Deferral and model routing select inputs for an expert or a more expensive model \citep{defer,routellm}. We test whether a single score can allocate both extra views and calls to another model at matched budgets.

\section{Preliminary Study}
\label{sec:study}
We examine 600 examples from ScreenSpot-Pro \citep{pro} using GUI-Actor-2B (Qwen2) and GUI-Actor-Verifier-2B. For each instruction, we compare the original click with the verifier's highest-ranked proposal. We use target boxes only to evaluate the resulting clicks and candidate coverage.

\paragraph{When does replacement help?}
The actor and reranker are both correct on 182 examples and both wrong on 350. The remaining 68 determine the net effect of replacement. We divide examples at the median score gap between the best proposal and the original click (Figure~\ref{fig:dev600-evidence}a). In the smaller-gap group, replacement fixes 7 errors but introduces 11, a loss of 1.30 percentage points (pp). In the larger-gap group, it fixes 35 and introduces 15, a gain of 6.85 pp. A policy that always accepts the top proposal incurs both kinds of changes.

\paragraph{When is the candidate set insufficient?}
For 310 of the 350 joint failures, none of the initial proposals hits the target. To check whether this failure is predictable before seeing the answer, we group all 600 examples by the top verifier score. The fraction with no correct candidate falls from 90.9\% in the lowest score group to 10.0\% in the highest (Figure~\ref{fig:dev600-evidence}b). The trend suggests using the top score to allocate search.

\begin{figure*}[t]
\centering
\includegraphics[width=\textwidth]{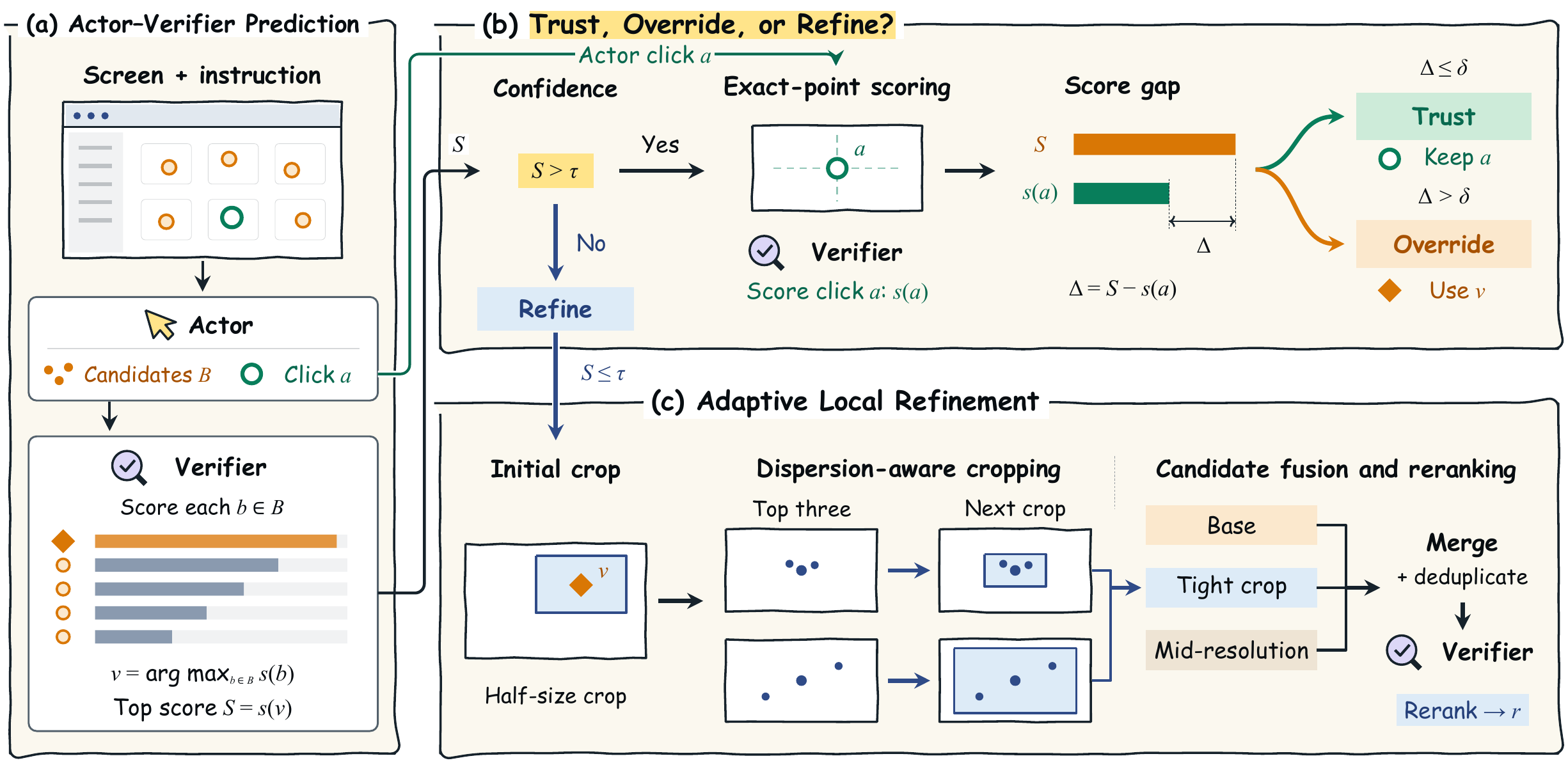}
\caption{\textsc{Tor} searches locally if $S\leq\tau$. Otherwise it replaces the actor's click $a$ only if $S-s(a)>\delta$.}
\label{fig:tor-framework}
\end{figure*}

\paragraph{Do the signals complement each other?}
We split examples at the median top score and apply the median gap split within the high-score group, using both medians computed over all 600 examples. Among high-scoring examples, retaining the original click gains 1.42 pp over replacement for small gaps, whereas replacement gains 7.69 pp for large gaps. Among low-scoring examples, reranking an expanded pool gains 11.55 pp over reranking the initial pool (Figure~\ref{fig:dev600-evidence}c). The comparisons have different reference actions and cannot be added. These descriptive splits motivate the decision order. Section~\ref{sec:method} specifies the operating thresholds.

\section{Method}
\label{sec:method}

Given a screenshot $I$ and instruction $q$, a frozen actor produces an original click $a$ and a set $B$ of up to five distinct proposals. We extract attention peaks for GUI-Actor and sample coordinates for the other actors. All points lie in $[0,1]^2$ relative to the original screen. In particular, $a$ need not belong to $B$. Figure~\ref{fig:tor-framework} shows how \textsc{Tor} uses a frozen point verifier to choose a single output. An empty $B$ leaves the original prediction unchanged. We count invalid original predictions as failures and exclude them from routing.

\subsection{Two comparisons from one verifier}

For a point $p$, the verifier sees the instruction and a marked crop of the original screen, denoted by $x_p$. Let $\ell_t(x_p)$ be the logit for token $t$. The default verifier uses the single-token labels True and False, so the score has an exact log-ratio interpretation
\begin{equation}
\begin{aligned}
s(p) &= \ell_{\mathrm{True}}(x_p)-\ell_{\mathrm{False}}(x_p)\\
     &= \log \frac{P_\theta(\mathrm{True}\mid x_p)}
                       {P_\theta(\mathrm{False}\mid x_p)} .
\end{aligned}
\label{eq:tor-logit}
\end{equation}
The softmax normalizer cancels. This ratio measures the model's preference between two labels. We do not assume calibration against empirical click accuracy.

We score each distinct proposal once and retain
\begin{equation}
v=\arg\max_{b\in B}s(b),\qquad S=s(v).
\label{eq:tor-top}
\end{equation}
The first comparison tests $S$ against a threshold $\tau$. If $S\leq\tau$, every proposal has weak support under this criterion. We initiate a new search without requiring a score for $a$. Otherwise, we score the original click at its exact location and compute the advantage $\Delta=S-s(a)$. Using the nearest proposal as a proxy could move the reference across a control boundary. We cache scores by screen coordinate within each instruction.

\subsection{A margin for changing the click}

When $S>\tau$, we compare $v$ with the actor's exact click $a$. The local decision $p_0$ changes $a$ only if $\Delta=S-s(a)>\delta$. A tie favors the actor. This rule assigns a fixed cost to switching (Appendix~\ref{app:stability}).

Let $r$ be the output of the search described below. Combining the two comparisons gives
\begin{equation}
\hat p =
\left\{
\begin{array}{@{}l@{\quad}l@{\quad}l@{}}
a & S>\tau,\ \Delta\leq\delta & \text{(Trust)},\\
v & S>\tau,\ \Delta>\delta & \text{(Override)},\\
r & S\leq\tau & \text{(Refine)}.
\end{array}
\right.
\label{eq:tor-policy}
\end{equation}
We fix $\tau=0.875$ and $\delta=0.50$ throughout the main comparison. The two tests respond differently to score shifts. Adding a constant to all scores leaves the switch decision unchanged for a fixed set, but can change whether the set triggers search. Conversely, changing $s(a)$ while holding $S$ fixed can reverse the switch decision.

Appendix~\ref{app:stability} gives a bound on the score perturbation required to change the action.

\subsection{Adaptive local refinement}

On a search decision, the best initial point $v$ serves as a location to inspect. We retain all base proposals in case this location proves misleading. The search uses three additional views from the same actor.

We center a crop $R$ of half the screen width and height near $v$. The actor proposes up to ten points. We map them to the original screen for scoring (Appendix~\ref{app:crop}).

\paragraph{From local agreement to crop size.}
Let $u_1,\ldots,u_k$ be the highest-scoring local points in the first crop's coordinates, with $k\leq 3$ and $u_1$ ranked first. The smallest centered square that contains them has side $2d$ before clipping, where
\begin{equation}
\begin{aligned}
d &= \max_{1\leq j\leq k}\|u_j-u_1\|_\infty,\\
\lambda_{\min} &= 2d,\\
\alpha &= \operatorname{clip}(0.3+2d,\,0.4,\,0.8).
\end{aligned}
\label{eq:tor-scale}
\end{equation}
The factor of two follows from the centered window. We add 0.3 for context and impose fixed bounds as heuristics. The upper bound can exclude distant points. We center the next crop on $u_1$, scale both dimensions of $R$ by $\alpha$, and shift the window to stay inside its parent. If no local point is valid, we reuse $R$. The first crop guides this choice and does not enter the final ranking directly.

\begin{table*}[t]
\centering
\begin{tabular*}{\textwidth}{@{\extracolsep{\fill}}l@{}c@{}c@{}c@{}c@{}c@{}c@{}c@{}c@{}}
\toprule
& \multicolumn{2}{c}{\textbf{Without a verifier}} & \multicolumn{4}{c}{\textbf{With a verifier}} & \multicolumn{2}{c}{\textbf{TOR vs.\ Verifier} (pp)} \\
\cmidrule(lr){2-3}\cmidrule(lr){4-7}\cmidrule(l){8-9}
\multirow{2}{*}{\textbf{Actor model}} & Actor & Spatial & \multirow{2}{*}{Verifier} & Early & CW & \textbf{TOR} & \multirow{2}{*}{$\Delta$} & \multirow{2}{*}{95\% CI} \\
& only & Voting & & Exit@5 & Gate & \textbf{(Ours)} & & \\
\midrule
\multicolumn{9}{@{}l}{\textit{GUI-Actor models}} \\
Qwen2-2B & 34.42 & 28.11 & 35.78 & 35.86 & 35.57 & \textbf{37.18} & $+1.40$ & [1.01, 1.79] \\
Qwen2-7B & 36.60 & 28.58 & 37.56 & 37.76 & 37.77 & \textbf{39.41} & $+1.85$ & [1.42, 2.29] \\
Qwen2.5-3B & 38.83 & 30.82 & 38.21 & 39.04 & 39.45 & \textbf{39.88} & $+1.67$ & [1.28, 2.07] \\
Qwen2.5-7B & 40.23 & 31.14 & 39.99 & 40.24 & 40.68 & \textbf{41.58} & $+1.59$ & [1.13, 2.05] \\
\cmidrule{1-9}
\textit{Native mean} & 37.52 & 29.66 & 37.88 & 38.22 & 38.37 & \textbf{39.51} & $+1.63$ & [1.40, 1.86] \\
\midrule
\multicolumn{9}{@{}l}{\textit{External models}} \\
ShowUI-2B & 10.66 & 9.70 & 15.06 & 14.13 & 12.21 & \textbf{21.92} & $+6.86$ & [6.31, 7.41] \\
OS-Atlas-4B & 12.85 & 12.02 & 15.78 & 14.99 & 14.53 & \textbf{22.20} & $+6.41$ & [5.77, 7.07] \\
GUI-G$^{2}$-3B & 31.37 & 31.15 & 34.20 & 33.69 & 33.40 & \textbf{37.55} & $+3.35$ & [2.89, 3.81] \\
UI-TARS-1.5-7B & 37.51 & 36.98 & 39.58 & 38.64 & 38.58 & \textbf{41.18} & $+1.60$ & [1.17, 2.04] \\
\cmidrule{1-9}
\textit{External mean} & 23.10 & 22.47 & 26.16 & 25.37 & 24.68 & \textbf{30.71} & $+4.55$ & [4.28, 4.84] \\
\specialrule{0.7pt}{3pt}{3pt}
\textbf{Overall mean} & 30.31 & 26.06 & 32.02 & 31.79 & 31.52 & \textbf{35.11} & $+3.09$ & [2.91, 3.28] \\
\bottomrule
\end{tabular*}
\caption{Mean accuracy (\%) across four benchmarks with each actor's own proposals. $\Delta$ reports the gain over Verifier in pp with 95\% intervals from 10,000 paired cluster bootstrap samples.}
\label{tab:cross-model}
\end{table*}

\paragraph{Recovering from a misplaced crop.}
The actor returns up to ten points $T$ from the second crop. We also obtain up to three points $M$ from a medium-resolution view of the entire screen. This gives the actor a way to recover a control outside the local window. After mapping points to screen coordinates and removing duplicates, we return
\begin{equation}
B^+=B\cup T\cup M,\quad
r=\arg\max_{p\in B^+}s(p).
\label{eq:tor-refined}
\end{equation}
The expanded pool contains at most 18 distinct points. Because $B\subseteq B^+$, search cannot reduce the best available score or remove an existing hit from the pool. The final click can still become worse if the verifier ranks a new distractor first.

\subsection{What makes selective search useful?}
\label{sec:allocation}

A low score may identify a difficult input that no further view resolves. To test whether it identifies \emph{recoverable} errors, we compare allocations at a fixed search budget. The following identity gives a direct test using paired predictions.

For one actor on $N$ inputs, let $\mathcal E$ be the $m$ inputs eligible for search. For $i\in\mathcal E$, let $h_i(p)$ indicate whether $p$ hits the annotated target. We define the signed gain of searching as
\begin{equation}
g_i=h_i(r_i)-h_i(p_{0,i})\in\{-1,0,1\}.
\label{eq:tor-gain}
\end{equation}
Here $p_{0,i}$ applies the margin rule regardless of $S$. Search can spoil a correct click, leave correctness unchanged, or correct an error. Target annotations enter only this offline analysis.

\paragraph{Fixed-budget identity.}
Let $z_i\in\{0,1\}$ indicate a search, with $\sum_{i\in\mathcal E}z_i=k$ and $\rho=k/m$. Let $U$ select $k$ eligible inputs uniformly without replacement. Writing $A$ for accuracy as a fraction, we have
\begin{equation}
\begin{aligned}
A(z)-\mathbb E[A(U)]
 &= \frac{1}{N}\sum_{i\in\mathcal E}(z_i-\rho)g_i\\
 &= \frac{m}{N}\operatorname{Cov}_{\mathcal E}(z,g).
\end{aligned}
\label{eq:tor-allocation}
\end{equation}
Thus search beats uniform allocation when the selected inputs benefit more than the remaining eligible inputs. Appendix~\ref{app:cost} gives the derivation.

\begin{table*}[t]
\centering
\begin{tabular*}{\textwidth}{@{\extracolsep{\fill}}l@{}c@{}c@{}c@{}c@{}c@{}c@{}c@{}}
\toprule
& \multicolumn{5}{c}{\textbf{Click accuracy (\%)} $\uparrow$} & \multicolumn{2}{c}{\textbf{TOR gain (pp)}} \\
\cmidrule(lr){2-6}\cmidrule(l){7-8}
\textbf{Method} & ShowUI-2B & OS-Atlas-4B & GUI-G$^2$-3B & UI-TARS-1.5-7B & Avg. & $\Delta$ & 95\% CI \\
\midrule
Actor only & 10.65 & 12.05 & 31.45 & 37.75 & 22.98 & $+7.51$ & [6.75, 8.26] \\
\specialrule{0.3pt}{2pt}{2pt}
GUI-RC & 10.75 & 11.90 & 31.95 & 36.50 & 22.78 & $+7.71$ & [6.92, 8.50] \\
RegionFocus & 13.40 & \underline{13.15} & 32.15 & \underline{39.85}\rlap{$^{\dagger}$} & \underline{24.64} & $+5.85$ & [5.05, 6.64] \\
UI-Zoomer & \textbf{21.40}\rlap{$^{\dagger}$} & 4.15 & \underline{35.20} & 36.55 & 24.33 & $+6.16$ & [5.22, 7.12] \\
\addlinespace[2pt]
\rlap{\color[gray]{.94}\rule[-4pt]{\textwidth}{13.4pt}}\textbf{TOR (Ours)} & \underline{21.20} & \textbf{21.40} & \textbf{38.10} & \textbf{41.25} & \textbf{30.49} & --- & --- \\
\bottomrule
\end{tabular*}
\caption{Four external actors on 2,000 matched inputs. $\Delta$ is the mean gain of TOR in pp. We compute 95\% intervals with 10,000 paired bootstrap resamples of 1,521 screenshots. $\dagger$ marks actor-specific intervals containing zero. Bold and underline denote first and second place.}
\label{tab:external-matched}
\end{table*}

\section{Experiments}
\subsection{Evaluation protocol}
\paragraph{Benchmarks.}
We evaluate each actor on 16,190 instructions across ScreenSpot-Pro (1,581) \citep{pro}, UI-Vision (5,479) \citep{ui}, GUI-Primitives (994) \citep{gp}, and WinDeskGround (8,136) \citep{wdg}. A click is correct if it falls inside the annotated target box. Invalid predictions count as errors. We average the Basic, Functional, and Spatial accuracies for UI-Vision and pool Single and L1--L5 for WinDeskGround. We give each benchmark equal weight and then average across actors. This prevents WinDeskGround, which accounts for half the examples, from dominating the comparison.

\paragraph{Actors and verifier.}
We evaluate four GUI-Actor variants \citep{actor} based on Qwen2 (2B and 7B) and Qwen2.5 (3B and 7B). We also evaluate four external actors that generate coordinates directly, ShowUI-2B \citep{show}, OS-Atlas-4B \citep{atlas}, GUI-G$^2$-3B \citep{g2}, and UI-TARS-1.5-7B \citep{tars}. Each actor supplies its own initial and refinement candidates. We use GUI-Actor-Verifier-2B throughout the main comparison and fix $\tau=0.875$ and $\delta=0.5$ across actors and benchmarks.

\paragraph{Baselines.}
We compare the original click with Spatial Voting, verifier reranking, Early Exit@5, and CW Gate \citep{cw}. Reranking scores the base proposals for GUI-Actor and also considers the original click for external actors. Appendix~\ref{app:baselines} details each rule.

\begin{table*}[t]
\centering
\begin{tabular*}{\textwidth}{@{\extracolsep{\fill}}l@{}c@{}c@{}c@{}c@{}c@{}c@{}c@{}}
\toprule
& \multicolumn{3}{c}{\textbf{Active mechanisms}} & \multicolumn{3}{c}{\textbf{Mean grounding accuracy} (\%)} & \\
\cmidrule(lr){2-4}\cmidrule(lr){5-7}
\textbf{Method} & Trust & Override & Refine & Native & External & Overall & Drop (pp) \\
\midrule
Always override & $\times$ & $\checkmark$ & $\checkmark$ & 38.96 & 30.57 & 34.77 & 0.34 \\
Always trust & $\checkmark$ & $\times$ & $\checkmark$ & 38.47 & 27.88 & 33.17 & 1.94 \\
Skip refinement & $\checkmark$ & $\checkmark$ & $\times$ & 38.57 & 26.18 & 32.38 & 2.73 \\
\midrule
\textbf{TOR (Ours)} & $\checkmark$ & $\checkmark$ & $\checkmark$ & \textbf{39.51} & \textbf{30.71} & \textbf{35.11} & --- \\
\bottomrule
\end{tabular*}
\caption{Decision ablations. Always override and Always trust apply when $S>\tau$. Skip refinement uses the gap rule at all scores. Drop is the loss relative to TOR in pp.}
\label{tab:tor-ablation}
\end{table*}

\begin{figure}[tp]
\centering
\includegraphics[width=\linewidth]{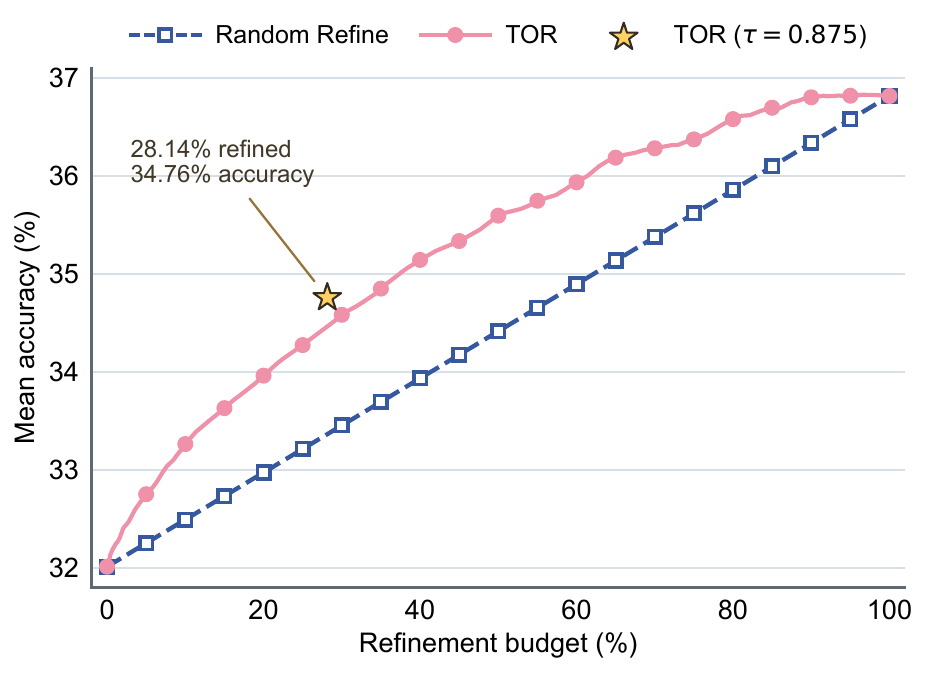}
\caption{Mean accuracy across eight actors. We prioritize low scores, averaging over ties. The star marks $\tau=0.875$.}
\label{fig:refinement-budget}
\end{figure}

\subsection{Main results}
\paragraph{Does verification help every actor?}
Reranking raises mean accuracy from 30.31\% to 32.02\% (Table~\ref{tab:cross-model}). \textsc{Tor} reaches 35.11\%, a further 3.09 pp (paired 95\% CI $[2.91,3.28]$ pp). Gains over reranking range from 1.40 to 6.86 pp across the eight actors. The gain is larger for the external actors (26.16\% to 30.71\%) than for GUI-Actor (37.88\% to 39.51\%). Tables~\ref{tab:cross-native} and~\ref{tab:cross-external} report individual benchmark results.

\paragraph{How much depends on the proposal source?}
Replacing external actors' own proposals with GUI-Actor-2B proposals raises accuracy from 30.71\% to 37.68\% (Table~\ref{tab:candidate-source}). We keep each actor's own proposals in the main evaluation to isolate the effect of the decision rule.

With a second verifier, ICM-r2-7B \citep{gaia}, \textsc{Tor} raises reranking accuracy from 28.88\% to 35.30\% (Table~\ref{tab:cross-verifier-main}).

Table~\ref{tab:system-comparison} compares against released PACE predictions \citep{pace}.

\begin{figure*}[tp]
\centering
\includegraphics[width=.97\textwidth]{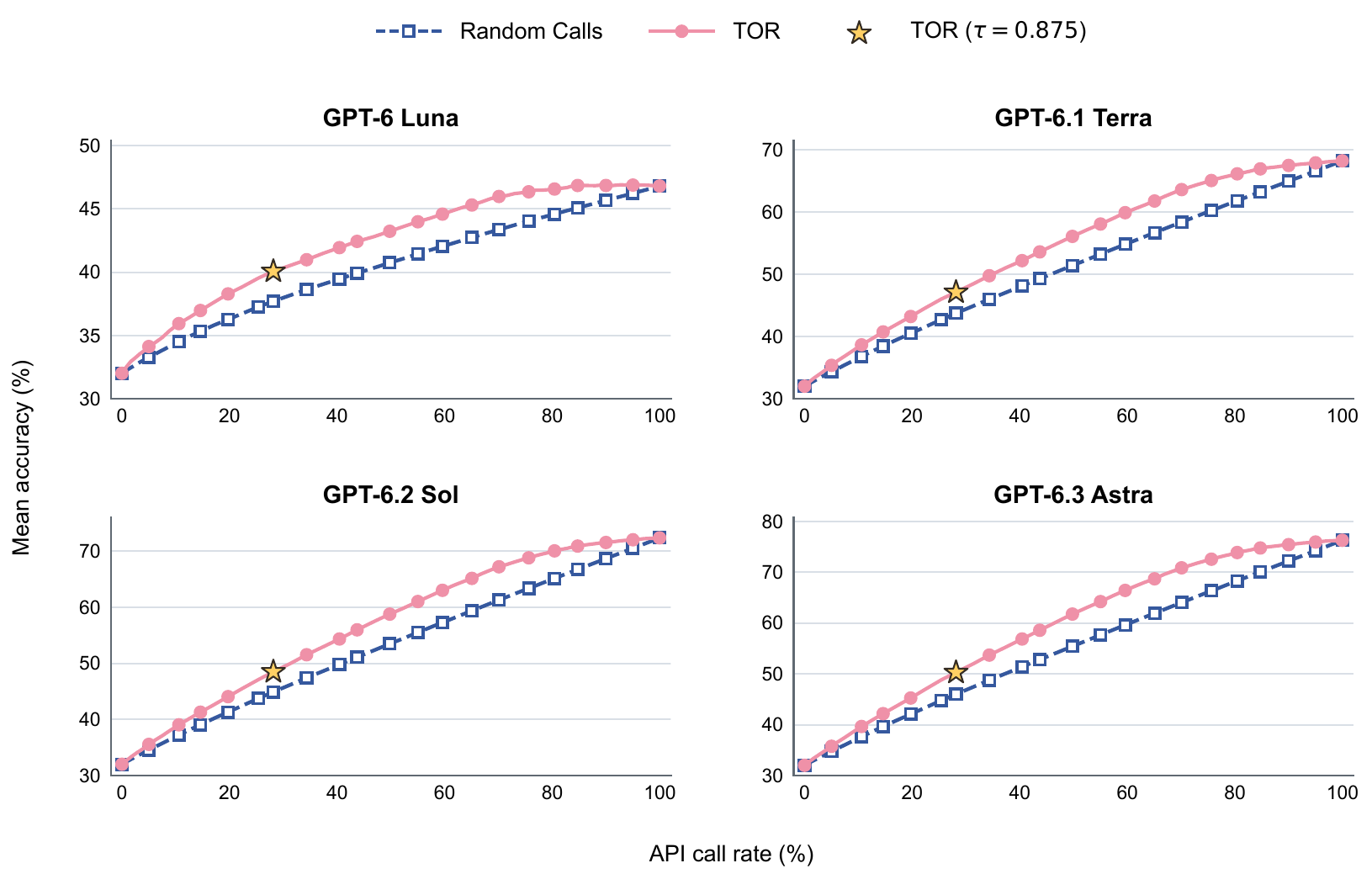}
\caption{\textbf{API routing across verifier thresholds.} Each point averages eight actors at a shared threshold $\tau$. TOR uses the API prediction when $S\leq\tau$. Random samples uniformly without replacement, matching TOR's call count separately for each actor at each threshold. Stars mark $\tau=0.875$ (28.14\% mean call rate).}
\label{fig:api-tau-sweep}
\end{figure*}

\subsection{Comparing methods on the same inputs}
For each external actor, we test every method on the same 2,000 inputs, 500 per benchmark (Table~\ref{tab:external-matched}). We adapt GUI-RC \citep{rc} with 64 votes, use four crops after failed verification for RegionFocus \citep{rf}, and constrain box decoding for UI-Zoomer \citep{zoom}. Inference costs differ across methods.

\textsc{Tor} achieves 30.49\% mean accuracy, 5.85 pp above RegionFocus (95\% CI $[5.05,6.64]$ pp). The ordering varies by actor. On ShowUI, UI-Zoomer reaches 21.40\% and \textsc{Tor} reaches 21.20\%. Table~\ref{tab:external-matched-details} gives the benchmark breakdown.

\paragraph{Where do the gains come from?}
Across the 8,000 predictions, the actors initially miss 6,162 targets and hit 1,838. Figure~\ref{fig:correction-tradeoff} separates corrections among the misses from errors introduced among the hits. \textsc{Tor} corrects 764 misses and spoils 163 hits. UI-Zoomer corrects 702 and spoils 594. Of the 493 additional correct predictions with \textsc{Tor} over UI-Zoomer, 431 come from preserving correct clicks and 62 from fixing more errors.

\section{Analysis}
\subsection{What does each action contribute?}
Table~\ref{tab:tor-ablation} removes one decision at a time. On high-scoring examples, always taking the verifier's choice costs 0.34 pp overall, while always keeping the original click costs 1.94 pp. Skipping refinement costs 2.73 pp. Its effect differs sharply across actor families. Accuracy drops from 39.51\% to 38.57\% for GUI-Actor and from 30.71\% to 26.18\% for external actors (Tables~\ref{tab:tor-ablation-native} and~\ref{tab:tor-ablation-external}). Figure~\ref{fig:decision-distribution} in Appendix~\ref{app:distribution} shows how often each actor takes each action.

\paragraph{Finding a target versus selecting it.}
On the 34,261 predictions routed to refinement, coverage rises from 9.89\% to 30.90\%, while accuracy rises from 5.70\% to 19.16\%. The verifier misses a correct candidate in 11.74\% of the expanded pools (Appendix~\ref{app:pool}).

Across all inputs, an oracle selecting from the final pool could reach 44.75\%, leaving 9.64 pp for better selection (Table~\ref{tab:oracle-coverage}).

\subsection{How sensitive are the decisions?}
Increasing $\delta$ from 0.5 to 1.0 changes accuracy by just 0.02 pp. Raising $\tau$ from 0.875 to 1.5 improves accuracy from 35.11\% to 35.85\% but raises the refinement rate from 26.45\% to 39.97\% (Table~\ref{tab:thresholds}, Figure~\ref{fig:tau-rate}). On WinDeskGround, \textsc{Tor} improves over GUI-Actor-2B at all five visibility levels (Figure~\ref{fig:wdg-sensitivity}).

Transferring thresholds from three benchmarks to the fourth yields 35.91\% versus 35.92\% with target tuning (Table~\ref{tab:threshold-transfer}). All four splits select the highest search threshold tested, so this comparison allows a larger search budget.

\subsection{Is search allocated effectively?}
We replay both the margin rule and the expanded search on the same 2,000 inputs per actor (Figure~\ref{fig:refinement-budget}). We match the number of refinements separately for each actor. At $\tau=0.875$, \textsc{Tor} refines 28.14\% of inputs and reaches 34.76\% accuracy. Uniform sampling at the same budgets yields 33.74\% in expectation.

The difference in Equation~\ref{eq:tor-allocation} is positive for all eight actors, ranging from 0.10 pp for Qwen2.5-7B to 2.43 pp for GUI-G$^2$-3B (Table~\ref{tab:efficiency-eight}). The mean advantage is 1.02 pp.

Always refining achieves higher accuracy (36.81\%). Relative to skipping search (32.01\%), \textsc{Tor} retains 57\% of that improvement while saving 71.84\% of refinement calls.

\subsection{Can the same score guide API calls?}
\label{sec:api-routing}
We replace Refine with one API click and retain the local margin rule elsewhere. For each of four API models, we replay predictions on the same 2,000 inputs, matching Random's call count to ours per actor (Figure~\ref{fig:api-tau-sweep}).

At $\tau=0.875$, \textsc{Tor} outperforms Random for all 32 actor--API pairs. Mean gains range from 2.36 pp for GPT-6 Luna to 4.27 pp for GPT-6.3 Astra. With Astra, the 4,503 calls selected by \textsc{Tor} correct 2,988 local errors and introduce 65 new errors. Random selection yields about 2,240 net corrections in expectation. The difference of about 683 correct clicks across 16,000 predictions raises accuracy from 46.02\% to 50.28\%.

Matching calls separately for each actor and benchmark leaves gains of 2.16--3.72 pp (Appendix~\ref{app:api-routing}).

\section{Conclusion}
Verification helps a GUI agent in two distinct ways. A score gap can justify changing a click, while weak support across all proposals can justify another look. \textsc{Tor} tests the absolute score before the gap and improves on reranking for every actor we tested. \par\vfill At matched budgets, the same score helps select which inputs benefit from a new view and which benefit from a second model. Missing candidates remain the largest source of error. Improving search and recognizing a correct point once it appears are complementary goals.

\clearpage
\section*{Limitations}
Our evaluation measures individual clicks on static screenshots. It leaves open how a mistaken click affects later actions and whether an agent can recover. The crop padding and bounds are fixed. We test a second verifier on one actor, and score shifts may require threshold recalibration for other verifiers. The matched comparison uses adapted baselines on a subset of inputs. In the budget study we equate the number of searches. Image resolution, proposal counts, and batching also affect latency, so a reduction in search calls need not yield the same reduction in runtime.

\section*{Ethical Considerations}
We evaluate predicted clicks on benchmark screenshots without executing actions. A misplaced click in a live application could disclose private data or delete a file. The verifier scores how well a location matches an instruction. It cannot establish whether the user authorized the action. Agents should request confirmation before consequential actions and limit retention of screenshots and crops, which may contain sensitive information.

\bibliography{custom}

\begin{thebibliography}{21}
\providecommand{\natexlab}[1]{#1}

\bibitem[{{ByteDance Seed}(2025)}]{tars}
{ByteDance Seed}. 2025.
\newblock \href {https://huggingface.co/ByteDance-Seed/UI-TARS-1.5-7B}
  {{UI-TARS-1.5-7B}}.
\newblock Model release.

\bibitem[{Chen et~al.(2026)Chen, Liao, Zhong, and Wang}]{mhvf}
Minghua Chen, Xingming Liao, Weiqiang Zhong, and Zhuowei Wang. 2026.
\newblock \href {https://arxiv.org/abs/2610.17792} {{MHVF}: Training-free {GUI}
  grounding via verification-guided multi-hypothesis search}.
\newblock \emph{arXiv preprint arXiv:2610.17792}.

\bibitem[{Cheng et~al.(2024)Cheng, Sun, Chu, Xu, YanTao, Zhang, and
  Wu}]{seeclick}
Kanzhi Cheng, Qiushi Sun, Yougang Chu, Fangzhi Xu, Li~YanTao, Jianbing Zhang,
  and Zhiyong Wu. 2024.
\newblock \href {https://doi.org/10.18653/v1/2024.acl-long.505} {{SeeClick}:
  Harnessing {GUI} grounding for advanced visual {GUI} agents}.
\newblock In \emph{Proceedings of the 62nd Annual Meeting of the Association
  for Computational Linguistics (Volume 1: Long Papers)}, pages 9313--9332.
  Association for Computational Linguistics.

\bibitem[{Du et~al.(2025)Du, Yan, Tang, Lu, Zong, Lu, Jiang, and Shen}]{rc}
Yong Du, Yuchen Yan, Fei Tang, Zhengxi Lu, Chang Zong, Weiming Lu, Shengpei
  Jiang, and Yongliang Shen. 2025.
\newblock \href {https://arxiv.org/abs/2508.05615} {{Test-Time Reinforcement
  Learning for GUI Grounding via Region Consistency}}.
\newblock \emph{arXiv preprint arXiv:2508.05615}.

\bibitem[{Gou et~al.(2025)Gou, Wang, Zheng, Xie, Chang, Shu, Sun, and
  Su}]{uground}
Boyu Gou, Ruohan Wang, Boyuan Zheng, Yanan Xie, Cheng Chang, Yiheng Shu, Huan
  Sun, and Yu~Su. 2025.
\newblock \href {https://arxiv.org/abs/2410.05243} {Navigating the digital
  world as humans do: Universal visual grounding for {GUI} agents}.
\newblock In \emph{International Conference on Learning Representations}.

\bibitem[{Jahin and Parvez(2026)}]{gp}
Md~Abrar Jahin and Md~Rizwan Parvez. 2026.
\newblock \href {https://arxiv.org/abs/2608.21832} {{GUI-Primitives: Diagnosing
  Spatial Reasoning Failures in Vision-Language GUI Grounding}}.
\newblock \emph{arXiv preprint arXiv:2608.21832}.

\bibitem[{Li et~al.(2025)Li, Meng, Lin, Luo, Tian, Ma, Huang, and Chua}]{pro}
Kaixin Li, Ziyang Meng, Hongzhan Lin, Ziyang Luo, Yuchen Tian, Jing Ma, Zhiyong
  Huang, and Tat-Seng Chua. 2025.
\newblock \href {https://arxiv.org/abs/2504.07981} {{ScreenSpot-Pro: GUI
  Grounding for Professional High-Resolution Computer Use}}.
\newblock \emph{arXiv preprint arXiv:2504.07981}.

\bibitem[{Lin et~al.(2024)Lin, Li, Gao, Yang, Wu, Bai, Lei, Wang, and
  Shou}]{show}
Kevin~Qinghong Lin, Linjie Li, Difei Gao, Zhengyuan Yang, Shiwei Wu, Zechen
  Bai, Weixian Lei, Lijuan Wang, and Mike~Zheng Shou. 2024.
\newblock \href {https://arxiv.org/abs/2411.17465} {{ShowUI: One
  Vision-Language-Action Model for GUI Visual Agent}}.
\newblock \emph{arXiv preprint arXiv:2411.17465}.

\bibitem[{Luo et~al.(2025)Luo, Logeswaran, Johnson, and Lee}]{rf}
Tiange Luo, Lajanugen Logeswaran, Justin Johnson, and Honglak Lee. 2025.
\newblock \href {https://arxiv.org/abs/2505.00684} {{Visual Test-time Scaling
  for GUI Agent Grounding}}.
\newblock \emph{arXiv preprint arXiv:2505.00684}.

\bibitem[{Mozannar and Sontag(2020)}]{defer}
Hussein Mozannar and David Sontag. 2020.
\newblock \href {https://proceedings.mlr.press/v119/mozannar20b.html}
  {Consistent estimators for learning to defer to an expert}.
\newblock In \emph{Proceedings of the 37th International Conference on Machine
  Learning}, volume 119 of \emph{Proceedings of Machine Learning Research},
  pages 7076--7087.

\bibitem[{Nayak et~al.(2025)Nayak, Jian, Lin, Rodriguez, Kalsi, Awal, Chapados,
  {\"O}zsu, Agrawal, Vazquez, Pal, Taslakian, Gella, and Rajeswar}]{ui}
Shravan Nayak, Xiangru Jian, Kevin~Qinghong Lin, Juan~A. Rodriguez, Montek
  Kalsi, Rabiul Awal, Nicolas Chapados, M.~Tamer {\"O}zsu, Aishwarya Agrawal,
  David Vazquez, Christopher Pal, Perouz Taslakian, Spandana Gella, and Sai
  Rajeswar. 2025.
\newblock \href {https://arxiv.org/abs/2503.15661} {{UI-Vision: A
  Desktop-centric GUI Benchmark for Visual Perception and Interaction}}.
\newblock \emph{arXiv preprint arXiv:2503.15661}.

\bibitem[{Ong et~al.(2024)Ong, Almahairi, Wu, Chiang, Wu, Gonzalez, Kadous, and
  Stoica}]{routellm}
Isaac Ong, Amjad Almahairi, Vincent Wu, Wei-Lin Chiang, Tianhao Wu, Joseph~E.
  Gonzalez, M~Waleed Kadous, and Ion Stoica. 2024.
\newblock \href {https://arxiv.org/abs/2406.18665} {{RouteLLM}: Learning to
  route {LLM}s with preference data}.
\newblock \emph{arXiv preprint arXiv:2406.18665}.

\bibitem[{Rashid et~al.(2026)Rashid, Masimov, and Kang}]{cw}
Muhammad Rashid, Ilkin Masimov, and Bin Kang. 2026.
\newblock \href {https://arxiv.org/abs/2612.07265} {{Confidently Wrong:
  Auditing Plausibility Bias in GUI Grounding Verifiers}}.
\newblock \emph{arXiv preprint arXiv:2612.07265}.

\bibitem[{Tang et~al.(2026)Tang, Chen, Lu, Chen, Nong, Jiang, Xu, Lu, Xiao,
  Zhuang, and Shen}]{zoom}
Fei Tang, Bofan Chen, Zhengxi Lu, Tongbo Chen, Songqin Nong, Tao Jiang, Wenhao
  Xu, Weiming Lu, Jun Xiao, Yueting Zhuang, and Yongliang Shen. 2026.
\newblock \href {https://arxiv.org/abs/2604.14113} {{UI-Zoomer:
  Uncertainty-Driven Adaptive Zoom-In for GUI Grounding}}.
\newblock \emph{arXiv preprint arXiv:2604.14113}.

\bibitem[{Tang et~al.(2025)Tang, Gu, Lu, Liu, Shen, Meng, Wang, Zhang, Shen,
  Lu, Xiao, and Zhuang}]{g2}
Fei Tang, Zhangxuan Gu, Zhengxi Lu, Xuyang Liu, Shuheng Shen, Changhua Meng,
  Wen Wang, Wenqi Zhang, Yongliang Shen, Weiming Lu, Jun Xiao, and Yueting
  Zhuang. 2025.
\newblock \href {https://arxiv.org/abs/2507.15846} {{GUI-G$^2$: Gaussian Reward
  Modeling for GUI Grounding}}.
\newblock \emph{arXiv preprint arXiv:2507.15846}.

\bibitem[{Wang et~al.(2026{\natexlab{a}})Wang, Jing, Wang, Huang, Yang, Liu,
  and Tao}]{adaground}
Bingchao Wang, Yongcheng Jing, Chengyu Wang, Jun Huang, Jie Yang, Wei Liu, and
  Dacheng Tao. 2026{\natexlab{a}}.
\newblock \href {https://arxiv.org/abs/2610.36874} {{AdaGround}:
  Token-normalized adaptive zooming with verifier-in-the-loop refinement for
  {GUI} grounding}.
\newblock \emph{arXiv preprint arXiv:2610.36874}.

\bibitem[{Wang et~al.(2026{\natexlab{b}})Wang, Fu, Zhang, Zhang, Xi, Yang, Qin,
  Huang, Luo, and Luan}]{gaia}
Shaokang Wang, Pei Fu, Ruoceng Zhang, Shaojie Zhang, Xiuwen Xi, Jiahui Yang,
  Bin Qin, Ying Huang, Zhenbo Luo, and Jian Luan. 2026{\natexlab{b}}.
\newblock \href {https://arxiv.org/abs/2601.18197} {{GAIA: A Data Flywheel
  System for Training GUI Test-Time Scaling Critic Models}}.
\newblock \emph{arXiv preprint arXiv:2601.18197}.

\bibitem[{Wu et~al.(2025)Wu, Cheng, Yang, Zhang, Yang, Jiang, Mu, Peng, Qiao,
  Tan, Qin, Liden, Lin, Zhang, Zhang, Zhang, Zhang, and Gao}]{actor}
Qianhui Wu, Kanzhi Cheng, Rui Yang, Chaoyun Zhang, Jianwei Yang, Huiqiang
  Jiang, Jian Mu, Baolin Peng, Bo~Qiao, Reuben Tan, Si~Qin, Lars Liden, Qingwei
  Lin, Huan Zhang, Tong Zhang, Jianbing Zhang, Dongmei Zhang, and Jianfeng Gao.
  2025.
\newblock \href {https://arxiv.org/abs/2506.03143} {{GUI-Actor: Coordinate-Free
  Visual Grounding for GUI Agents}}.
\newblock \emph{arXiv preprint arXiv:2506.03143}.

\bibitem[{Wu et~al.(2024)Wu, Wu, Xu, Wang, Sun, Jia, Cheng, Ding, Chen, Liang,
  and Qiao}]{atlas}
Zhiyong Wu, Zhenyu Wu, Fangzhi Xu, Yian Wang, Qiushi Sun, Chengyou Jia, Kanzhi
  Cheng, Zichen Ding, Liheng Chen, Paul~Pu Liang, and Yu~Qiao. 2024.
\newblock \href {https://arxiv.org/abs/2410.23218} {{OS-ATLAS: A Foundation
  Action Model for Generalist GUI Agents}}.
\newblock \emph{arXiv preprint arXiv:2410.23218}.

\bibitem[{Zhao et~al.(2026)Zhao, Chen, and Wang}]{wdg}
Haoren Zhao, Tianyi Chen, and Zhen Wang. 2026.
\newblock \href {https://proceedings.mlr.press/v306/zhao26f.html}
  {{WinDeskGround: A Benchmark for Robust GUI Grounding in Complex Multi-Window
  Desktop Environments}}.
\newblock In \emph{Proceedings of the 43rd International Conference on Machine
  Learning}, pages 161261--161271.

\bibitem[{Zou et~al.(2026)Zou, Zou, Yao, Zhou, and Wang}]{pace}
Yi~Zou, Shun Zou, Jinming Yao, Zhengyang Zhou, and Xu~Wang. 2026.
\newblock \href {https://arxiv.org/abs/2612.17984} {{PACE: Progressive
  Arbitration of Clicks with Evidence for Training-Free GUI Grounding}}.
\newblock \emph{arXiv preprint arXiv:2612.17984}.

\end{thebibliography}

\appendix

\section{Implementation Details}\label{app:implementation}

\subsection{Candidate Generation and Scoring}\label{app:candidates}
We retain up to five distinct attention peaks (GUI-Actor) or sampled coordinates (external actors). We score the exact actor click when needed, cache repeated point scores on each screenshot, and retain the click if no proposal is valid.

\subsection{Stability of the Decision Rule}\label{app:stability}
\paragraph{Why a ranking alone is insufficient.}
Consider illustrative pairs $(s(a),S)$ of $(0.50,0.75)$, $(1.00,1.25)$, and $(0.50,1.25)$. All rank the proposal first. The first two have the same gap, yet only the first triggers search. The last two have the same top score, yet only the last justifies replacement. The policy therefore refines, trusts, and overrides, respectively. Neither score alone distinguishes all three cases.

\paragraph{When can a score change alter the action?}
Fix the actor click and the proposed locations. Suppose that replacing $s$ with $\tilde s$ changes every point score by at most $\varepsilon$. The identity of the top proposal may change. Its value, however, satisfies
\begin{equation}
\begin{aligned}
|\tilde S-S| &\leq \max_{b\in B}|\tilde s(b)-s(b)|
               \leq \varepsilon,\\
|\tilde\Delta-\Delta| &\leq |\tilde S-S|+
                   |\tilde s(a)-s(a)|\leq 2\varepsilon .
\end{aligned}
\label{eq:tor-perturb}
\end{equation}
The first bound follows by taking maxima of the pointwise inequalities. The second follows by the triangle inequality. Together they give a lower bound on the perturbation required to change the action,
\begin{equation}
\gamma =
\begin{cases}
\tau-S, & S\leq\tau,\\
\min\{S-\tau,\tfrac{1}{2}|\Delta-\delta|\}, & S>\tau.
\end{cases}
\label{eq:tor-radius}
\end{equation}
For $\varepsilon<\gamma$, neither active test can change sign. On the search branch, only the first test matters. On the other branches, the factor of two accounts for a challenger and the original click moving in opposite directions. This guarantees the same action type. The winning location within Override or Refine may still change.

\paragraph{Stability of individual actions.}
We evaluate Equation~\ref{eq:tor-radius} on 129,394 valid decisions. Scores and gaps lie on a grid of spacing $1/8$. We observe 3,388 ties at $S=\tau$ and 5,167 at $\Delta=\delta$ with $S>\tau$. The other 120,839 decisions (93.39\%) have $\gamma\geq 1/16$. With candidate locations fixed, changing each score by less than half a grid step preserves the action on these inputs.

We replay each tie rule separately. Skipping search when $S=\tau$ fixes 131 errors but spoils 329 correct clicks, reducing mean accuracy by 0.14 pp. Switching when $\Delta=\delta$ on the high-score branch fixes 153 errors but spoils 193, a loss of 0.04 pp. These comparisons use the same benchmark weights as Table~\ref{tab:cross-model}.

\paragraph{Switching cost.}
For a supported candidate set, consider a decision that pays a fixed cost $\delta\geq 0$ in score units whenever it moves away from the original click. Let $p_0$ denote the choice without further search,
\begin{equation}
p_0=\arg\max_{p\in B\cup\{a\}}
   \left\{s(p)-\delta\,\mathbf{1}[p\ne a]\right\}.
\label{eq:tor-switch}
\end{equation}
We resolve ties in favor of $a$. Every challenger pays the same cost, so the highest-scoring one suffices. If $v\ne a$, it wins exactly when $S-\delta>s(a)$. If $v=a$, no challenger can beat $a$. Thus the margin test implements Equation~\ref{eq:tor-switch} even when the original point is absent from the proposals.

In terms of the verifier's label odds $O(p)=\exp s(p)$, a switch requires
\begin{equation}
\frac{O(v)}{O(a)} > e^\delta .
\label{eq:tor-odds}
\end{equation}
The switching threshold at $\delta=0.50$ is $e^{0.5}\approx 1.65$. A slight preference alone leaves the actor's decision intact.

\subsection{Adaptive Refinement}\label{app:crop}

\paragraph{A common coordinate system.}
The first crop $R$ has half the screen width and height and is centered as close to $v$ as the screen permits. For any crop with normalized top-left corner $o_R$ and side lengths $w_R,h_R$, a point $u$ in crop coordinates maps back to
\begin{equation}
T_R(u)=o_R+\operatorname{diag}(w_R,h_R)\,u .
\label{eq:tor-map}
\end{equation}
We request up to ten local proposals and score them at their mapped positions in $I$. Consequently, a point reached from different views receives the same verification context.

In Equation~\ref{eq:tor-scale}, $d$ is the maximum displacement from the best local prediction along either normalized axis. A square centered on that prediction needs side length $2d$ to include all of the top local points before boundary adjustments. We add 0.3 for context and clip the result to $[0.4,0.8]$. The padding and bounds are fixed heuristics.

\subsection{Baseline Implementation}\label{app:baselines}
Actor returns the original click. Spatial Voting selects the point with the most neighbors within a normalized radius of 0.02. Verifier takes the highest-scoring base proposal for GUI-Actor. For external actors, it also includes the original click in the ranking. Early Exit@5 accepts the first of up to five proposals whose verifier probability reaches 0.95 on ScreenSpot-Pro or 0.8 elsewhere, falling back to the highest score. Our adaptation of CW Gate \citep{cw} considers replacement when the original score falls below $\ln 9$. It requires a candidate above this threshold and at least 0.02 away in normalized coordinates.

\subsection{Aggregation and Uncertainty}
\label{app:aggregation}

\paragraph{Full evaluation.}
Each actor receives the same 16,190 instructions. We weight the three UI-Vision splits equally (1,772 Basic, 1,772 Functional, and 1,935 Spatial) and pool all 8,136 WinDeskGround queries. We then average across benchmarks and actors. For Table~\ref{tab:cross-model}, we resample clusters within each benchmark, sharing weights across methods and actors and repeating the same aggregation.

\paragraph{Matched methods.}
Table~\ref{tab:external-matched} uses 500 instructions per benchmark. We jointly resample the 1,521 distinct screenshots across actors, methods, and benchmarks. Each instruction inherits its screenshot's multiplicity. We average paired differences across benchmarks. Both analyses use 10,000 bootstrap replicates.

\paragraph{Routing and coverage.}
We exclude 126 invalid clicks or empty sets when counting actions. Figure~\ref{fig:refine-coverage} measures coverage on the 34,261 searches. The original click counts only if it also appears among the proposals. In Table~\ref{tab:oracle-coverage}, the oracle may always choose a valid original click.

\begin{figure*}[tp]
\centering
\includegraphics[width=.70\textwidth]{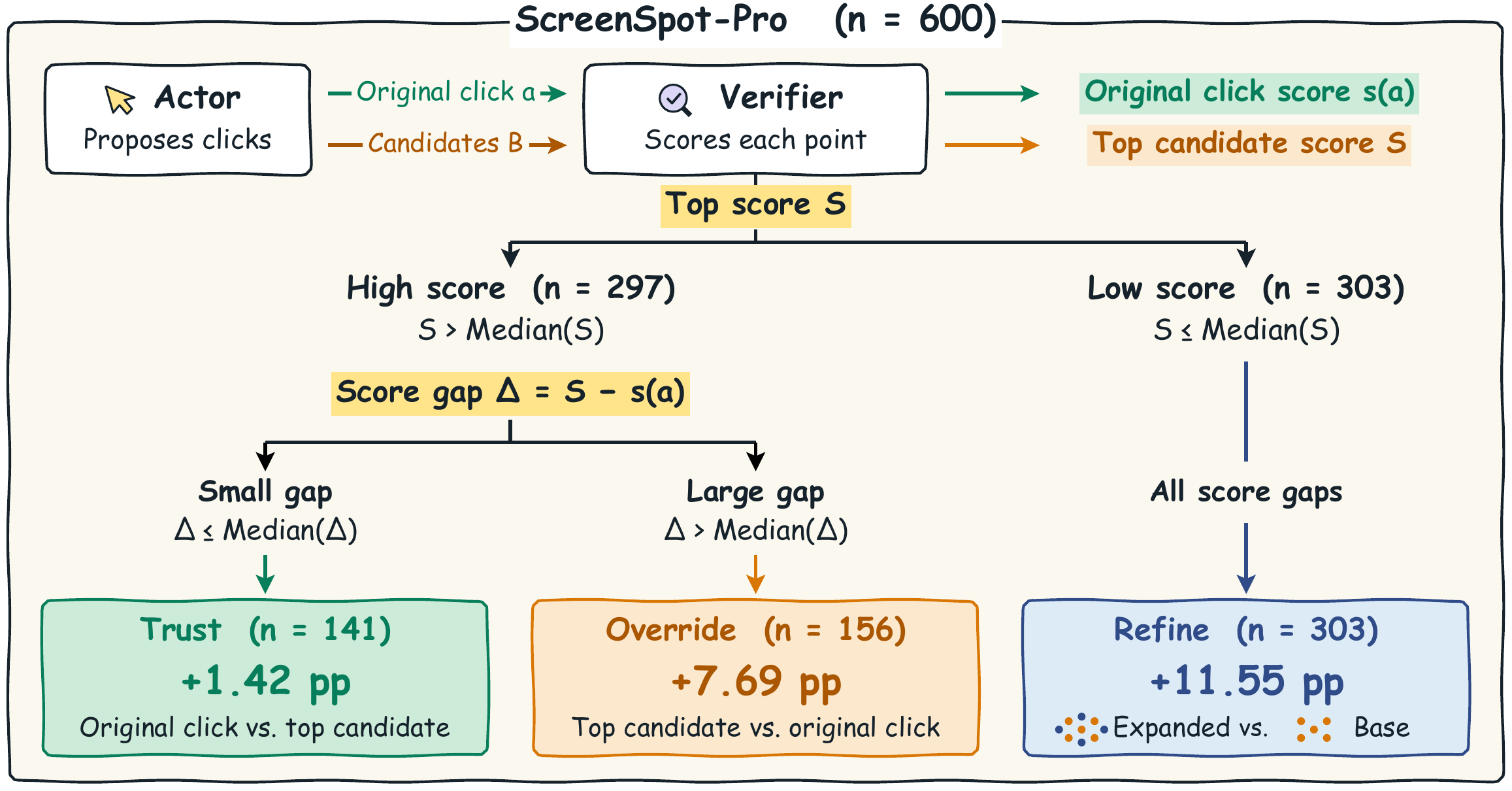}
\caption{\textbf{Within-group accuracy gains on ScreenSpot-Pro.} We compute both medians over all 600 examples. The median top score $S$ is 2.625 and the median gap $\Delta=S-s(a)$ is 0.5. Each leaf reports the accuracy of the first option minus that of the second in percentage points. For refinement, we compare the top-ranked clicks from the expanded and original candidate sets.}
\label{fig:dev600-tree}
\end{figure*}

\begin{table*}[tp]
\centering
\begin{tabular*}{\textwidth}{@{\extracolsep{\fill}}l@{}l@{}c@{}c@{}c@{}c@{}c@{}}
\toprule
\makebox[72pt][l]{\textbf{Actor model}} & \textbf{Method} & \textbf{ScreenSpot-Pro} & \textbf{UI-Vision} & \textbf{GUI-Primitives} & \textbf{WinDeskGround} & \textbf{Avg.} \\
\midrule
\multirow{4}{*}{Qwen2-2B} & Actor only & 37.07 & 17.67 & 20.32 & 62.64 & 34.42 \\
 & Verifier & 39.91 & 18.64 & \textbf{21.33} & 63.23 & 35.78 \\
 & CW Gate & 39.53 & 18.16 & 20.02 & 64.56 & 35.57 \\
 & \textbf{TOR (Ours)} & \textbf{42.76} & \textbf{20.32} & 21.03 & \textbf{64.61} & \textbf{37.18} \\
\specialrule{0.32pt}{2pt}{2pt}
\multirow{4}{*}{Qwen2-7B} & Actor only & 41.62 & 21.03 & 21.13 & 62.64 & 36.60 \\
 & Verifier & 43.64 & 21.40 & 22.33 & 62.86 & 37.56 \\
 & CW Gate & 44.09 & 21.53 & 21.03 & 64.43 & 37.77 \\
 & \textbf{TOR (Ours)} & \textbf{47.19} & \textbf{22.78} & \textbf{22.54} & \textbf{65.13} & \textbf{39.41} \\
\specialrule{0.32pt}{2pt}{2pt}
\multirow{4}{*}{Qwen2.5-3B} & Actor only & 42.82 & 22.05 & \textbf{23.14} & 67.32 & 38.83 \\
 & Verifier & 44.91 & 20.97 & 21.83 & 65.13 & 38.21 \\
 & CW Gate & 44.91 & 21.96 & \textbf{23.14} & \textbf{67.80} & 39.45 \\
 & \textbf{TOR (Ours)} & \textbf{47.82} & \textbf{22.39} & 22.23 & 67.08 & \textbf{39.88} \\
\specialrule{0.32pt}{2pt}{2pt}
\multirow{4}{*}{Qwen2.5-7B} & Actor only & 46.36 & 24.00 & 24.75 & 65.82 & 40.23 \\
 & Verifier & 46.81 & 22.98 & \textbf{25.65} & 64.50 & 39.99 \\
 & CW Gate & 47.25 & 23.77 & 25.25 & \textbf{66.45} & 40.68 \\
 & \textbf{TOR (Ours)} & \textbf{50.47} & \textbf{24.28} & 25.25 & 66.30 & \textbf{41.58} \\
\bottomrule
\end{tabular*}
\caption{\textbf{Click accuracy (\%) for native GUI-Actor models.} Avg.\ gives equal weight to the four benchmarks. Bold marks the best result in each column for each actor, including ties.}
\label{tab:cross-native}
\end{table*}

\begin{table*}[t]
\centering
\begin{tabular*}{\textwidth}{@{\extracolsep{\fill}}l@{}l@{}c@{}c@{}c@{}c@{}c@{}}
\toprule
\makebox[72pt][l]{\textbf{Actor model}} & \textbf{Method} & \textbf{ScreenSpot-Pro} & \textbf{UI-Vision} & \textbf{GUI-Primitives} & \textbf{WinDeskGround} & \textbf{Avg.} \\
\midrule
\multirow{4}{*}{ShowUI-2B} & Actor only & 7.72 & 6.05 & 16.30 & 12.56 & 10.66 \\
 & Verifier & 14.48 & 8.88 & 16.40 & 20.48 & 15.06 \\
 & CW Gate & 9.93 & 6.65 & 17.40 & 14.85 & 12.21 \\
 & \textbf{TOR (Ours)} & \textbf{20.30} & \textbf{10.77} & \textbf{17.91} & \textbf{38.69} & \textbf{21.92} \\
\specialrule{0.32pt}{2pt}{2pt}
\multirow{4}{*}{OS-Atlas-4B} & Actor only & 3.61 & 8.83 & 10.46 & 28.50 & 12.85 \\
 & Verifier & 6.70 & 11.21 & 12.27 & 32.94 & 15.78 \\
 & CW Gate & 5.82 & 10.13 & 10.56 & 31.62 & 14.53 \\
 & \textbf{TOR (Ours)} & \textbf{16.45} & \textbf{12.64} & \textbf{15.79} & \textbf{43.90} & \textbf{22.20} \\
\specialrule{0.32pt}{2pt}{2pt}
\multirow{4}{*}{GUI-G$^{2}$-3B} & Actor only & 37.00 & 19.16 & 17.71 & 51.60 & 31.37 \\
 & Verifier & 41.11 & 19.95 & 17.81 & 57.94 & 34.20 \\
 & CW Gate & 39.78 & 19.71 & 17.81 & 56.31 & 33.40 \\
 & \textbf{TOR (Ours)} & \textbf{45.86} & \textbf{21.22} & \textbf{18.81} & \textbf{64.32} & \textbf{37.55} \\
\specialrule{0.32pt}{2pt}{2pt}
\multirow{4}{*}{UI-TARS-1.5-7B} & Actor only & 42.06 & 20.30 & 23.14 & 64.54 & 37.51 \\
 & Verifier & 45.86 & 22.57 & 23.84 & 66.05 & 39.58 \\
 & CW Gate & 44.91 & 21.14 & 22.84 & 65.44 & 38.58 \\
 & \textbf{TOR (Ours)} & \textbf{49.65} & \textbf{23.07} & \textbf{24.35} & \textbf{67.65} & \textbf{41.18} \\
\bottomrule
\end{tabular*}
\caption{\textbf{Click accuracy (\%) for external actors.} Each actor generates its own initial and refinement candidates. We use GUI-Actor-Verifier-2B throughout and fix $\tau=0.875$ and $\delta=0.5$ for TOR. Avg.\ weights the four benchmarks equally. Bold marks the best score in each column for each actor.}
\label{tab:cross-external}
\end{table*}

\section{Additional Preliminary Analysis}\label{app:preliminary}

\subsection{Score-Based Partitioning}\label{app:partition}
Figure~\ref{fig:dev600-tree} uses the medians of all 600 examples, with ties in the lower group. We compare actions within each leaf ($n=141,156,303$). Section~\ref{sec:method} gives the separate operating thresholds.

The small-gap and large-gap bars in Figure~\ref{fig:dev600-evidence}a use all 308 and 292 examples in their respective groups. The decision tree first splits on the top score. Of the 297 high-scoring examples, 141 have small gaps and 156 have large gaps. The other 303 examples enter the search comparison regardless of their gap. This is why the two gap groups have different sizes in panels (a) and (c).

\subsection{Counting Changes in Correctness}
\label{app:paired-pilot}
The actor and the top proposal coincide on 73 inputs. We assign these cases a gap of zero and keep them in every applicable denominator. For the 141 high-scoring cases with a small gap, the actor alone is correct four times and the verifier alone is correct twice. Retaining the original click therefore gives two additional hits, or $100(4-2)/141=1.42$ pp. For the 156 high-scoring cases with a large gap, switching fixes 22 errors but introduces ten. This yields a gain of $100(22-10)/156=7.69$ pp.

On the 303 low-scoring inputs, the initial pool contains a hit in 78 cases. Search raises this count to 142. Reranking the expanded pool corrects 45 predictions and spoils ten, raising the number of correct clicks from 53 to 88. These 35 additional hits explain the 11.55 pp gain in Figure~\ref{fig:dev600-evidence}c.

\subsection{Uncertainty in Candidate Miss Rates}
We group the 600 top scores into ten quantile bins, keeping equal scores together. Group sizes range from 55 to 66. For example, the lowest group misses 60 of 66 targets, and the highest misses six of 60. To estimate the intervals in Figure~\ref{fig:dev600-evidence}b, we draw 595 screenshots with replacement from the 595 distinct screenshots, keeping all instructions for each draw. We hold bin membership fixed, recompute each group's miss rate, and report the 2.5th and 97.5th percentiles of 10,000 replicates.

The miss rate need not decrease in each successive bin. For instance, the fourth and fifth groups miss 36 of 57 and 39 of 58 targets, respectively. The contrast between the extremes supports using the score as a search signal. The intervals describe the uncertainty within each group.

\section{Detailed Experimental Results}\label{app:results}

\subsection{Cross-Model Results}\label{app:models}
Tables~\ref{tab:cross-native} and~\ref{tab:cross-external} break down four methods from Table~\ref{tab:cross-model} by benchmark. Each actor supplies its own base and refinement candidates. The average can mask a regression on one benchmark. For example, with Qwen2.5-3B, \textsc{Tor} improves over the actor from 42.82\% to 47.82\% on ScreenSpot-Pro but drops from 23.14\% to 22.23\% on GUI-Primitives.

\begin{table*}[tp]
\centering
\begin{tabular*}{\textwidth}{@{\extracolsep{\fill}}l@{}c@{}c@{}c@{}c@{}c@{}c@{}}
\toprule
& \multicolumn{4}{c}{\textbf{Four-benchmark mean accuracy} (\%)} & \multicolumn{2}{c}{\textbf{TOR gain} (pp)} \\
\cmidrule(lr){2-5}\cmidrule(l){6-7}
\textbf{Verifier} & Actor only & Rerank & CW Gate & \textbf{TOR} & vs.\ Rerank & vs.\ CW Gate \\
\midrule
GUI-Actor-Verifier-2B & 35.18 & 36.14 & 36.05 & \textbf{37.56} & \textbf{+1.42} & +1.51 \\
ICM-r2-7B & 35.18 & 28.88 & 35.21 & \textbf{35.30} & \textbf{+6.43} & +0.09 \\
\bottomrule
\end{tabular*}
\caption{Two verifiers on 3,343 matched GUI-Actor-2B examples. Rerank takes the top proposal.}
\label{tab:cross-verifier-main}
\end{table*}

\begin{table*}[tp]
\centering
\begin{tabular*}{\textwidth}{@{\extracolsep{\fill}}l@{}l@{}c@{}c@{}c@{}c@{}c@{}c@{}}
\toprule
Verifier & Method & Pro & UI-Vision & GP & WDG & Avg. & Pooled \\
\midrule
--- & Actor & 37.07 & 20.57 & 20.32 & 62.76 & 35.18 & 33.14 \\
\midrule
 & Rerank & 39.91 & 19.79 & \textbf{21.33} & 63.54 & 36.14 & 34.79 \\
GUI-Actor-Verifier-2B & CW Gate & 39.53 & 20.57 & 20.02 & 64.06 & 36.05 & 34.37 \\
 & \textbf{\textsc{Tor} (Ours)} & \textbf{42.76} & \textbf{21.61} & 21.03 & \textbf{64.84} & \textbf{37.56} & \textbf{36.40} \\
\midrule
 & Rerank & 30.30 & 14.32 & 20.62 & 50.26 & 28.88 & 27.88 \\
ICM-r2-7B & CW Gate & 36.94 & \textbf{20.57} & 20.32 & \textbf{63.02} & 35.21 & 33.11 \\
 & \textbf{\textsc{Tor} (Ours)} & \textbf{40.10} & 19.79 & \textbf{21.43} & 59.90 & \textbf{35.30} & \textbf{34.49} \\
\bottomrule
\end{tabular*}
\caption{Cross-verifier click accuracy (\%) with GUI-Actor-2B (Qwen2) as the fixed actor. Both verifiers use the same 3,343 examples (1,581 Pro, 384 UI-Vision, 994 GP, and 384 WDG). Avg.\ gives equal weight to each benchmark and Pooled gives equal weight to each example. Bold marks the best result within each verifier block.}
\label{tab:cross-verifier}
\end{table*}

\subsection{Cross-Verifier Results}\label{app:verifiers}
In Table~\ref{tab:cross-verifier}, we fix the actor and inputs to isolate the effect of replacing the verifier. The pooled score weights each example equally, so larger benchmarks contribute more than they do to the benchmark mean.

\begin{table*}[tp]
\centering
\begin{tabular*}{\textwidth}{@{\extracolsep{\fill}}l@{}c@{}c@{}c@{}c@{}c@{}c@{}c@{}c@{}}
\toprule
& \multicolumn{4}{c}{\textbf{Qwen2.5-VL-3B}} & \multicolumn{4}{c}{\textbf{Qwen2.5-VL-7B}} \\
\cmidrule(lr){2-5}\cmidrule(l){6-9}
\textbf{Method} & Pro & UI-Vision & WDG & Avg. & Pro & UI-Vision & WDG & Avg. \\
\midrule
PACE & 38.33 & 15.36 & 32.92 & 28.87 & 45.54 & 20.40 & 37.24 & 34.39 \\
\specialrule{0.32pt}{2pt}{2pt}
GUI-Actor & 42.82 & 22.05 & 42.90 & 35.92 & 46.36 & 24.00 & 40.73 & 37.03 \\
\quad + Rerank & 44.91 & 20.97 & 42.92 & 36.27 & 46.81 & 22.98 & 42.33 & 37.37 \\
\quad + CW Gate & 44.91 & 21.96 & 44.10 & 36.99 & 47.25 & 23.77 & 42.16 & 37.73 \\
\quad + \textbf{TOR (Ours)} & \textbf{47.82} & \textbf{22.39} & \textbf{45.06} & \textbf{38.42} & \textbf{50.47} & \textbf{24.28} & \textbf{43.81} & \textbf{39.52} \\
\bottomrule
\end{tabular*}
\caption{System accuracy (\%) on matched ScreenSpot-Pro, UI-Vision and WinDeskGround (L3--L5) examples. Avg.\ weights each benchmark equally.}
\label{tab:system-comparison}
\end{table*}

\paragraph{Changing the verifier.}
On 3,343 matched examples with GUI-Actor-2B (Table~\ref{tab:cross-verifier-main}), \textsc{Tor} improves reranking from 36.14\% to 37.56\% with the default verifier and from 28.88\% to 35.30\% with ICM-r2-7B \citep{gaia}. The latter result is close to the original actor's 35.18\%. In this setting, the larger gain over reranking mostly reflects recovery from poor replacements.

\begin{table*}[tp]
\centering
\begin{tabular*}{\textwidth}{@{\extracolsep{\fill}}l@{}l@{}c@{}c@{}c@{}c@{}c@{}}
\toprule
& & \multicolumn{4}{c}{\textbf{Click accuracy by benchmark (\%)} $\uparrow$} & \\
\cmidrule(lr){3-6}
\makebox[74pt][l]{\textbf{Actor model}} & \textbf{Method} & ScreenSpot-Pro & UI-Vision & GUI-Primitives & WinDeskGround & \textbf{Avg.} \\
\midrule
\multirow{5}{*}{ShowUI-2B} & Actor only & 7.40 & 7.40 & \underline{16.00} & 11.80 & 10.65 \\
 & GUI-RC & 7.80 & 7.20 & 15.60 & 12.40 & 10.75 \\
 & RegionFocus & 11.20 & 8.00 & 14.20 & 20.20 & 13.40 \\
 & UI-Zoomer & \textbf{24.80} & \underline{11.20} & 9.60 & \textbf{40.00} & \textbf{21.40} \\
\rlap{\color[gray]{.94}\rule[-4pt]{\textwidth}{13.8pt}} & \textbf{TOR (Ours)} & \underline{19.20} & \textbf{12.60} & \textbf{18.00} & \underline{35.00} & \underline{21.20} \\
\specialrule{0.32pt}{3pt}{3pt}
\multirow{5}{*}{OS-Atlas-4B} & Actor only & 2.40 & 10.00 & 11.20 & 24.60 & 12.05 \\
 & GUI-RC & \underline{3.20} & 8.60 & 10.80 & 25.00 & 11.90 \\
 & RegionFocus & \underline{3.20} & \underline{11.00} & \underline{12.20} & \underline{26.20} & \underline{13.15} \\
 & UI-Zoomer & 1.40 & 3.00 & 6.00 & 6.20 & 4.15 \\
\rlap{\color[gray]{.94}\rule[-4pt]{\textwidth}{13.8pt}} & \textbf{TOR (Ours)} & \textbf{16.80} & \textbf{13.80} & \textbf{14.60} & \textbf{40.40} & \textbf{21.40} \\
\specialrule{0.32pt}{3pt}{3pt}
\multirow{5}{*}{GUI-G$^{2}$-3B} & Actor only & 35.80 & 22.40 & \underline{18.40} & 49.20 & 31.45 \\
 & GUI-RC & 36.60 & \underline{22.80} & \underline{18.40} & 50.00 & 31.95 \\
 & RegionFocus & 36.00 & 22.60 & \underline{18.40} & 51.60 & 32.15 \\
 & UI-Zoomer & \underline{41.80} & 18.00 & 17.00 & \textbf{64.00} & \underline{35.20} \\
\rlap{\color[gray]{.94}\rule[-4pt]{\textwidth}{13.8pt}} & \textbf{TOR (Ours)} & \textbf{45.60} & \textbf{25.00} & \textbf{19.00} & \underline{62.80} & \textbf{38.10} \\
\specialrule{0.32pt}{3pt}{3pt}
\multirow{5}{*}{UI-TARS-1.5-7B} & Actor only & 41.80 & 21.60 & \underline{24.20} & 63.40 & 37.75 \\
 & GUI-RC & 38.80 & 20.80 & 23.80 & 62.60 & 36.50 \\
 & RegionFocus & \underline{44.80} & \underline{25.60} & \underline{24.20} & \textbf{64.80} & \underline{39.85} \\
 & UI-Zoomer & 44.60 & 20.00 & 18.20 & 63.40 & 36.55 \\
\rlap{\color[gray]{.94}\rule[-4pt]{\textwidth}{13.8pt}} & \textbf{TOR (Ours)} & \textbf{49.40} & \textbf{26.20} & \textbf{24.80} & \underline{64.60} & \textbf{41.25} \\
\bottomrule
\end{tabular*}
\caption{\textbf{Per-benchmark results for the four external actors in Table~\ref{tab:external-matched}.} All methods use the same 2,000 examples, with 500 per benchmark. Avg.\ is the mean accuracy across the four benchmarks. Within each actor block, bold and underlined values indicate the highest and second-highest scores in each column, including ties.}
\label{tab:external-matched-details}
\end{table*}

\subsection{Cross-Method Results}\label{app:methods}
Table~\ref{tab:external-matched-details} uses 500 examples per benchmark. For UI-TARS, RegionFocus leads on WinDeskGround, while \textsc{Tor} leads on the other three benchmarks.

\begin{figure*}[tp]
\centering
\includegraphics[width=\textwidth]{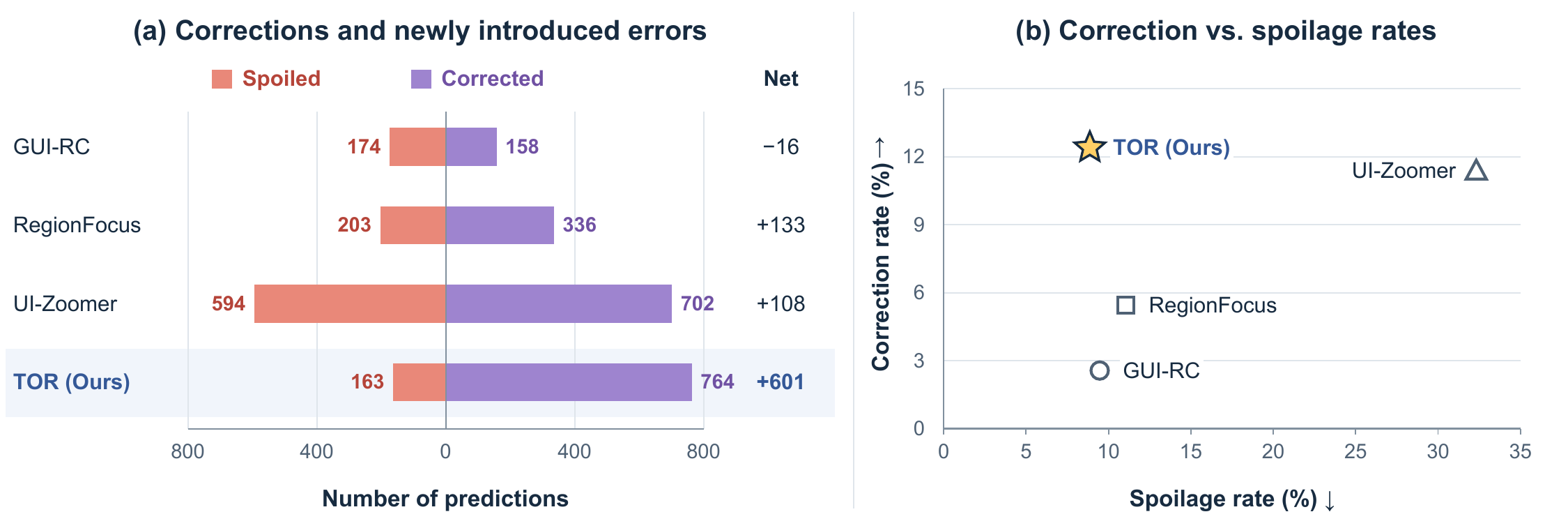}
\caption{Changes to 8,000 original clicks. (a) Net equals corrections minus newly introduced errors. (b) Correction and spoilage rates use the 6,162 original misses and 1,838 hits as denominators, respectively.}
\label{fig:correction-tradeoff}
\end{figure*}

\paragraph{Comparison with released predictions.}
Table~\ref{tab:system-comparison} compares against public PACE predictions \citep{pace} on matched examples from three benchmarks. The Qwen2.5 3B and 7B variants with \textsc{Tor} reach 38.42\% and 39.52\%, respectively, compared with 28.87\% and 34.39\% for the corresponding PACE systems. These comparisons include differences in models and inference budgets.

\begin{table*}[tp]
\centering
\small

\begin{tabular*}{\textwidth}{@{\extracolsep{\fill}}l@{}l@{}c@{}c@{}c@{}c@{}c@{}c@{}}
\toprule
\textbf{Actor model} & \textbf{Source} & \textbf{ScreenSpot-Pro} & \textbf{UI-Vision} & \textbf{GUI-Primitives} & \textbf{WinDeskGround} & \textbf{Avg.} & $\Delta$ \\
\midrule
\multirow{2}{*}{ShowUI-2B} & Shared & \textbf{42.38} & \textbf{19.82} & \textbf{19.32} & \textbf{63.56} & \textbf{36.27} & \multirow{2}{*}{$-14.35$} \\
 & Self & 20.30 & 10.77 & 17.91 & 38.69 & 21.92 &  \\
\specialrule{0.32pt}{2pt}{2pt}
\multirow{2}{*}{OS-Atlas-4B} & Shared & \textbf{41.11} & \textbf{19.45} & \textbf{21.73} & \textbf{62.46} & \textbf{36.19} & \multirow{2}{*}{$-13.99$} \\
 & Self & 16.45 & 12.64 & 15.79 & 43.90 & 22.20 &  \\
\specialrule{0.32pt}{2pt}{2pt}
\multirow{2}{*}{GUI-G$^{2}$-3B} & Shared & \textbf{46.36} & 21.19 & \textbf{21.23} & \textbf{65.55} & \textbf{38.58} & \multirow{2}{*}{$-1.03$} \\
 & Self & 45.86 & \textbf{21.22} & 18.81 & 64.32 & 37.55 &  \\
\specialrule{0.32pt}{2pt}{2pt}
\multirow{2}{*}{UI-TARS-1.5-7B} & Shared & 48.01 & 21.74 & 22.13 & 66.88 & 39.69 & \multirow{2}{*}{$+1.49$} \\
 & Self & \textbf{49.65} & \textbf{23.07} & \textbf{24.35} & \textbf{67.65} & \textbf{41.18} &  \\
\midrule
\multirow{2}{*}{\textit{Average}} & Shared & \textbf{44.47} & \textbf{20.55} & \textbf{21.10} & \textbf{64.61} & \textbf{37.68} & \multirow{2}{*}{$-6.97$} \\
 & Self & 33.06 & 16.92 & 19.22 & 53.64 & 30.71 &  \\
\bottomrule
\end{tabular*}
\caption{\textbf{Effect of candidate source on TOR click accuracy (\%).} GUI-Actor-2B (Shared) or the actor itself (Self) generates both initial and refinement candidates. We keep the original actor click, GUI-Actor-Verifier-2B, and thresholds ($\tau=0.875$, $\delta=0.5$) fixed. Avg.\ is the mean across benchmarks. $\Delta$ reports Self minus Shared in percentage points before rounding. Bold indicates the higher accuracy in each pair.}
\label{tab:candidate-source}
\end{table*}

\subsection{Effect of Candidate Source}\label{app:proposals}
We keep the external click and use GUI-Actor-2B proposals at both stages (Table~\ref{tab:candidate-source}). Mean accuracy rises from 30.71\% to 37.68\%. This 6.97 pp difference exceeds the mean gain from routing alone. ShowUI and OS-Atlas gain 14.35 and 13.99 pp, respectively, with the shared proposals. UI-TARS instead performs better with its own proposals on all four benchmarks, gaining 1.49 pp on average.

\begin{table*}[tp]
\centering
\small

\begin{tabular*}{\textwidth}{@{\extracolsep{\fill}}l@{}c@{}c@{}c@{}c@{}c@{}c@{}c@{}c@{}c@{}}
\toprule
& \multicolumn{3}{c}{\textbf{Active mechanisms}} & \multicolumn{5}{c}{\textbf{Grounding accuracy} (\%)} & \\
\cmidrule(lr){2-4}\cmidrule(lr){5-9}
\textbf{Method} & Trust & Override & Refine & Pro & UI-Vision & GP & WDG & Avg. & Drop (pp) \\
\midrule
Always override & $\times$ & $\checkmark$ & $\checkmark$ & 45.86 & 22.20 & \textbf{23.04} & 64.76 & 38.96 & 0.55 \\
Always trust & $\checkmark$ & $\times$ & $\checkmark$ & 43.99 & 22.14 & 22.48 & 65.26 & 38.47 & 1.04 \\
Skip refinement & $\checkmark$ & $\checkmark$ & $\times$ & 45.07 & 21.50 & 22.59 & 65.15 & 38.57 & 0.94 \\
\midrule
\textbf{TOR (Ours)} & $\checkmark$ & $\checkmark$ & $\checkmark$ & \textbf{47.06} & \textbf{22.44} & 22.76 & \textbf{65.78} & \textbf{39.51} & --- \\
\bottomrule
\end{tabular*}
\caption{\textbf{Decision ablations across four native GUI-Actor models.} Each actor generates its own candidates. Avg.\ weights the four benchmarks equally. Drop measures the decrease in average accuracy relative to full TOR.}
\label{tab:tor-ablation-native}
\end{table*}

\begin{table*}[tp]
\centering
\small

\begin{tabular*}{\textwidth}{@{\extracolsep{\fill}}l@{}c@{}c@{}c@{}c@{}c@{}c@{}c@{}c@{}c@{}}
\toprule
& \multicolumn{3}{c}{\textbf{Active mechanisms}} & \multicolumn{5}{c}{\textbf{Grounding accuracy} (\%)} & \\
\cmidrule(lr){2-4}\cmidrule(lr){5-9}
\textbf{Method} & Trust & Override & Refine & Pro & UI-Vision & GP & WDG & Avg. & Drop (pp) \\
\midrule
Always override & $\times$ & $\checkmark$ & $\checkmark$ & 32.94 & 16.88 & 19.06 & 53.41 & 30.57 & 0.14 \\
Always trust & $\checkmark$ & $\times$ & $\checkmark$ & 28.89 & 15.21 & 18.44 & 48.97 & 27.88 & 2.83 \\
Skip refinement & $\checkmark$ & $\checkmark$ & $\times$ & 26.93 & 15.46 & 18.01 & 44.32 & 26.18 & 4.53 \\
\midrule
\textbf{TOR (Ours)} & $\checkmark$ & $\checkmark$ & $\checkmark$ & \textbf{33.06} & \textbf{16.92} & \textbf{19.22} & \textbf{53.64} & \textbf{30.71} & --- \\
\bottomrule
\end{tabular*}
\caption{\textbf{Decision ablations across four external models.} Each actor generates its own candidates. Avg.\ weights the four benchmarks equally. Drop measures the decrease in average accuracy relative to full TOR.}
\label{tab:tor-ablation-external}
\end{table*}

\section{Ablation and Mechanism Analysis}\label{app:ablation}
We compare the actor families in Tables~\ref{tab:tor-ablation-native} and~\ref{tab:tor-ablation-external}, then examine individual actors.

\begin{table*}[tp]
\centering
\begin{tabular*}{\textwidth}{@{\extracolsep{\fill}}l@{}l@{}c@{}c@{}c@{}c@{}c@{}c@{}c@{}c@{}c@{}}
\toprule
& & \multicolumn{3}{c}{\textbf{Active mechanisms}} & \multicolumn{5}{c}{\textbf{Grounding accuracy} (\%)} & \\
\cmidrule(lr){3-5}\cmidrule(lr){6-10}
\textbf{Actor model} & \textbf{Method} & Trust & Override & Refine & Pro & UI-Vision & GP & WDG & Avg. & Drop \\
\midrule
\multicolumn{11}{@{}l}{\textit{Native GUI-Actor models}} \\
\multirow{4}{*}{Qwen2-2B} & Always override & $\times$ & $\checkmark$ & $\checkmark$ & 42.25 & 20.20 & \textbf{21.63} & 63.88 & 36.99 & 0.19 \\
 & Always trust & $\checkmark$ & $\times$ & $\checkmark$ & 39.15 & 19.04 & 20.32 & 63.18 & 35.42 & 1.76 \\
 & Skip refinement & $\checkmark$ & $\checkmark$ & $\times$ & 40.61 & 19.00 & 20.93 & 64.21 & 36.19 & 0.99 \\
 & \textbf{TOR (Ours)} & $\checkmark$ & $\checkmark$ & $\checkmark$ & \textbf{42.76} & \textbf{20.32} & 21.03 & \textbf{64.61} & \textbf{37.18} & --- \\
\specialrule{0.3pt}{1.6pt}{1.6pt}
\multirow{4}{*}{Qwen2-7B} & Always override & $\times$ & $\checkmark$ & $\checkmark$ & 45.54 & 22.66 & \textbf{22.94} & 64.17 & 38.83 & 0.58 \\
 & Always trust & $\checkmark$ & $\times$ & $\checkmark$ & 43.71 & 21.96 & 21.73 & 63.68 & 37.77 & 1.64 \\
 & Skip refinement & $\checkmark$ & $\checkmark$ & $\times$ & 45.22 & 21.78 & 21.83 & 63.99 & 38.21 & 1.20 \\
 & \textbf{TOR (Ours)} & $\checkmark$ & $\checkmark$ & $\checkmark$ & \textbf{47.19} & \textbf{22.78} & 22.54 & \textbf{65.13} & \textbf{39.41} & --- \\
\specialrule{0.3pt}{1.6pt}{1.6pt}
\multirow{4}{*}{Qwen2.5-3B} & Always override & $\times$ & $\checkmark$ & $\checkmark$ & 47.06 & 21.94 & 22.03 & 65.59 & 39.15 & 0.73 \\
 & Always trust & $\checkmark$ & $\times$ & $\checkmark$ & 44.97 & \textbf{22.71} & \textbf{23.34} & \textbf{67.69} & 39.68 & 0.21 \\
 & Skip refinement & $\checkmark$ & $\checkmark$ & $\times$ & 45.73 & 21.68 & 22.03 & 66.76 & 39.05 & 0.83 \\
 & \textbf{TOR (Ours)} & $\checkmark$ & $\checkmark$ & $\checkmark$ & \textbf{47.82} & 22.39 & 22.23 & 67.08 & \textbf{39.88} & --- \\
\specialrule{0.3pt}{1.6pt}{1.6pt}
\multirow{4}{*}{Qwen2.5-7B} & Always override & $\times$ & $\checkmark$ & $\checkmark$ & 48.58 & 23.98 & \textbf{25.55} & 65.39 & 40.87 & 0.70 \\
 & Always trust & $\checkmark$ & $\times$ & $\checkmark$ & 48.13 & \textbf{24.86} & 24.55 & \textbf{66.49} & 41.01 & 0.57 \\
 & Skip refinement & $\checkmark$ & $\checkmark$ & $\times$ & 48.70 & 23.53 & \textbf{25.55} & 65.62 & 40.85 & 0.73 \\
 & \textbf{TOR (Ours)} & $\checkmark$ & $\checkmark$ & $\checkmark$ & \textbf{50.47} & 24.28 & 25.25 & 66.30 & \textbf{41.58} & --- \\
\midrule
\multicolumn{11}{@{}l}{\textit{External models}} \\
\multirow{4}{*}{ShowUI-2B} & Always override & $\times$ & $\checkmark$ & $\checkmark$ & \textbf{20.37} & \textbf{10.88} & 17.00 & 38.59 & 21.71 & 0.21 \\
 & Always trust & $\checkmark$ & $\times$ & $\checkmark$ & 14.36 & 8.59 & 17.00 & 31.81 & 17.94 & 3.98 \\
 & Skip refinement & $\checkmark$ & $\checkmark$ & $\times$ & 14.04 & 8.60 & 17.30 & 20.30 & 15.06 & 6.86 \\
 & \textbf{TOR (Ours)} & $\checkmark$ & $\checkmark$ & $\checkmark$ & 20.30 & 10.77 & \textbf{17.91} & \textbf{38.69} & \textbf{21.92} & --- \\
\specialrule{0.3pt}{1.6pt}{1.6pt}
\multirow{4}{*}{OS-Atlas-4B} & Always override & $\times$ & $\checkmark$ & $\checkmark$ & 16.38 & 12.32 & \textbf{16.30} & 43.63 & 22.16 & 0.04 \\
 & Always trust & $\checkmark$ & $\times$ & $\checkmark$ & 13.54 & 10.53 & 13.88 & 39.68 & 19.41 & 2.79 \\
 & Skip refinement & $\checkmark$ & $\checkmark$ & $\times$ & 6.58 & 11.03 & 12.98 & 32.93 & 15.88 & 6.32 \\
 & \textbf{TOR (Ours)} & $\checkmark$ & $\checkmark$ & $\checkmark$ & \textbf{16.45} & \textbf{12.64} & 15.79 & \textbf{43.90} & \textbf{22.20} & --- \\
\specialrule{0.3pt}{1.6pt}{1.6pt}
\multirow{4}{*}{GUI-G$^{2}$-3B} & Always override & $\times$ & $\checkmark$ & $\checkmark$ & 45.67 & 21.21 & 18.91 & 64.16 & 37.49 & 0.06 \\
 & Always trust & $\checkmark$ & $\times$ & $\checkmark$ & 42.00 & 20.35 & \textbf{19.22} & 58.30 & 34.96 & 2.59 \\
 & Skip refinement & $\checkmark$ & $\checkmark$ & $\times$ & 40.99 & 20.07 & 17.71 & 57.90 & 34.17 & 3.39 \\
 & \textbf{TOR (Ours)} & $\checkmark$ & $\checkmark$ & $\checkmark$ & \textbf{45.86} & \textbf{21.22} & 18.81 & \textbf{64.32} & \textbf{37.55} & --- \\
\specialrule{0.3pt}{1.6pt}{1.6pt}
\multirow{4}{*}{UI-TARS-1.5-7B} & Always override & $\times$ & $\checkmark$ & $\checkmark$ & 49.34 & \textbf{23.12} & 24.04 & 67.24 & 40.93 & 0.24 \\
 & Always trust & $\checkmark$ & $\times$ & $\checkmark$ & 45.67 & 21.36 & 23.64 & 66.11 & 39.20 & 1.98 \\
 & Skip refinement & $\checkmark$ & $\checkmark$ & $\times$ & 46.11 & 22.13 & 24.04 & 66.15 & 39.61 & 1.57 \\
 & \textbf{TOR (Ours)} & $\checkmark$ & $\checkmark$ & $\checkmark$ & \textbf{49.65} & 23.07 & \textbf{24.35} & \textbf{67.65} & \textbf{41.18} & --- \\
\bottomrule
\end{tabular*}
\caption{\textbf{Decision ablations across eight actors.} Always override and Always trust apply only when $S>\tau$. Skip refinement uses the score-gap rule at all scores. Avg.\ weights benchmarks equally. Drop is full TOR minus the variant in percentage points. Bold marks the best scores per actor before rounding.}
\label{tab:tor-ablation-models}
\end{table*}

\begin{table*}[t]
\centering\small

\begin{tabular*}{\textwidth}{@{\extracolsep{\fill}}l@{}l@{}l@{}c@{}c@{}c@{}c@{}c@{}c@{}c@{}}
\toprule
& & \multicolumn{2}{c}{\textbf{Override rule}} & \multicolumn{5}{c}{\textbf{Grounding accuracy} (\%)} & \\
\cmidrule(lr){3-4}\cmidrule(lr){5-9}
\textbf{Actor model} & \textbf{Method} & Reference point & $\delta$ & Pro & UI-Vision & GP & WDG & Avg. & Drop \\
\midrule
\multicolumn{10}{@{}l}{\textit{Native GUI-Actor models}} \\
\multirow{3}{*}{Qwen2-2B} & Proxy score & Nearest proposal & 0.5 & 42.13 & 20.40 & 20.52 & 64.45 & 36.87 & 0.31 \\
 & Zero margin & Actor click & 0.0 & \textbf{42.76} & \textbf{20.43} & \textbf{21.33} & 64.17 & 37.17 & 0.01 \\
 & \textbf{TOR (Ours)} & Actor click & 0.5 & \textbf{42.76} & 20.32 & 21.03 & \textbf{64.61} & \textbf{37.18} & --- \\
\specialrule{0.3pt}{1.6pt}{1.6pt}
\multirow{3}{*}{Qwen2-7B} & Proxy score & Nearest proposal & 0.5 & 46.81 & 22.57 & \textbf{22.54} & 64.86 & 39.19 & 0.21 \\
 & Zero margin & Actor click & 0.0 & 46.17 & 22.77 & \textbf{22.54} & 64.63 & 39.03 & 0.38 \\
 & \textbf{TOR (Ours)} & Actor click & 0.5 & \textbf{47.19} & \textbf{22.78} & \textbf{22.54} & \textbf{65.13} & \textbf{39.41} & --- \\
\specialrule{0.3pt}{1.6pt}{1.6pt}
\multirow{3}{*}{Qwen2.5-3B} & Proxy score & Nearest proposal & 0.5 & 47.12 & 22.05 & \textbf{22.23} & 66.75 & 39.54 & 0.34 \\
 & Zero margin & Actor click & 0.0 & 47.38 & 22.28 & 22.13 & 66.22 & 39.50 & 0.38 \\
 & \textbf{TOR (Ours)} & Actor click & 0.5 & \textbf{47.82} & \textbf{22.39} & \textbf{22.23} & \textbf{67.08} & \textbf{39.88} & --- \\
\specialrule{0.3pt}{1.6pt}{1.6pt}
\multirow{3}{*}{Qwen2.5-7B} & Proxy score & Nearest proposal & 0.5 & 49.15 & \textbf{24.39} & 24.95 & 66.26 & 41.19 & 0.39 \\
 & Zero margin & Actor click & 0.0 & 49.72 & 24.03 & \textbf{25.45} & 65.89 & 41.27 & 0.30 \\
 & \textbf{TOR (Ours)} & Actor click & 0.5 & \textbf{50.47} & 24.28 & 25.25 & \textbf{66.30} & \textbf{41.58} & --- \\
\midrule
\multicolumn{10}{@{}l}{\textit{External models}} \\
\multirow{3}{*}{ShowUI-2B} & Proxy score & Nearest proposal & 0.5 & 19.61 & 10.40 & 17.61 & 37.65 & 21.31 & 0.60 \\
 & Zero margin & Actor click & 0.0 & \textbf{20.81} & \textbf{10.92} & 17.10 & \textbf{38.78} & 21.90 & 0.02 \\
 & \textbf{TOR (Ours)} & Actor click & 0.5 & 20.30 & 10.77 & \textbf{17.91} & 38.69 & \textbf{21.92} & --- \\
\specialrule{0.3pt}{1.6pt}{1.6pt}
\multirow{3}{*}{OS-Atlas-4B} & Proxy score & Nearest proposal & 0.5 & 15.69 & 12.15 & 15.49 & 43.38 & 21.68 & 0.52 \\
 & Zero margin & Actor click & 0.0 & \textbf{16.57} & \textbf{12.75} & 15.69 & 43.89 & \textbf{22.23} & $-$0.03 \\
 & \textbf{TOR (Ours)} & Actor click & 0.5 & 16.45 & 12.64 & \textbf{15.79} & \textbf{43.90} & 22.20 & --- \\
\specialrule{0.3pt}{1.6pt}{1.6pt}
\multirow{3}{*}{GUI-G$^{2}$-3B} & Proxy score & Nearest proposal & 0.5 & 45.86 & 20.99 & \textbf{18.81} & 64.27 & 37.48 & 0.07 \\
 & Zero margin & Actor click & 0.0 & \textbf{45.98} & 21.21 & \textbf{18.81} & 64.25 & \textbf{37.56} & $-$0.01 \\
 & \textbf{TOR (Ours)} & Actor click & 0.5 & 45.86 & \textbf{21.22} & \textbf{18.81} & \textbf{64.32} & 37.55 & --- \\
\specialrule{0.3pt}{1.6pt}{1.6pt}
\multirow{3}{*}{UI-TARS-1.5-7B} & Proxy score & Nearest proposal & 0.5 & 49.15 & 22.97 & 24.04 & 67.53 & 40.92 & 0.26 \\
 & Zero margin & Actor click & 0.0 & 49.53 & \textbf{23.38} & 24.14 & 67.54 & 41.15 & 0.03 \\
 & \textbf{TOR (Ours)} & Actor click & 0.5 & \textbf{49.65} & 23.07 & \textbf{24.35} & \textbf{67.65} & \textbf{41.18} & --- \\
\bottomrule
\end{tabular*}
\caption{\textbf{Ablations of the override rule.} The proxy uses the nearest proposal in pixel space to score the actor click. Zero margin accepts any positive gap when $S>\tau$. Avg.\ weights benchmarks equally. Drop is full TOR minus the variant in percentage points. Bold marks the best scores per actor before rounding.}
\label{tab:tor-ablation-scoring}
\end{table*}

\subsection{Decision Ablations}\label{app:decisions}
Removing refinement costs 0.94 pp for the native actors and 4.53 pp for the external actors. Forcing Trust on all high-scoring cases costs 1.04 and 2.83 pp, respectively. Always taking the highest-ranked proposal on these cases costs 0.55 and 0.14 pp. Both interventions leave low-scoring cases unchanged.

\paragraph{Individual actors.} Table~\ref{tab:tor-ablation-models} reports each actor separately. Each drop compares an intervention with the full policy on the same inputs. The cost of skipping refinement ranges from 0.73 pp for Qwen2.5-7B to 6.86 pp for ShowUI-2B. The corresponding search frequencies in Figure~\ref{fig:decision-distribution} help explain why the two actors differ.

\subsection{Override Rule}\label{app:override}
In Table~\ref{tab:tor-ablation-scoring}, the proxy scores the nearest proposal in place of the actor click. A zero margin allows any positive gap to trigger replacement.

\subsection{Decision Distribution}\label{app:distribution}
\begin{figure*}[p]
\centering
\includegraphics[width=.80\textwidth]{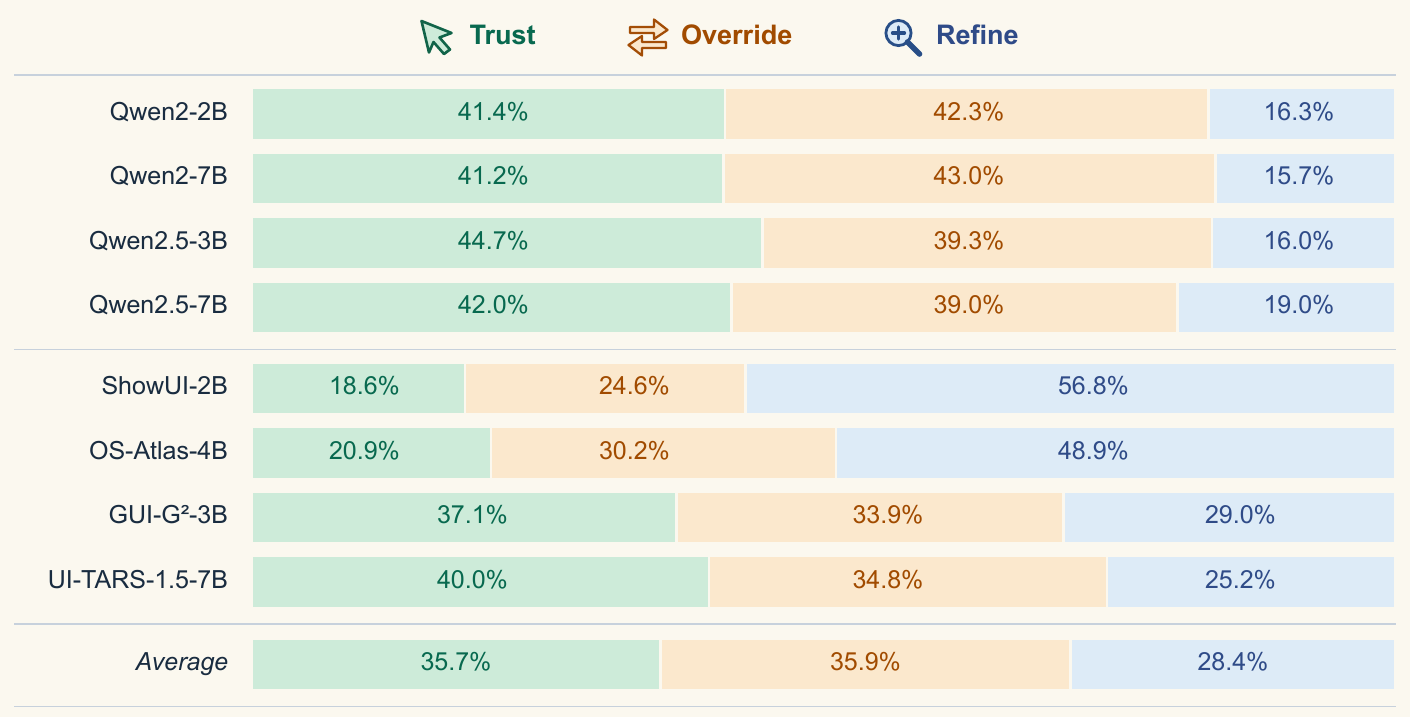}
\caption{Decision shares averaged equally over benchmarks and then actors. We exclude 126 predictions with invalid clicks or empty candidate sets.}
\label{fig:decision-distribution}
\end{figure*}

As Figure~\ref{fig:decision-distribution} shows, search accounts for 56.8\% of ShowUI decisions, compared with 15.7--19.0\% for the four native actors.

\begin{table*}[tp]
\centering
\begin{tabular*}{\textwidth}{@{\extracolsep{\fill}}l@{}c@{}c@{}c@{}c@{}c@{}c@{}c@{}c@{}c@{}}
\toprule
 & \multicolumn{3}{c}{\textbf{Trust}} & \multicolumn{3}{c}{\textbf{Override}} & \multicolumn{3}{c}{\textbf{Refine}} \\
\cmidrule(lr){2-4}\cmidrule(lr){5-7}\cmidrule(l){8-10}
\textbf{Actor model} & \makebox[24pt]{Fixes} & \makebox[24pt]{Harms} & \makebox[24pt]{Net} & \makebox[24pt]{Fixes} & \makebox[24pt]{Harms} & \makebox[24pt]{Net} & \makebox[24pt]{Fixes} & \makebox[24pt]{Harms} & \makebox[24pt]{Net} \\
\midrule
\multicolumn{10}{@{}l}{\textit{Native GUI-Actor models}} \\
Qwen2-2B & 200 & 132 & +68 & 641 & 390 & +251 & 229 & 89 & +140 \\
Qwen2-7B & 257 & 151 & +106 & 680 & 454 & +226 & 291 & 106 & +185 \\
Qwen2.5-3B & 264 & 104 & +160 & 431 & 462 & $-$31 & 198 & 98 & +100 \\
Qwen2.5-7B & 252 & 135 & +117 & 446 & 448 & $-$2 & 256 & 134 & +122 \\
\midrule
\multicolumn{10}{@{}l}{\textit{External models}} \\
ShowUI-2B & 60 & 50 & +10 & 837 & 57 & +780 & 1,843 & 125 & +1,718 \\
OS-Atlas-4B & 126 & 91 & +35 & 664 & 142 & +522 & 1,263 & 100 & +1,163 \\
GUI-G$^{2}$-3B & 85 & 70 & +15 & 720 & 126 & +594 & 785 & 113 & +672 \\
UI-TARS-1.5-7B & 140 & 101 & +39 & 521 & 234 & +287 & 392 & 159 & +233 \\
\midrule
\textit{Native subtotal} & 973 & 522 & +451 & 2,198 & 1,754 & +444 & 974 & 427 & +547 \\
\textit{External subtotal} & 411 & 312 & +99 & 2,742 & 559 & +2,183 & 4,283 & 497 & +3,786 \\
\midrule
\textbf{Total} & 1,384 & 834 & \textbf{+550} & 4,940 & 2,313 & \textbf{+2,627} & 5,257 & 924 & \textbf{+4,333} \\
\bottomrule
\end{tabular*}
\caption{\textbf{Corrections and errors by mechanism across 129,520 predictions.} We compare full TOR with each corresponding ablation in Table~\ref{tab:tor-ablation-models}. Restoring a mechanism can correct a wrong click (Fixes) or spoil a correct one (Harms). Net is fixes minus harms. Counts pool predictions across benchmarks.}
\label{tab:mechanism-counts}
\end{table*}

\begin{figure*}[p]
\centering
\includegraphics[width=\textwidth]{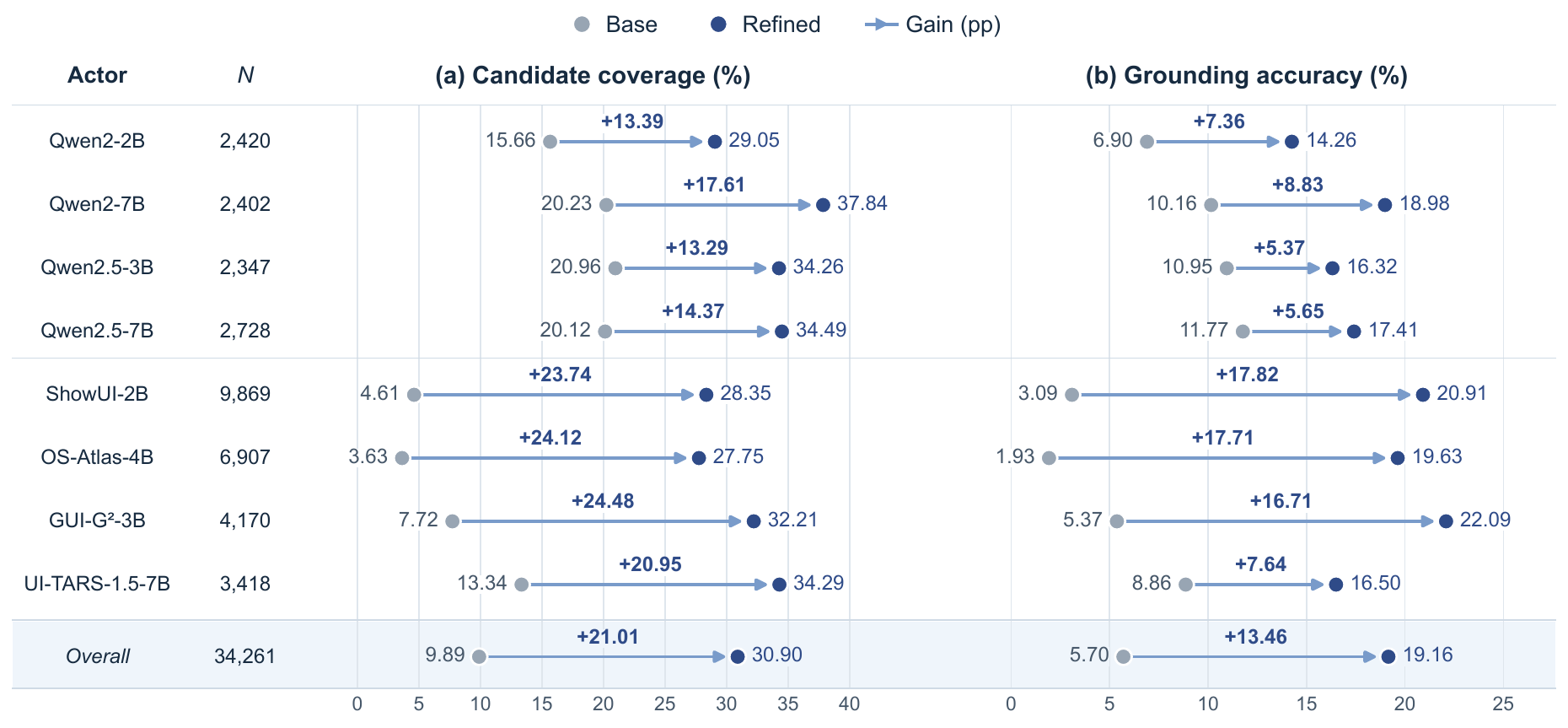}
\caption{Coverage and accuracy for the $N$ predictions per actor routed to refinement. Overall pools all 34,261 predictions. Arrows show gains in pp.}
\label{fig:refine-coverage}
\end{figure*}

\subsection{Corrections and Introduced Errors}\label{app:corrections}
Across all actors (Table~\ref{tab:mechanism-counts}), restoring Trust prevents a net 550 errors, while Override and Refine yield 2,627 and 4,333 net corrections, respectively. Each comparison uses a different ablation as its reference.

\begin{table*}[tp]
\centering
\begin{tabular*}{\textwidth}{@{\extracolsep{\fill}}l@{}c@{}c@{}c@{}c@{}c@{}c@{}c@{}}
\toprule
& \multicolumn{2}{c}{\textbf{Accuracy (\%)}} & \multicolumn{3}{c}{\textbf{Oracle coverage}} & \multicolumn{2}{c}{\textbf{TOR errors (\%)}} \\
\cmidrule(lr){2-3}\cmidrule(lr){4-6}\cmidrule(l){7-8}
\textbf{Actor model} & Actor & TOR & Base (\%) & Refined (\%) & $\Delta$ (pp) & Selection & Missing \\
\midrule
Qwen2-2B & 34.42 & 37.18 & 45.99 & 48.10 & +2.11 & 10.92 & 51.90 \\
Qwen2-7B & 36.60 & 39.41 & 47.96 & 50.42 & +2.45 & 11.01 & 49.58 \\
Qwen2.5-3B & 38.83 & 39.88 & 49.57 & 51.53 & +1.96 & 11.65 & 48.47 \\
Qwen2.5-7B & 40.23 & 41.58 & 50.19 & 52.84 & +2.65 & 11.26 & 47.16 \\
\cmidrule{1-8}
\textit{Native mean} & 37.52 & 39.51 & 48.43 & 50.72 & +2.29 & 11.21 & 49.28 \\
\midrule
ShowUI-2B & 10.66 & 21.92 & 18.31 & 28.57 & +10.26 & 6.65 & 71.43 \\
OS-Atlas-4B & 12.85 & 22.20 & 21.89 & 31.92 & +10.03 & 9.72 & 68.08 \\
GUI-G$^2$-3B & 31.37 & 37.55 & 38.31 & 43.95 & +5.65 & 6.40 & 56.05 \\
UI-TARS-1.5-7B & 37.51 & 41.18 & 45.87 & 50.69 & +4.82 & 9.51 & 49.31 \\
\cmidrule{1-8}
\textit{External mean} & 23.10 & 30.71 & 31.09 & 38.78 & +7.69 & 8.07 & 61.22 \\
\midrule
\rlap{\color[gray]{.94}\rule[-4pt]{\textwidth}{13.7pt}}\textbf{Overall} & \textbf{30.31} & \textbf{35.11} & \textbf{39.76} & \textbf{44.75} & \textbf{+4.99} & \textbf{9.64} & \textbf{55.25} \\
\bottomrule
\end{tabular*}
\caption{\textbf{Oracle coverage and error breakdown across eight actors.} Base counts a hit if the original click or any initial proposal falls inside the target. Refined adds candidates only when TOR triggers refinement ($\delta=0.50$, $\tau=0.875$). $\Delta$ is the coverage gain. Selection counts incorrect predictions despite an available hit. Missing counts cases with no hit in the final pool. Both error rates use all examples as the denominator and follow the benchmark averaging in Table~\ref{tab:cross-model}.}
\label{tab:oracle-coverage}
\end{table*}

\subsection{Coverage after Refinement}\label{app:pool}

Coverage counts inputs with at least one correct point in the pool. Let $C(P)$ be this fraction and $L(P)$ the fraction with a correct point but an incorrect top-ranked choice. For a reranker selecting from $P$, accuracy is $A_{\rm rank}(P)=C(P)-L(P)$. On the same triggered inputs, the gain therefore satisfies
\begin{equation}
\begin{aligned}
A_{\rm rank}(B^+)-A_{\rm rank}(B)
  &= \big[C(B^+)-C(B)\big]\\
  &\quad-\big[L(B^+)-L(B)\big].
\end{aligned}
\label{eq:tor-pool}
\end{equation}
Among the 34,261 predictions routed to refinement, coverage rises from 9.89\% to 30.90\% and top-ranked accuracy from 5.70\% to 19.16\% (Figure~\ref{fig:refine-coverage} in Appendix~\ref{app:pool}). The pool gains 21.01 pp in coverage, while the fraction with an available but unselected hit rises from 4.19\% to 11.74\%. This accounts for the 7.55 pp difference between the coverage and accuracy gains.

Figure~\ref{fig:refine-coverage} compares the same inputs before and after search for each actor. For GUI-G$^2$-3B, the expanded pool contains a hit on 1,343 of 4,170 inputs, up from 322. The verifier selects a hit on 921 inputs, up from 224. For UI-TARS-1.5-7B, coverage also increases by more than 20 pp, yet accuracy rises by only 7.64 pp. Equation~\ref{eq:tor-pool} separates these changes. On UI-TARS, 608 of the 1,172 expanded pools with a hit still yield an incorrect click.

\subsection{Oracle Analysis}\label{app:oracle}
An oracle choosing among the original click and base proposals reaches 39.76\%. Adding proposals on triggered inputs raises this to 44.75\% (Table~\ref{tab:oracle-coverage}). Selection accounts for 9.64 pp of error and missing candidates for 55.25 pp.

\begin{table*}[tp]
\centering
\begin{tabular*}{\textwidth}{@{\extracolsep{\fill}}r@{}c@{}c@{}c@{}r@{}c@{}c@{}c@{}c@{}}
\toprule
\multicolumn{4}{c}{\textbf{Override margin} ($\tau=0.875$)} & \multicolumn{5}{c}{\textbf{Refinement threshold} ($\delta=0.5$)} \\
\cmidrule(r){1-4}\cmidrule(l){5-9}
$\delta$ & Native & External & Avg. & $\tau$ & Native & External & Avg. & Rate \\
\midrule
$-0.50$ & 39.17 & 30.70 & 34.93 & $0.500$ & 39.14 & 30.11 & 34.63 & 18.76 \\
$0.00$ & 39.24 & 30.71 & 34.98 & $0.625$ & 39.26 & 30.34 & 34.80 & 21.23 \\
$0.25$ & 39.37 & \textbf{30.75} & 35.06 & $0.750$ & 39.39 & 30.54 & 34.97 & 23.84 \\
\midrule
\noalign{\vbox to 0pt{\color{black!7}\hrule width\textwidth height\dimexpr\ht\strutbox+\dp\strutbox\relax\vss}}
\textbf{0.50} & 39.51 & 30.71 & 35.11 & \textbf{0.875} & 39.51 & 30.71 & 35.11 & 26.45 \\
\midrule
$0.75$ & 39.56 & 30.64 & 35.10 & $1.000$ & 39.65 & 30.88 & 35.26 & 29.19 \\
$1.00$ & \textbf{39.68} & 30.57 & \textbf{35.13} & $1.125$ & 39.79 & 31.05 & 35.42 & 31.93 \\
$1.50$ & 39.64 & 30.38 & 35.01 & $1.250$ & 39.94 & 31.15 & 35.54 & 34.65 \\
$2.00$ & 39.56 & 30.10 & 34.83 & $1.375$ & 40.08 & 31.31 & 35.69 & 37.33 \\
$3.00$ & 39.21 & 29.53 & 34.37 & $1.500$ & \textbf{40.23} & \textbf{31.47} & \textbf{35.85} & 39.97 \\
\bottomrule
\end{tabular*}
\caption{Threshold sensitivity. Rate pools refinement decisions across all predictions. Shading marks the main setting and bold indicates column maxima.}
\label{tab:thresholds}
\end{table*}

\begin{table*}[tp]
\centering
\small

\begin{tabular*}{\textwidth}{@{\extracolsep{\fill}}r@{}c@{}c@{}c@{}c@{}c@{}c@{}c@{}c@{}c@{}}
\toprule
& \multicolumn{4}{c}{\textbf{GUI-Actor}} & \multicolumn{4}{c}{\textbf{External models}} & \multicolumn{1}{c}{\textbf{Overall}} \\
\cmidrule(lr){2-5}\cmidrule(lr){6-9}\cmidrule(l){10-10}
$\delta$ & Q2-2B & Q2-7B & Q2.5-3B & Q2.5-7B & ShowUI & Atlas & GUI-G$^2$ & TARS & Avg. \\
\midrule
$-12.00$ & 36.99 & 38.83 & 39.15 & 40.87 & 21.71 & 22.16 & 37.49 & 40.93 & 34.77 \\
$-10.00$ & 36.99 & 38.83 & 39.15 & 40.87 & 21.71 & 22.16 & 37.49 & 40.93 & 34.77 \\
$-8.00$ & 36.99 & 38.83 & 39.15 & 40.87 & 21.71 & 22.16 & 37.49 & 40.93 & 34.77 \\
$-6.00$ & 36.99 & 38.83 & 39.15 & 40.87 & 21.71 & 22.16 & 37.49 & 40.93 & 34.77 \\
$-5.00$ & 36.99 & 38.83 & 39.15 & 40.87 & 21.71 & 22.16 & 37.49 & 40.93 & 34.77 \\
$-4.00$ & 36.99 & 38.83 & 39.15 & 40.89 & 21.72 & 22.19 & 37.49 & 40.93 & 34.77 \\
$-3.00$ & 36.99 & 38.85 & 39.16 & 40.91 & 21.74 & 22.21 & 37.52 & 40.93 & 34.79 \\
$-2.00$ & 36.98 & 38.86 & 39.18 & 40.92 & 21.76 & 22.23 & 37.55 & 40.98 & 34.81 \\
$-1.50$ & 36.98 & 38.95 & 39.21 & 40.99 & 21.81 & 22.25 & 37.55 & 41.01 & 34.84 \\
$-1.00$ & 36.98 & 39.03 & 39.21 & 41.09 & 21.83 & \textbf{22.29} & 37.57 & 41.04 & 34.88 \\
$-0.75$ & 37.00 & 39.05 & 39.20 & 41.09 & 21.82 & 22.27 & 37.57 & 41.03 & 34.88 \\
$-0.50$ & 37.02 & 39.12 & 39.34 & 41.20 & 21.85 & 22.27 & 37.57 & 41.09 & 34.93 \\
$-0.25$ & 37.12 & 39.04 & 39.38 & 41.25 & 21.87 & 22.25 & 37.58 & 41.12 & 34.95 \\
$-0.10$ & 37.18 & 39.01 & 39.45 & 41.26 & 21.90 & 22.27 & 37.57 & 41.15 & 34.97 \\
$0.00$ & 37.17 & 39.03 & 39.50 & 41.27 & 21.90 & 22.23 & 37.56 & 41.15 & 34.98 \\
$0.10$ & 37.17 & 39.03 & 39.50 & 41.27 & 21.90 & 22.23 & 37.56 & 41.15 & 34.98 \\
$0.25$ & 37.16 & 39.20 & 39.64 & 41.47 & \textbf{21.92} & 22.25 & \textbf{37.59} & \textbf{41.22} & 35.06 \\
\midrule
\noalign{\vbox to 0pt{\color{black!7}\hrule width\textwidth height\dimexpr\ht\strutbox+\dp\strutbox\relax\vss}}
\textbf{0.50} & 37.18 & 39.41 & 39.88 & 41.58 & 21.92 & 22.20 & 37.55 & 41.18 & 35.11 \\
\midrule
$0.75$ & \textbf{37.25} & 39.33 & 40.05 & 41.59 & 21.81 & 22.20 & 37.48 & 41.05 & 35.10 \\
$1.00$ & 37.21 & 39.41 & 40.27 & \textbf{41.83} & 21.67 & 22.19 & 37.47 & 40.96 & \textbf{35.13} \\
$1.50$ & 36.86 & \textbf{39.46} & \textbf{40.45} & 41.80 & 21.38 & 21.92 & 37.36 & 40.88 & 35.01 \\
$2.00$ & 36.70 & 39.35 & 40.37 & 41.81 & 20.80 & 21.74 & 37.20 & 40.68 & 34.83 \\
$2.50$ & 36.57 & 39.03 & 40.34 & 41.61 & 20.24 & 21.42 & 36.90 & 40.57 & 34.58 \\
$3.00$ & 36.34 & 38.81 & 40.16 & 41.51 & 19.84 & 21.20 & 36.72 & 40.37 & 34.37 \\
$4.00$ & 36.02 & 38.38 & 39.91 & 41.28 & 18.99 & 20.62 & 36.31 & 40.03 & 33.94 \\
$6.00$ & 35.52 & 37.88 & 39.75 & 41.01 & 18.17 & 19.74 & 35.43 & 39.48 & 33.37 \\
$8.00$ & 35.42 & 37.79 & 39.68 & 41.01 & 17.98 & 19.45 & 35.07 & 39.23 & 33.20 \\
$10.00$ & 35.42 & 37.77 & 39.68 & 41.01 & 17.94 & 19.41 & 34.98 & 39.20 & 33.17 \\
$12.00$ & 35.42 & 37.77 & 39.68 & 41.01 & 17.94 & 19.41 & 34.96 & 39.20 & 33.17 \\
\bottomrule
\end{tabular*}
\caption{\textbf{Override margin sweep} at $\tau=0.875$. Each actor generates its own candidates. Scores report mean accuracy (\%) over four benchmarks. Shading marks the default. Bold marks column maxima before rounding.}
\label{tab:sweep-delta}
\end{table*}

\begin{table*}[tp]
\centering
\small

\begin{tabular*}{\textwidth}{@{\extracolsep{\fill}}r@{}c@{}c@{}c@{}c@{}c@{}c@{}c@{}c@{}c@{}c@{}}
\toprule
& \multicolumn{4}{c}{\textbf{GUI-Actor}} & \multicolumn{4}{c}{\textbf{External models}} & \multicolumn{2}{c}{\textbf{Overall}} \\
\cmidrule(lr){2-5}\cmidrule(lr){6-9}\cmidrule(l){10-11}
$\tau$ & Q2-2B & Q2-7B & Q2.5-3B & Q2.5-7B & ShowUI & Atlas & GUI-G$^2$ & TARS & Avg. & Rate \\
\midrule
$0.500$ & 36.81 & 39.00 & 39.56 & 41.18 & 21.14 & 21.43 & 36.96 & 40.92 & 34.63 & 18.76 \\
$0.625$ & 36.96 & 39.17 & 39.62 & 41.31 & 21.40 & 21.84 & 37.12 & 41.02 & 34.80 & 21.23 \\
$0.750$ & 37.08 & 39.33 & 39.76 & 41.41 & 21.75 & 22.03 & 37.32 & 41.08 & 34.97 & 23.84 \\
\midrule
\noalign{\vbox to 0pt{\color{black!7}\hrule width\textwidth height\dimexpr\ht\strutbox+\dp\strutbox\relax\vss}}
\textbf{0.875} & 37.18 & 39.41 & 39.88 & 41.58 & 21.92 & 22.20 & 37.55 & 41.18 & 35.11 & 26.45 \\
\midrule
$1.000$ & 37.30 & 39.62 & 39.93 & 41.75 & 22.09 & 22.39 & 37.74 & 41.29 & 35.26 & 29.19 \\
$1.125$ & 37.31 & 39.87 & 40.07 & 41.89 & 22.32 & 22.74 & 37.85 & 41.30 & 35.42 & 31.93 \\
$1.250$ & 37.42 & 40.06 & 40.21 & 42.06 & 22.42 & 22.92 & 37.98 & 41.28 & 35.54 & 34.65 \\
$1.375$ & 37.55 & 40.24 & 40.19 & 42.32 & 22.64 & 23.11 & 38.15 & 41.34 & 35.69 & 37.33 \\
$1.500$ & \textbf{37.61} & \textbf{40.55} & \textbf{40.33} & \textbf{42.43} & \textbf{22.80} & \textbf{23.29} & \textbf{38.28} & \textbf{41.49} & \textbf{35.85} & 39.97 \\
\bottomrule
\end{tabular*}
\caption{\textbf{Refinement threshold sweep} at $\delta=0.5$. Rate is the percentage of all 129,520 actor--example pairs that trigger refinement. Each actor generates its own candidates. Scores report mean accuracy (\%) over four benchmarks. Shading marks the default. Bold marks column maxima before rounding.}
\label{tab:sweep-tau}
\end{table*}

\section{Hyperparameter Sensitivity and Transfer}\label{app:thresholds}

\subsection{Override Margin}\label{app:margin}
At fixed $\tau$, $\delta$ affects replacement alone. The search set stays fixed (Table~\ref{tab:sweep-delta}).

\subsection{Refinement Threshold}\label{app:search}
The search rate increases with $\tau$, reaching 26.45\% at $\tau=0.875$ (Table~\ref{tab:sweep-tau}).

\begin{figure*}[tp]
\centering
\includegraphics[width=.95\textwidth]{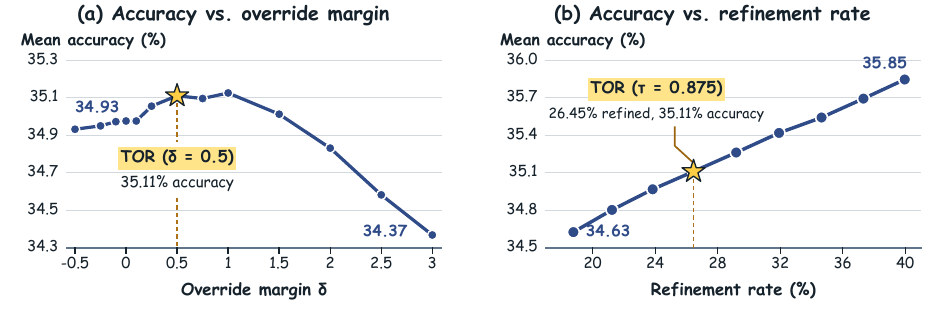}
\caption{Mean accuracy over eight actors and four benchmarks as we vary (a) $\delta$ at $\tau=0.875$ and (b) $\tau$ at $\delta=0.5$. Stars mark the main setting.}
\label{fig:tau-rate}
\end{figure*}

\begin{figure*}[tp]
\centering
\includegraphics[width=\textwidth]{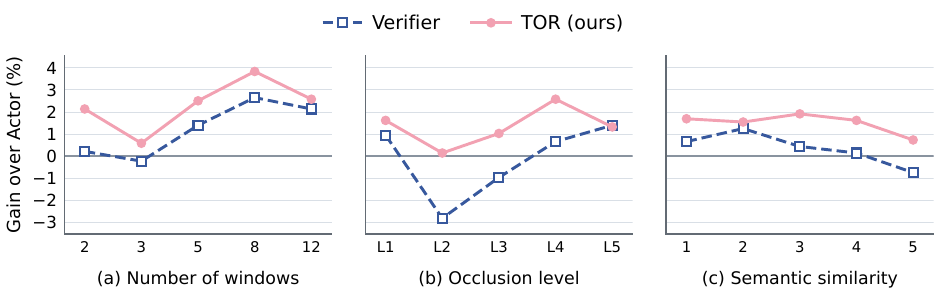}
\caption{Gains over GUI-Actor-2B on WinDeskGround (1,356 queries per condition). In (b), L1--L5 denote target visibility of 100\%, 80--90\%, 70--80\%, 50--70\%, and 30--50\%, respectively.}
\label{fig:wdg-sensitivity}
\end{figure*}

\begin{table*}[t]
\centering\small

\begin{tabular*}{\textwidth}{@{\extracolsep{\fill}}l@{}c@{}c@{}c@{}c@{}c@{}c@{}c@{}c@{}c@{}}
\toprule
& \multicolumn{2}{c}{\textbf{Fixed TOR}} & \multicolumn{2}{c}{\textbf{Margin transfer}} & \multicolumn{3}{c}{\textbf{Joint transfer}} & \multicolumn{2}{c}{\textbf{Target tuning}} \\
\cmidrule(lr){2-3}\cmidrule(lr){4-5}\cmidrule(lr){6-8}\cmidrule(l){9-10}
\textbf{Held-out benchmark} & Acc. & Rate & $\delta$ & Acc. & $(\delta,\tau)$ & Acc. & Rate & Acc. & Gap \\
\midrule
ScreenSpot-Pro & 40.06 & 26.23 & 1.00 & 39.96 & $(1.00,1.500)$ & \textbf{41.61} & 38.49 & 41.63 & 0.02 \\
UI-Vision & 19.68 & 35.41 & 1.00 & 19.69 & $(1.00,1.500)$ & \textbf{20.32} & 56.73 & 20.35 & 0.03 \\
GUI-Primitives & 20.99 & 31.94 & 1.00 & 20.98 & $(1.00,1.500)$ & \textbf{21.14} & 53.60 & 21.14 & 0.00 \\
WinDeskGround & 59.71 & 19.79 & 0.50 & 59.71 & $(1.00,1.500)$ & \textbf{60.55} & 27.30 & 60.58 & 0.03 \\
\midrule
\rlap{\color[gray]{.94}\rule[-4.2pt]{\textwidth}{14.2pt}}\textit{Overall} & 35.11 & 26.45 & --- & 35.08 & --- & \textbf{35.91} & 39.97 & 35.92 & 0.02 \\
\bottomrule
\end{tabular*}
\caption{\textbf{Leave-one-benchmark-out threshold transfer across eight actors.} Each fold selects one setting on the other three benchmarks by maximizing mean accuracy. Fixed TOR uses $(\delta,\tau)=(0.50,0.875)$. Margin transfer keeps $\tau$ fixed and thus preserves the refinement rate. Joint transfer searches all 261 settings. Target tuning uses held-out labels for reference only. Gap is target-tuned accuracy minus joint transfer accuracy (percentage points). Overall accuracy (\%) weights benchmarks equally. Rate (\%) pools refinement decisions across examples and actors.}
\label{tab:threshold-transfer}
\end{table*}

\begin{table*}[tp]
\centering
\small

\begin{tabular*}{\textwidth}{@{\extracolsep{\fill}}l@{}c@{}c@{}c@{}c@{}c@{}c@{}c@{}c@{}c@{}}
\toprule
& \multicolumn{5}{c}{\textbf{Grounding accuracy} (\%) $\uparrow$} & \multicolumn{2}{c}{\textbf{TOR}} & \multicolumn{2}{c}{\textbf{TOR vs.\ Always}} \\
\cmidrule(lr){2-6}\cmidrule(lr){7-8}\cmidrule(l){9-10}
\textbf{Actor model} & Actor & Skip & Random & Always & \textbf{TOR} & \shortstack{$\Delta$ vs.\ Random\\(pp) $\uparrow$} & \shortstack{Refine\\rate (\%)} & \shortstack{Reduction\\(\%) $\uparrow$} & \shortstack{Relative\\efficiency $\uparrow$} \\
\midrule
\multicolumn{10}{@{}l}{\textit{GUI-Actor models}} \\
Qwen2-2B & 33.65 & 35.15 & 35.51 & 37.45 & \textbf{36.10} & $+0.59$ & 15.60 & 84.40 & 2.65$\times$ \\
Qwen2-7B & 36.25 & 38.05 & 38.68 & 42.65 & \textbf{38.95} & $+0.27$ & 13.70 & 86.30 & 1.43$\times$ \\
Qwen2.5-3B & 38.30 & 38.60 & 39.05 & 41.45 & \textbf{39.35} & $+0.30$ & 15.65 & 84.35 & 1.68$\times$ \\
Qwen2.5-7B & 40.65 & 41.05 & 41.60 & 44.00 & \textbf{41.70} & $+0.10$ & 18.80 & 81.20 & 1.17$\times$ \\
\cmidrule{1-10}
\textit{Native mean} & 37.21 & 38.21 & 38.71 & 41.39 & \textbf{39.03} & $+0.32$ & 15.94 & 84.06 & 1.61$\times$ \\
\midrule
\multicolumn{10}{@{}l}{\textit{External models}} \\
ShowUI-2B & 10.65 & 14.60 & 19.90 & 23.75 & \textbf{21.20} & $+1.30$ & 57.95 & 42.05 & 1.24$\times$ \\
OS-Atlas-4B & 12.05 & 15.20 & 19.49 & 23.70 & \textbf{21.40} & $+1.91$ & 50.50 & 49.47 & 1.44$\times$ \\
GUI-G$^{2}$-3B & 31.45 & 34.05 & 35.67 & 39.45 & \textbf{38.10} & $+2.43$ & 29.95 & 69.94 & 2.50$\times$ \\
UI-TARS-1.5-7B & 37.75 & 39.40 & 40.01 & 42.05 & \textbf{41.25} & $+1.24$ & 23.00 & 76.95 & 3.03$\times$ \\
\cmidrule{1-10}
\textit{External mean} & 22.98 & 25.81 & 28.77 & 32.24 & \textbf{30.49} & $+1.72$ & 40.35 & 59.59 & 1.80$\times$ \\
\specialrule{0.7pt}{3pt}{3pt}
\textbf{Overall} & 30.09 & 32.01 & 33.74 & 36.81 & \textbf{34.76} & \textbf{\boldmath $+1.02$} & 28.14 & \textbf{\boldmath 71.84} & \textbf{\boldmath 2.03$\times$} \\
\bottomrule
\end{tabular*}
\caption{\textbf{Accuracy and efficiency of selective refinement.} Each actor uses the same 2,000 examples (500 per benchmark). Random reports expected accuracy with the same number of refinements as TOR for each actor. Reduction measures the fraction of refinement calls saved relative to Always. Relative efficiency compares the accuracy gain over Skip per refinement for TOR and Always. Group ratios use pooled counts. We retain 12 cases with an invalid actor click or no candidates in the accuracy denominator and exclude them from refinement.}
\label{tab:efficiency-eight}
\end{table*}

\subsection{Cross-Benchmark Transfer}\label{app:transfer}
All four folds choose $(\delta,\tau)=(1.0,1.5)$ on the other three benchmarks. This gives 35.91\%, versus 35.92\% with target tuning (Table~\ref{tab:threshold-transfer}). Transferring only $\delta$ at $\tau=0.875$ yields 35.08\% with fewer searches.

\begin{figure*}[tp]
\centering
\includegraphics[width=.97\textwidth]{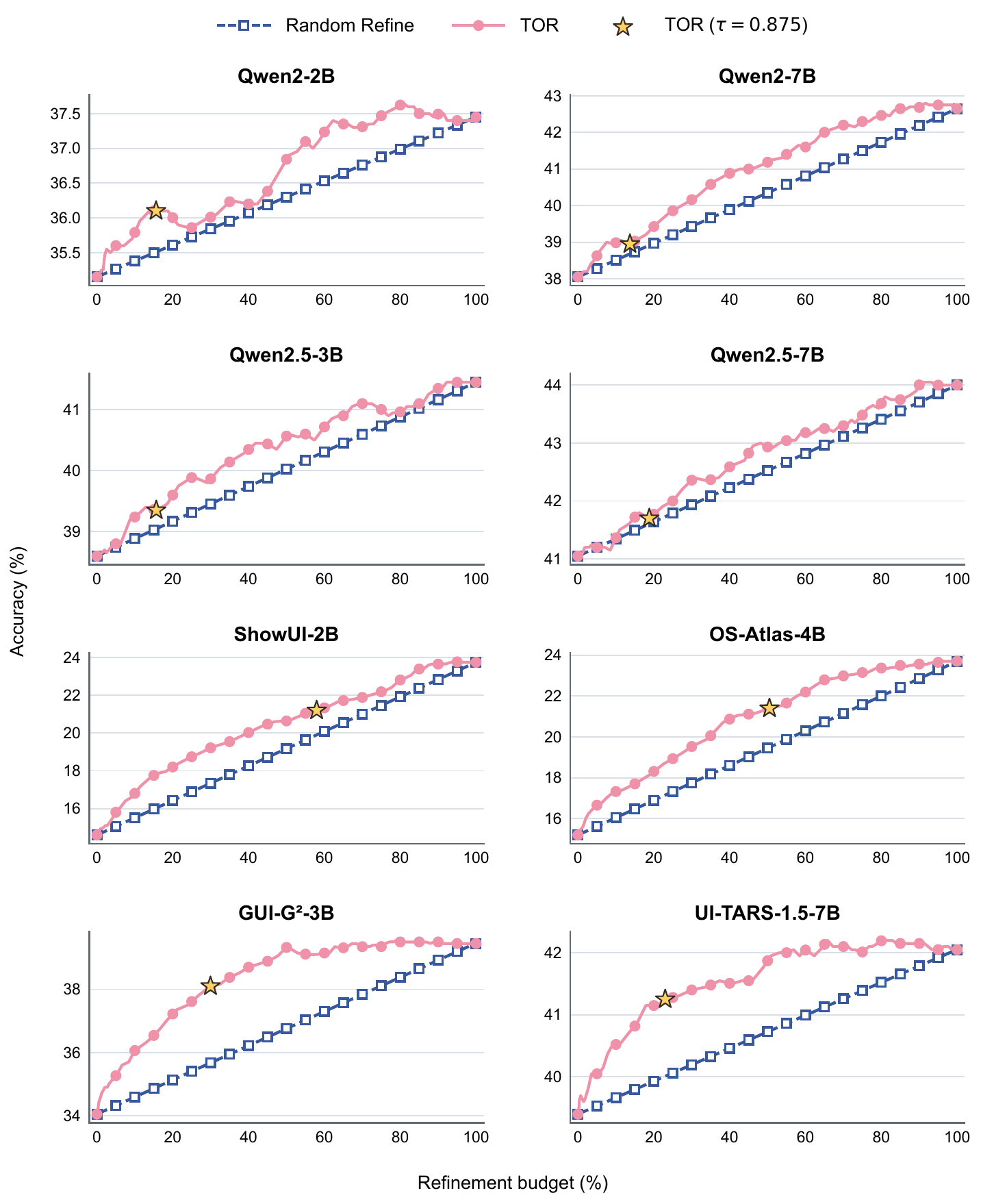}
\caption{\textbf{Accuracy across search budgets by actor.} Each panel shows one actor from Figure~\ref{fig:refinement-budget}. Stars mark the refinement rate and accuracy at $\tau=0.875$ for each actor.}
\label{fig:refinement-budget-actors}
\end{figure*}

\begin{figure*}[t]
\centering
\definecolor{ink}{HTML}{162637}
\definecolor{orig}{HTML}{005AB5}
\definecolor{best}{HTML}{CC4800}
\definecolor{fine}{HTML}{007354}
\definecolor{border}{HTML}{A9B2BA}
\newcommand{\startpt}[2]{\draw[white,line width=5pt] (#1,#2) circle (10pt);\draw[orig,line width=3pt] (#1,#2) circle (10pt);}
\newcommand{\toppt}[2]{\draw[white,line width=5pt] (#1,#2) ++(0,-10)--++(10,10)--++(-10,10)--++(-10,-10)--cycle;\draw[best,line width=3pt] (#1,#2) ++(0,-10)--++(10,10)--++(-10,10)--++(-10,-10)--cycle;}
\newcommand{\finish}[2]{\draw[white,line width=6pt] (#1,#2) circle (13pt);\draw[fine,line width=3.4pt] (#1,#2) circle (13pt);\fill[fine] (#1,#2) circle (3pt);}
\footnotesize
\newcommand{\torcase}[4]{%
  \begin{minipage}[t]{0.312\textwidth}
  \centering\textit{#1}\par\vspace{2pt}
  \resizebox{\linewidth}{!}{%
    \begin{tikzpicture}[x=1pt,y=-1pt,inner sep=0pt,outer sep=0pt]
    \node[anchor=north west] at (0,68) {\includegraphics[width=300pt]{figures/cases/#2.pdf}};
    \draw[border] (0,68) rectangle (300,218);
    #3
    \end{tikzpicture}}\par\vspace{2pt}
  #4\par
  \end{minipage}%
}
\begin{tabular*}{\textwidth}{@{\extracolsep{\fill}}ccc@{}}
\multicolumn{3}{@{}l@{}}{\makebox[\textwidth][l]{\textbf{(a) Trust}\hfill $S>\tau,\ \Delta\leq\delta$ \quad Keep the original click}} \\
\midrule
\torcase{Install VMware Fusion}{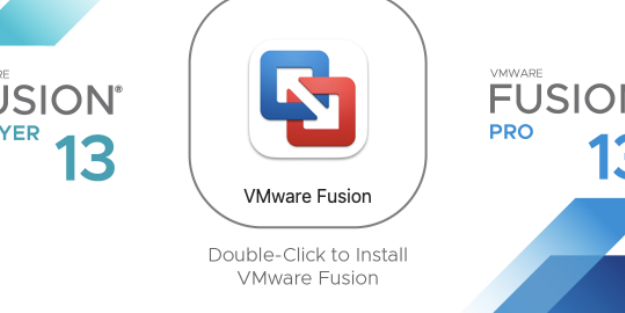}{\toppt{145.65}{204.19}\startpt{125.36}{138.72}}{$s(a)=1.125,\ S=1.375,\ \Delta=0.25$} &
\torcase{Open the Snapshots dialog}{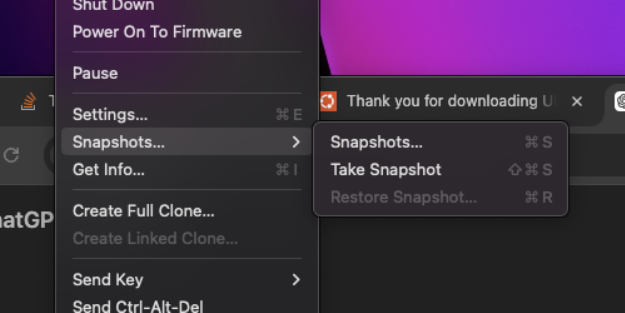}{\toppt{54.8}{139.55}\startpt{176.09}{139.55}}{$s(a)=2.25,\ S=2.25,\ \Delta=0$} &
\torcase{Choose a workfile structure}{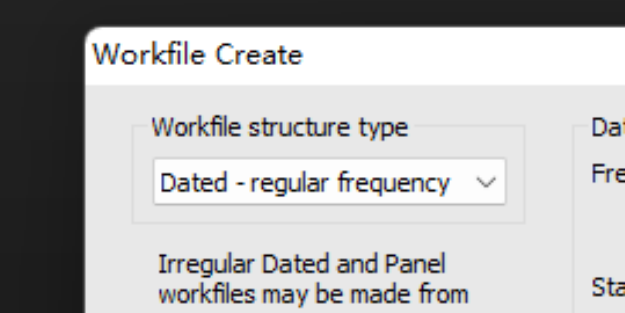}{\toppt{87.18}{135.68}\startpt{149.32}{148.29}}{$s(a)=3.375,\ S=3.875,\ \Delta=0.5$} \\\noalign{\vskip 10pt}
\multicolumn{3}{@{}l@{}}{\makebox[\textwidth][l]{\textbf{(b) Override}\hfill $S>\tau,\ \Delta>\delta$ \quad Switch to the best proposal}} \\
\midrule
\torcase{View images as a list}{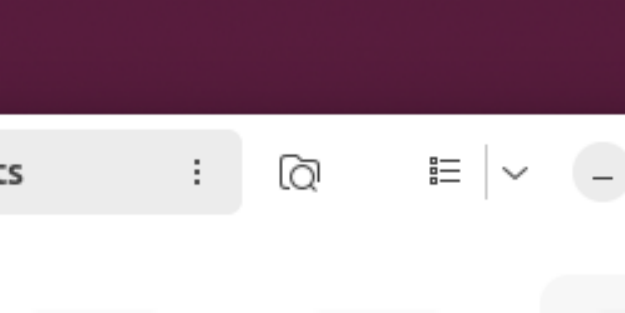}{\toppt{215.19}{152.24}\startpt{99.14}{144.33}}{$s(a)=-1,\ S=2.75,\ \Delta=3.75$} &
\torcase{Create a Word document}{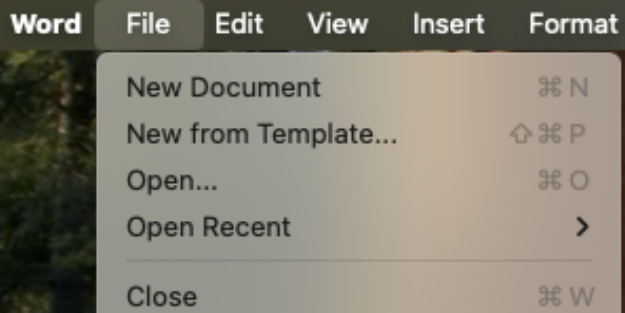}{\toppt{136.47}{117.1}\startpt{67.68}{93.61}}{$s(a)=-1.125,\ S=4.5,\ \Delta=5.625$} &
\torcase{Apply the Normal style}{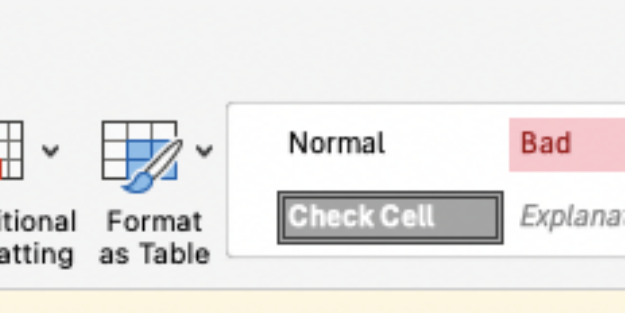}{\toppt{188.32}{149.98}\startpt{98.3}{152.53}}{$s(a)=1.375,\ S=2.75,\ \Delta=1.375$} \\\noalign{\vskip 10pt}
\multicolumn{3}{@{}l@{}}{\makebox[\textwidth][l]{\textbf{(c) Refine}\hfill $S\leq\tau$ \quad Search for a better click}} \\
\midrule
\torcase{Insert an icon in Word}{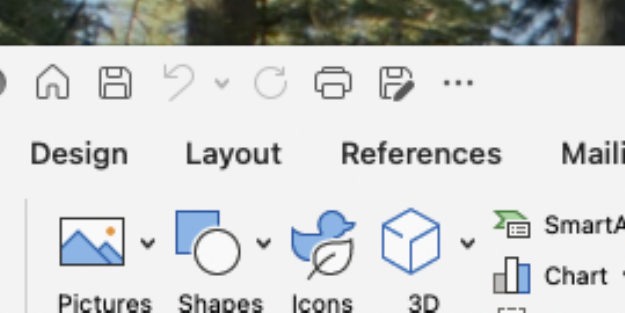}{\toppt{181.66}{104.11}\finish{149.59}{192.11}}{$S=0.75\ \rightarrow\ 5.125$} &
\torcase{Insert a rhombus}{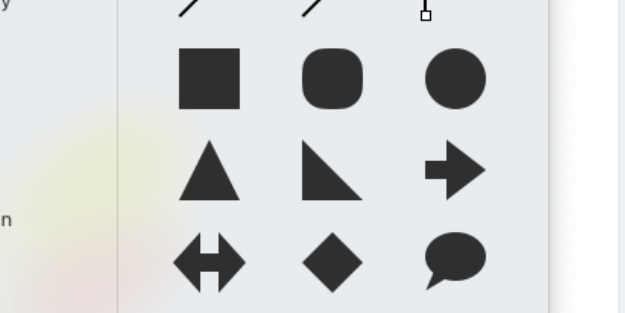}{\toppt{92.59}{101.09}\finish{161.91}{187.18}}{$S=0.75\ \rightarrow\ 4$} &
\torcase{View the oldest logs}{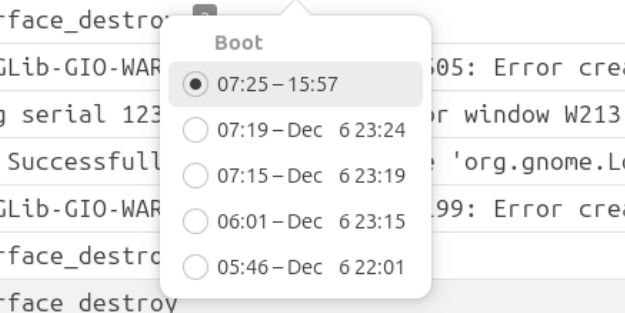}{\toppt{93.16}{104.1}\finish{88.56}{194.17}}{$S=0.375\ \rightarrow\ 1.125$} \\\noalign{\vskip 3pt}
\midrule
\raisebox{-2pt}{\resizebox{9pt}{!}{\tikz[x=1pt,y=1pt]{\startpt{0}{0}}}} Actor click $a$ &
\raisebox{-2pt}{\resizebox{9pt}{!}{\tikz[x=1pt,y=1pt]{\toppt{0}{0}}}} Best proposal $v$ &
\raisebox{-2pt}{\resizebox{9pt}{!}{\tikz[x=1pt,y=1pt]{\finish{0}{0}}}} Refined click \\
\end{tabular*}
\caption{Nine successful \textsc{Tor} decisions on ScreenSpot-Pro with GUI-Actor-7B (Qwen2.5). Instructions are paraphrased. In (a) and (b), $\Delta=S-s(a)$ compares the best proposal with the actor's original click. A tie or a gain of exactly $\delta=0.5$ preserves the original click. In (c), a score $S$ at or below $\tau=0.875$ triggers refinement. The arrows show the change in the top verifier score after the search.}
\label{fig:tor-examples}
\end{figure*}

\section{Inference Efficiency}\label{app:efficiency}

\subsection{Accuracy and Inference Cost}\label{app:cost}
At matched budgets, \textsc{Tor} gains 1.02 pp over random selection (Table~\ref{tab:efficiency-eight}). For the accuracies of Skip, \textsc{Tor}, and Always, denoted by $A_0,A_s,A_f$, the gain per search relative to Always is
\[
\mathrm{Relative\ efficiency}=\frac{A_s-A_0}{r(A_f-A_0)}.
\]
Here $r$ divides the number of searches by the number of eligible inputs. The reported refinement rate uses all 16,000 predictions. The 12 cases for which the actor returns an invalid click or no candidates contribute to accuracy but never require a search. A ratio of one indicates equal gains per search. Pooled across actors, \textsc{Tor} retains 57\% of the gain with 28\% of the searches.

\paragraph{Derivation of Equation~\ref{eq:tor-allocation}.}
To see this, start from the accuracy of skipping search on every input. Selecting $i$ adds $g_i/N$. Each eligible input has inclusion probability $\rho$ under uniform sampling, so subtracting the expected sum gives the first line. Centering $z$ gives the second, with covariance under the uniform distribution on $\mathcal E$.

For $0<k<m$, the covariance equals $\rho(1-\rho)(\bar g_1-\bar g_0)$, where $\bar g_j$ averages gains over inputs with $z_i=j$. Thus selective search beats a uniform allocation exactly when the selected inputs benefit more on average than the remaining eligible inputs. This is a property we can check by replaying both actions. The deployed policy observes only $S$ when it makes the search decision.

\subsection{Accuracy across Search Budgets}\label{app:budgets}
Figure~\ref{fig:refinement-budget-actors} compares searching in ascending order of score with uniform sampling. At $\tau=0.875$, search rates range from 13.70\% for Qwen2-7B to 57.95\% for ShowUI-2B.

\paragraph{Gains at a fixed budget.}
GUI-G$^2$-3B illustrates the difference. Searching the 599 selected cases yields 81 net corrections over the margin rule (13.52 pp within this group). Searching the remaining 1,394 eligible cases would add 27 net corrections (1.94 pp). Drawing 599 cases uniformly from these two groups would yield about 32 net corrections in expectation. The difference of about 49 correct clicks over 2,000 inputs explains the 2.43 pp gain.

Qwen2.5-7B shows why the advantage can also be small. Search yields 13 net corrections on 376 selected inputs (3.46 pp) and would yield 46 on the other 1,624 (2.83 pp). Both groups benefit by similar amounts, leaving little advantage for selecting one over the other.

\section{Qualitative Examples}\label{app:examples}

Figure~\ref{fig:tor-examples} shows how each decision works on ScreenSpot-Pro. The first two rows compare the original click with the best proposal. The third shows how the top score changes with search.

\paragraph{Trust.}
In the Snapshots example, the verifier gives both clicks a score of 2.25. For the workfile instruction, the top proposal scores 3.875 and the original click scores 3.375. Their gap equals the margin of 0.5, so \textsc{Tor} keeps the original click in both cases.

\paragraph{Override.}
For \emph{Apply the Normal style}, the verifier gives the actor's click a score of 1.375 and the best proposal a score of 2.75. Both scores exceed $\tau$, and the gap of 1.375 also exceeds $\delta$. The policy switches to the Normal style.

\paragraph{Refine.}
For \emph{Insert an icon in Word}, the best initial proposal scores only 0.75. This triggers a search before any comparison with the original click. The expanded pool contains a correct point with a score of 5.125. In the logs example, a smaller increase from 0.375 to 1.125 also recovers the target.

\clearpage
\section{API Routing at Matched Budgets}
\label{app:api-routing}

We request a single click on a normalized $[0,1000]^2$ grid. We set reasoning effort to \texttt{none} for GPT-6 Luna and GPT-6.1 Terra and \texttt{low} for GPT-6.2 Sol and GPT-6.3 Astra. Budgets count calls independently of token usage.

Tables~\ref{tab:api-sweep-all-marked}--\ref{tab:api-tau0500} summarize the threshold sweep and budget controls. Tables~\ref{tab:api-sweep-1-marked}--\ref{tab:api-sweep-8-marked} give the marked points in Figure~\ref{fig:api-tau-sweep} for each actor. Table~\ref{tab:api-datasets} reports results by benchmark.

\subsection{Replay protocol and results}
A weak set of local proposals may still contain useful evidence about when to ask another model for help. We test this by replacing Refine with one API call while keeping Trust and Override unchanged. Each of four API models sees the screenshot and instruction and predicts a click independently of the local actor. We collect one prediction per API model on each of the same 2,000 inputs and reuse it across all eight actors and both routing policies. When a policy delegates an input, it returns the API click directly.

\paragraph{Matching the call budget.}
For each actor, \textsc{Tor} delegates the $k$ eligible inputs with $S\leq\tau$. Random selects $k$ of the actor's $m$ eligible inputs uniformly without replacement. Both policies apply the local margin rule ($\delta=0.5$) to the remaining inputs. If $u_i$ is the API click, its gain over the local decision $p_{0,i}$ is
\[
g_i^{\mathrm{API}}=h_i(u_i)-h_i(p_{0,i}).
\]
Under Random, each eligible input has selection probability $k/m$. We use Equation~\ref{eq:tor-allocation} with $g_i^{\mathrm{API}}$ to compute the gain over Random's expected accuracy exactly.

\paragraph{Which calls help?}
At $\tau=0.875$, \textsc{Tor} delegates 28.14\% of predictions and outperforms Random for all 32 actor--API pairs (Table~\ref{tab:api-default}). Mean gains across actors range from 2.36 pp for GPT-6 Luna to 4.27 pp for GPT-6.3 Astra. On the 4,503 predictions selected for Astra, the API corrects 2,988 local errors and introduces 65 errors, for a net gain of 2,923 correct clicks. Random allocation yields about 2,240 net corrections in expectation. The difference of about 683 clicks over 16,000 predictions accounts for the increase from 46.02\% to 50.28\% accuracy.

One explanation is that the verifier directs more calls to benchmarks where the API has a larger advantage. We therefore match the call count separately for every actor and benchmark. The four gains remain positive at 2.16--3.72 pp, with all four 95\% confidence intervals above zero (Table~\ref{tab:api-matching}). The size of the effect varies across benchmarks. For Astra, selecting inputs within the same benchmark adds 0.69 pp on GUI-Primitives and 5.80 pp on WinDeskGround (Table~\ref{tab:api-datasets}).

\paragraph{Varying the budget.}
Figure~\ref{fig:api-tau-sweep} traces the effect of increasing $\tau$. For each API model the two curves start at 32.01\%, the accuracy of the local margin rule alone. With Astra, the advantage over Random grows from 3.17 pp at a 19.73\% call rate to 6.81 pp at 59.58\%, then narrows to 1.71 pp at 94.98\%. As the budget approaches full coverage, the two policies increasingly delegate the same inputs. Appendix~\ref{app:api-routing} reports results by actor and benchmark.

\clearpage

\begin{table*}[tp]
\centering
\small
\begin{tabular*}{\textwidth}{@{\extracolsep{\fill}}c@{}c@{}c@{}c@{}c@{}c@{}c@{}c@{}c@{}c@{}c@{}c@{}c@{}c@{}c@{}}
\toprule
 &  &  & \multicolumn{3}{c}{\textbf{GPT-6 Luna}} & \multicolumn{3}{c}{\textbf{GPT-6.1 Terra}} & \multicolumn{3}{c}{\textbf{GPT-6.2 Sol}} & \multicolumn{3}{c}{\textbf{GPT-6.3 Astra}} \\
\cmidrule(lr){4-6}\cmidrule(lr){7-9}\cmidrule(lr){10-12}\cmidrule(l){13-15}
\makebox[28.7pt][c]{$\phantom{-}\tau$} & \makebox[25.1pt][c]{Calls} & \makebox[34.2pt][c]{Rate (\%)} & \makebox[31.5pt][c]{Random} & \makebox[21pt][c]{\textbf{TOR}} & \makebox[24.1pt][c]{$\Delta$} & \makebox[31.5pt][c]{Random} & \makebox[21pt][c]{\textbf{TOR}} & \makebox[24.1pt][c]{$\Delta$} & \makebox[31.5pt][c]{Random} & \makebox[21pt][c]{\textbf{TOR}} & \makebox[24.1pt][c]{$\Delta$} & \makebox[31.5pt][c]{Random} & \makebox[21pt][c]{\textbf{TOR}} & \makebox[24.1pt][c]{$\Delta$} \\
\midrule
$-$4.000 & 0 & 0.00 & 32.01 & 32.01 & $0.00$ & 32.01 & 32.01 & $0.00$ & 32.01 & 32.01 & $0.00$ & 32.01 & 32.01 & $0.00$ \\
\cmidrule{1-15}
$-$0.500 & 801 & 5.01 & 33.26 & \textbf{34.13} & $+0.86$ & 34.34 & \textbf{35.37} & $+1.03$ & 34.54 & \textbf{35.55} & $+1.01$ & 34.74 & \textbf{35.76} & $+1.02$ \\
\phantom{$-$}0.000 & 1,693 & 10.58 & 34.50 & \textbf{35.94} & $+1.43$ & 36.77 & \textbf{38.66} & $+1.89$ & 37.21 & \textbf{39.04} & $+1.83$ & 37.63 & \textbf{39.65} & $+2.02$ \\
\phantom{$-$}0.250 & 2,335 & 14.59 & 35.33 & \textbf{36.98} & $+1.65$ & 38.46 & \textbf{40.74} & $+2.29$ & 39.06 & \textbf{41.29} & $+2.23$ & 39.63 & \textbf{42.18} & $+2.55$ \\
\phantom{$-$}0.500 & 3,156 & 19.73 & 36.27 & \textbf{38.29} & $+2.02$ & 40.50 & \textbf{43.23} & $+2.73$ & 41.31 & \textbf{44.06} & $+2.75$ & 42.09 & \textbf{45.26} & $+3.17$ \\
\phantom{$-$}0.750 & 4,064 & 25.40 & 37.27 & \textbf{39.54} & $+2.28$ & 42.72 & \textbf{46.03} & $+3.31$ & 43.76 & \textbf{47.11} & $+3.35$ & 44.76 & \textbf{48.82} & $+4.05$ \\
\bottomrule
\end{tabular*}
\caption{\textbf{Thresholds marked in Figure~\ref{fig:api-tau-sweep}.} Calls and rates are computed over 16,000 predictions per API model. We report mean accuracy (\%) and the gain $\Delta$ over Random in percentage points (pp), computed before rounding. Shading marks the default threshold.}
\label{tab:api-sweep-all-marked}
\end{table*}

\begin{table*}[tp]
\centering
\small
\begin{tabular*}{\textwidth}{@{\extracolsep{\fill}}l@{}c@{}c@{}c@{}c@{}c@{}c@{}c@{}c@{}c@{}c@{}c@{}c@{}c@{}}
\toprule
 &  & \multicolumn{3}{c}{\textbf{GPT-6 Luna}} & \multicolumn{3}{c}{\textbf{GPT-6.1 Terra}} & \multicolumn{3}{c}{\textbf{GPT-6.2 Sol}} & \multicolumn{3}{c}{\textbf{GPT-6.3 Astra}} \\
\cmidrule(lr){3-5}\cmidrule(lr){6-8}\cmidrule(lr){9-11}\cmidrule(l){12-14}
\textbf{Actor model} & \shortstack{Call rate\\(\%)} & Random & \textbf{TOR} & $\Delta$ & Random & \textbf{TOR} & $\Delta$ & Random & \textbf{TOR} & $\Delta$ & Random & \textbf{TOR} & $\Delta$ \\
\midrule
\multicolumn{14}{@{}l}{\textit{GUI-Actor models}} \\
Qwen2-2B & 15.60 & 36.98 & \textbf{38.25} & $+1.27$ & 40.32 & \textbf{42.50} & $+2.18$ & 40.96 & \textbf{43.55} & $+2.59$ & 41.58 & \textbf{44.80} & $+3.22$ \\
Qwen2-7B & 13.70 & 39.26 & \textbf{40.15} & $+0.89$ & 42.19 & \textbf{43.70} & $+1.51$ & 42.76 & \textbf{44.60} & $+1.84$ & 43.30 & \textbf{45.40} & $+2.10$ \\
Qwen2.5-3B & 15.65 & 39.89 & \textbf{41.75} & $+1.86$ & 43.25 & \textbf{45.65} & $+2.40$ & 43.89 & \textbf{46.25} & $+2.36$ & 44.51 & \textbf{47.45} & $+2.94$ \\
Qwen2.5-7B & 18.80 & 42.14 & \textbf{43.25} & $+1.11$ & 46.17 & \textbf{47.95} & $+1.78$ & 46.94 & \textbf{49.30} & $+2.36$ & 47.69 & \textbf{50.50} & $+2.81$ \\
\cmidrule{1-14}
\textit{Native mean} & 15.94 & 39.57 & \textbf{40.85} & $+1.28$ & 42.98 & \textbf{44.95} & $+1.97$ & 43.64 & \textbf{45.93} & $+2.29$ & 44.27 & \textbf{47.04} & $+2.77$ \\
\bottomrule
\end{tabular*}
\caption{\textbf{API routing at $\tau=0.875$.} Each actor uses the same 2,000 queries. TOR uses the API click when $S\leq\tau$ and the local gap rule ($\delta=0.5$) otherwise. Random matches the call count for each actor. We report accuracy (\%) and the gain $\Delta$ over Random in pp.}
\label{tab:api-default}
\end{table*}

\begin{table*}[tp]
\centering
\small
\setlength{\tabcolsep}{0pt}
\begin{tabular*}{\textwidth}{@{\extracolsep{\fill}}lc@{\hspace{.8em}}cc@{\hspace{.55em}}c@{\hspace{.8em}}cc@{\hspace{.55em}}c@{}}
\toprule
 & & \multicolumn{3}{@{}c@{\hspace{.8em}}}{\makebox[0pt][c]{\textbf{Matched by actor}}} & \multicolumn{3}{@{}c@{}}{\makebox[0pt][c]{\textbf{Matched by actor and benchmark}}} \\
\cmidrule(r{.8em}){3-5}\cmidrule{6-8}
\textbf{API model} & \textbf{TOR} & Random & $\Delta$ & 95\% CI & Random & $\Delta$ & 95\% CI \\
\midrule
GPT-6 Luna & \textbf{40.07} & 37.71 & $+2.36$ & [1.91, 2.81] & 37.91 & $+2.16$ & [1.74, 2.59] \\
GPT-6.1 Terra & \textbf{47.13} & 43.75 & $+3.38$ & [2.86, 3.90] & 44.20 & $+2.93$ & [2.44, 3.40] \\
GPT-6.2 Sol & \textbf{48.49} & 44.90 & $+3.58$ & [3.04, 4.12] & 45.38 & $+3.11$ & [2.61, 3.59] \\
GPT-6.3 Astra & \textbf{50.28} & 46.02 & $+4.27$ & [3.74, 4.78] & 46.56 & $+3.72$ & [3.24, 4.18] \\
\bottomrule
\end{tabular*}
\caption{\textbf{Sensitivity to budget matching.} We hold TOR fixed and match the random call count either per actor or per actor and benchmark. Accuracy (\%) averages over eight actors. The 95\% intervals for $\Delta$ (pp) use 10,000 paired bootstrap samples of 1,521 screenshots.}
\label{tab:api-matching}\end{table*}

\begin{table*}[tp]
\centering
\small
\begin{tabular*}{\textwidth}{@{\extracolsep{\fill}}l@{}c@{}c@{}c@{}c@{}c@{}c@{}c@{}c@{}c@{}c@{}c@{}c@{}c@{}}
\toprule
 &  & \multicolumn{3}{c}{\textbf{GPT-6 Luna}} & \multicolumn{3}{c}{\textbf{GPT-6.1 Terra}} & \multicolumn{3}{c}{\textbf{GPT-6.2 Sol}} & \multicolumn{3}{c}{\textbf{GPT-6.3 Astra}} \\
\cmidrule(lr){3-5}\cmidrule(lr){6-8}\cmidrule(lr){9-11}\cmidrule(l){12-14}
\textbf{Actor model} & \shortstack{Call rate\\(\%)} & Random & \textbf{TOR} & $\Delta$ & Random & \textbf{TOR} & $\Delta$ & Random & \textbf{TOR} & $\Delta$ & Random & \textbf{TOR} & $\Delta$ \\
\midrule
\multicolumn{14}{@{}l}{\textit{GUI-Actor models}} \\
Qwen2-2B & 9.30 & 36.24 & \textbf{37.15} & $+0.91$ & 38.23 & \textbf{39.70} & $+1.47$ & 38.61 & \textbf{40.25} & $+1.64$ & 38.98 & \textbf{41.00} & $+2.02$ \\
Qwen2-7B & 7.55 & 38.71 & \textbf{39.40} & $+0.69$ & 40.33 & \textbf{41.60} & $+1.27$ & 40.64 & \textbf{41.80} & $+1.16$ & 40.94 & \textbf{42.20} & $+1.26$ \\
Qwen2.5-3B & 8.70 & 39.32 & \textbf{40.70} & $+1.38$ & 41.18 & \textbf{42.40} & $+1.22$ & 41.54 & \textbf{42.70} & $+1.16$ & 41.88 & \textbf{43.25} & $+1.37$ \\
Qwen2.5-7B & 10.95 & 41.69 & \textbf{41.85} & $+0.16$ & 44.03 & \textbf{44.65} & $+0.62$ & 44.48 & \textbf{45.65} & $+1.17$ & 44.92 & \textbf{46.45} & $+1.53$ \\
\cmidrule{1-14}
\textit{Native mean} & 9.13 & 38.99 & \textbf{39.78} & $+0.79$ & 40.95 & \textbf{42.09} & $+1.14$ & 41.32 & \textbf{42.60} & $+1.28$ & 41.68 & \textbf{43.23} & $+1.54$ \\
\bottomrule
\end{tabular*}
\caption{\textbf{API routing at $\tau=0.500$.} The mean call rate is 19.73\% (3,156 calls across eight actors). Random matches the call count separately for each actor. We report accuracy (\%) and the gain $\Delta$ over Random in pp.}
\label{tab:api-tau0500}
\end{table*}

\clearpage

\begin{table*}[tp]
\centering
\small
\begin{tabular*}{\textwidth}{@{\extracolsep{\fill}}c@{}c@{}c@{}c@{}c@{}c@{}c@{}c@{}c@{}c@{}c@{}c@{}c@{}c@{}c@{}}
\toprule
 &  &  & \multicolumn{3}{c}{\textbf{GPT-6 Luna}} & \multicolumn{3}{c}{\textbf{GPT-6.1 Terra}} & \multicolumn{3}{c}{\textbf{GPT-6.2 Sol}} & \multicolumn{3}{c}{\textbf{GPT-6.3 Astra}} \\
\cmidrule(lr){4-6}\cmidrule(lr){7-9}\cmidrule(lr){10-12}\cmidrule(l){13-15}
\makebox[28.7pt][c]{$\phantom{-}\tau$} & \makebox[25.1pt][c]{Calls} & \makebox[34.2pt][c]{Rate (\%)} & \makebox[31.5pt][c]{Random} & \makebox[21pt][c]{\textbf{TOR}} & \makebox[24.1pt][c]{$\Delta$} & \makebox[31.5pt][c]{Random} & \makebox[21pt][c]{\textbf{TOR}} & \makebox[24.1pt][c]{$\Delta$} & \makebox[31.5pt][c]{Random} & \makebox[21pt][c]{\textbf{TOR}} & \makebox[24.1pt][c]{$\Delta$} & \makebox[31.5pt][c]{Random} & \makebox[21pt][c]{\textbf{TOR}} & \makebox[24.1pt][c]{$\Delta$} \\
\midrule
$-$4.000 & 0 & 0.00 & 35.15 & 35.15 & $0.00$ & 35.15 & 35.15 & $0.00$ & 35.15 & 35.15 & $0.00$ & 35.15 & 35.15 & $0.00$ \\
\cmidrule{1-15}
$-$0.500 & 16 & 0.80 & 35.24 & \textbf{35.35} & $+0.11$ & 35.42 & \textbf{35.45} & $+0.03$ & 35.45 & \textbf{35.60} & $+0.15$ & 35.48 & \textbf{35.55} & $+0.07$ \\
\phantom{$-$}0.000 & 51 & 2.55 & 35.45 & \textbf{36.00} & $+0.55$ & 36.00 & \textbf{36.55} & $+0.55$ & 36.10 & \textbf{36.80} & $+0.70$ & 36.20 & \textbf{37.05} & $+0.85$ \\
\phantom{$-$}0.250 & 100 & 5.00 & 35.74 & \textbf{36.10} & $+0.37$ & 36.81 & \textbf{37.75} & $+0.94$ & 37.01 & \textbf{38.00} & $+0.99$ & 37.21 & \textbf{38.40} & $+1.19$ \\
\phantom{$-$}0.500 & 186 & 9.30 & 36.24 & \textbf{37.15} & $+0.91$ & 38.23 & \textbf{39.70} & $+1.47$ & 38.61 & \textbf{40.25} & $+1.64$ & 38.98 & \textbf{41.00} & $+2.02$ \\
\phantom{$-$}0.750 & 276 & 13.80 & 36.76 & \textbf{37.95} & $+1.19$ & 39.72 & \textbf{41.80} & $+2.08$ & 40.29 & \textbf{42.80} & $+2.51$ & 40.84 & \textbf{43.85} & $+3.01$ \\
\bottomrule
\end{tabular*}
\caption{\textbf{API routing for Qwen2-2B.} We use the marked thresholds in Figure~\ref{fig:api-tau-sweep}. Calls and rates cover 2,000 queries. We report accuracy (\%) and the gain $\Delta$ over Random in pp. Shading marks the default.}
\label{tab:api-sweep-1-marked}
\end{table*}

\begin{table*}[tp]
\centering
\small
\begin{tabular*}{\textwidth}{@{\extracolsep{\fill}}c@{}c@{}c@{}c@{}c@{}c@{}c@{}c@{}c@{}c@{}c@{}c@{}c@{}c@{}c@{}}
\toprule
 &  &  & \multicolumn{3}{c}{\textbf{GPT-6 Luna}} & \multicolumn{3}{c}{\textbf{GPT-6.1 Terra}} & \multicolumn{3}{c}{\textbf{GPT-6.2 Sol}} & \multicolumn{3}{c}{\textbf{GPT-6.3 Astra}} \\
\cmidrule(lr){4-6}\cmidrule(lr){7-9}\cmidrule(lr){10-12}\cmidrule(l){13-15}
\makebox[28.7pt][c]{$\phantom{-}\tau$} & \makebox[25.1pt][c]{Calls} & \makebox[34.2pt][c]{Rate (\%)} & \makebox[31.5pt][c]{Random} & \makebox[21pt][c]{\textbf{TOR}} & \makebox[24.1pt][c]{$\Delta$} & \makebox[31.5pt][c]{Random} & \makebox[21pt][c]{\textbf{TOR}} & \makebox[24.1pt][c]{$\Delta$} & \makebox[31.5pt][c]{Random} & \makebox[21pt][c]{\textbf{TOR}} & \makebox[24.1pt][c]{$\Delta$} & \makebox[31.5pt][c]{Random} & \makebox[21pt][c]{\textbf{TOR}} & \makebox[24.1pt][c]{$\Delta$} \\
\midrule
$-$4.000 & 0 & 0.00 & 38.05 & 38.05 & $0.00$ & 38.05 & 38.05 & $0.00$ & 38.05 & 38.05 & $0.00$ & 38.05 & 38.05 & $0.00$ \\
\cmidrule{1-15}
$-$0.500 & 13 & 0.65 & 38.11 & \textbf{38.35} & $+0.24$ & 38.25 & \textbf{38.35} & $+0.10$ & 38.27 & \textbf{38.40} & $+0.13$ & 38.30 & \textbf{38.45} & $+0.15$ \\
\phantom{$-$}0.000 & 48 & 2.40 & 38.26 & \textbf{38.65} & $+0.39$ & 38.78 & \textbf{39.25} & $+0.47$ & 38.87 & \textbf{39.10} & $+0.23$ & 38.97 & \textbf{39.45} & $+0.48$ \\
\phantom{$-$}0.250 & 85 & 4.25 & 38.42 & \textbf{38.85} & $+0.43$ & 39.34 & \textbf{40.00} & $+0.66$ & 39.51 & \textbf{40.20} & $+0.69$ & 39.68 & \textbf{40.55} & $+0.87$ \\
\phantom{$-$}0.500 & 151 & 7.55 & 38.71 & \textbf{39.40} & $+0.69$ & 40.33 & \textbf{41.60} & $+1.27$ & 40.64 & \textbf{41.80} & $+1.16$ & 40.94 & \textbf{42.20} & $+1.26$ \\
\phantom{$-$}0.750 & 226 & 11.30 & 39.04 & \textbf{39.85} & $+0.81$ & 41.47 & \textbf{43.30} & $+1.83$ & 41.93 & \textbf{43.70} & $+1.77$ & 42.38 & \textbf{44.50} & $+2.12$ \\
\bottomrule
\end{tabular*}
\caption{\textbf{API routing for Qwen2-7B.} We use the marked thresholds in Figure~\ref{fig:api-tau-sweep}. Calls and rates cover 2,000 queries. We report accuracy (\%) and the gain $\Delta$ over Random in pp. Shading marks the default.}
\label{tab:api-sweep-2-marked}
\end{table*}

\begin{table*}[tp]
\centering
\small
\begin{tabular*}{\textwidth}{@{\extracolsep{\fill}}c@{}c@{}c@{}c@{}c@{}c@{}c@{}c@{}c@{}c@{}c@{}c@{}c@{}c@{}c@{}}
\toprule
 &  &  & \multicolumn{3}{c}{\textbf{GPT-6 Luna}} & \multicolumn{3}{c}{\textbf{GPT-6.1 Terra}} & \multicolumn{3}{c}{\textbf{GPT-6.2 Sol}} & \multicolumn{3}{c}{\textbf{GPT-6.3 Astra}} \\
\cmidrule(lr){4-6}\cmidrule(lr){7-9}\cmidrule(lr){10-12}\cmidrule(l){13-15}
\makebox[28.7pt][c]{$\phantom{-}\tau$} & \makebox[25.1pt][c]{Calls} & \makebox[34.2pt][c]{Rate (\%)} & \makebox[31.5pt][c]{Random} & \makebox[21pt][c]{\textbf{TOR}} & \makebox[24.1pt][c]{$\Delta$} & \makebox[31.5pt][c]{Random} & \makebox[21pt][c]{\textbf{TOR}} & \makebox[24.1pt][c]{$\Delta$} & \makebox[31.5pt][c]{Random} & \makebox[21pt][c]{\textbf{TOR}} & \makebox[24.1pt][c]{$\Delta$} & \makebox[31.5pt][c]{Random} & \makebox[21pt][c]{\textbf{TOR}} & \makebox[24.1pt][c]{$\Delta$} \\
\midrule
$-$4.000 & 0 & 0.00 & 38.60 & 38.60 & $0.00$ & 38.60 & 38.60 & $0.00$ & 38.60 & 38.60 & $0.00$ & 38.60 & 38.60 & $0.00$ \\
\cmidrule{1-15}
$-$0.500 & 14 & 0.70 & 38.66 & \textbf{38.95} & $+0.29$ & 38.81 & \textbf{39.10} & $+0.29$ & 38.84 & \textbf{39.10} & $+0.26$ & 38.86 & \textbf{39.10} & $+0.24$ \\
\phantom{$-$}0.000 & 50 & 2.50 & 38.81 & \textbf{39.20} & $+0.39$ & 39.34 & \textbf{39.70} & $+0.36$ & 39.45 & \textbf{40.15} & $+0.71$ & 39.54 & \textbf{40.10} & $+0.56$ \\
\phantom{$-$}0.250 & 88 & 4.40 & 38.96 & \textbf{39.65} & $+0.69$ & 39.91 & \textbf{40.65} & $+0.74$ & 40.09 & \textbf{41.20} & $+1.11$ & 40.26 & \textbf{41.25} & $+0.99$ \\
\phantom{$-$}0.500 & 174 & 8.70 & 39.32 & \textbf{40.70} & $+1.38$ & 41.18 & \textbf{42.40} & $+1.22$ & 41.54 & \textbf{42.70} & $+1.16$ & 41.88 & \textbf{43.25} & $+1.37$ \\
\phantom{$-$}0.750 & 257 & 12.85 & 39.66 & \textbf{41.40} & $+1.74$ & 42.42 & \textbf{44.50} & $+2.08$ & 42.94 & \textbf{44.85} & $+1.91$ & 43.45 & \textbf{45.85} & $+2.40$ \\
\bottomrule
\end{tabular*}
\caption{\textbf{API routing for Qwen2.5-3B.} We use the marked thresholds in Figure~\ref{fig:api-tau-sweep}. Calls and rates cover 2,000 queries. We report accuracy (\%) and the gain $\Delta$ over Random in pp. Shading marks the default.}
\label{tab:api-sweep-3-marked}
\end{table*}

\begin{table*}[tp]
\centering
\small
\begin{tabular*}{\textwidth}{@{\extracolsep{\fill}}c@{}c@{}c@{}c@{}c@{}c@{}c@{}c@{}c@{}c@{}c@{}c@{}c@{}c@{}c@{}}
\toprule
 &  &  & \multicolumn{3}{c}{\textbf{GPT-6 Luna}} & \multicolumn{3}{c}{\textbf{GPT-6.1 Terra}} & \multicolumn{3}{c}{\textbf{GPT-6.2 Sol}} & \multicolumn{3}{c}{\textbf{GPT-6.3 Astra}} \\
\cmidrule(lr){4-6}\cmidrule(lr){7-9}\cmidrule(lr){10-12}\cmidrule(l){13-15}
\makebox[28.7pt][c]{$\phantom{-}\tau$} & \makebox[25.1pt][c]{Calls} & \makebox[34.2pt][c]{Rate (\%)} & \makebox[31.5pt][c]{Random} & \makebox[21pt][c]{\textbf{TOR}} & \makebox[24.1pt][c]{$\Delta$} & \makebox[31.5pt][c]{Random} & \makebox[21pt][c]{\textbf{TOR}} & \makebox[24.1pt][c]{$\Delta$} & \makebox[31.5pt][c]{Random} & \makebox[21pt][c]{\textbf{TOR}} & \makebox[24.1pt][c]{$\Delta$} & \makebox[31.5pt][c]{Random} & \makebox[21pt][c]{\textbf{TOR}} & \makebox[24.1pt][c]{$\Delta$} \\
\midrule
$-$4.000 & 0 & 0.00 & 41.05 & 41.05 & $0.00$ & 41.05 & 41.05 & $0.00$ & 41.05 & 41.05 & $0.00$ & 41.05 & 41.05 & $0.00$ \\
\cmidrule{1-15}
$-$0.500 & 36 & 1.80 & \textbf{41.15} & 41.05 & $-0.10$ & \textbf{41.54} & 41.50 & $-0.04$ & 41.61 & \textbf{41.70} & $+0.09$ & 41.69 & \textbf{41.70} & $+0.01$ \\
\phantom{$-$}0.000 & 94 & 4.70 & 41.32 & \textbf{41.45} & $+0.13$ & 42.33 & \textbf{42.40} & $+0.07$ & 42.52 & \textbf{42.60} & $+0.08$ & 42.71 & \textbf{43.00} & $+0.29$ \\
\phantom{$-$}0.250 & 141 & 7.05 & 41.46 & \textbf{41.55} & $+0.09$ & 42.97 & \textbf{43.30} & $+0.33$ & 43.26 & \textbf{43.65} & $+0.39$ & 43.54 & \textbf{44.30} & $+0.76$ \\
\phantom{$-$}0.500 & 219 & 10.95 & 41.69 & \textbf{41.85} & $+0.16$ & 44.03 & \textbf{44.65} & $+0.62$ & 44.48 & \textbf{45.65} & $+1.17$ & 44.92 & \textbf{46.45} & $+1.53$ \\
\phantom{$-$}0.750 & 321 & 16.05 & 41.98 & \textbf{42.70} & $+0.72$ & 45.42 & \textbf{47.05} & $+1.63$ & 46.08 & \textbf{48.15} & $+2.07$ & 46.72 & \textbf{49.45} & $+2.73$ \\
\bottomrule
\end{tabular*}
\caption{\textbf{API routing for Qwen2.5-7B.} We use the marked thresholds in Figure~\ref{fig:api-tau-sweep}. Calls and rates cover 2,000 queries. We report accuracy (\%) and the gain $\Delta$ over Random in pp. Shading marks the default.}
\label{tab:api-sweep-4-marked}
\end{table*}

\begin{table*}[tp]
\centering
\small
\begin{tabular*}{\textwidth}{@{\extracolsep{\fill}}c@{}c@{}c@{}c@{}c@{}c@{}c@{}c@{}c@{}c@{}c@{}c@{}c@{}c@{}c@{}}
\toprule
 &  &  & \multicolumn{3}{c}{\textbf{GPT-6 Luna}} & \multicolumn{3}{c}{\textbf{GPT-6.1 Terra}} & \multicolumn{3}{c}{\textbf{GPT-6.2 Sol}} & \multicolumn{3}{c}{\textbf{GPT-6.3 Astra}} \\
\cmidrule(lr){4-6}\cmidrule(lr){7-9}\cmidrule(lr){10-12}\cmidrule(l){13-15}
\makebox[28.7pt][c]{$\phantom{-}\tau$} & \makebox[25.1pt][c]{Calls} & \makebox[34.2pt][c]{Rate (\%)} & \makebox[31.5pt][c]{Random} & \makebox[21pt][c]{\textbf{TOR}} & \makebox[24.1pt][c]{$\Delta$} & \makebox[31.5pt][c]{Random} & \makebox[21pt][c]{\textbf{TOR}} & \makebox[24.1pt][c]{$\Delta$} & \makebox[31.5pt][c]{Random} & \makebox[21pt][c]{\textbf{TOR}} & \makebox[24.1pt][c]{$\Delta$} & \makebox[31.5pt][c]{Random} & \makebox[21pt][c]{\textbf{TOR}} & \makebox[24.1pt][c]{$\Delta$} \\
\midrule
$-$4.000 & 0 & 0.00 & 14.60 & 14.60 & $0.00$ & 14.60 & 14.60 & $0.00$ & 14.60 & 14.60 & $0.00$ & 14.60 & 14.60 & $0.00$ \\
\cmidrule{1-15}
$-$0.500 & 360 & 18.00 & 20.41 & \textbf{24.05} & $+3.65$ & 24.27 & \textbf{28.00} & $+3.73$ & 25.00 & \textbf{28.80} & $+3.80$ & 25.72 & \textbf{29.45} & $+3.74$ \\
\phantom{$-$}0.000 & 606 & 30.30 & 24.37 & \textbf{29.00} & $+4.63$ & 30.87 & \textbf{36.05} & $+5.18$ & 32.11 & \textbf{37.35} & $+5.24$ & 33.31 & \textbf{38.70} & $+5.39$ \\
\phantom{$-$}0.250 & 765 & 38.25 & 26.94 & \textbf{31.85} & $+4.91$ & 35.14 & \textbf{40.95} & $+5.81$ & 36.71 & \textbf{42.60} & $+5.89$ & 38.22 & \textbf{44.65} & $+6.43$ \\
\phantom{$-$}0.500 & 934 & 46.70 & 29.66 & \textbf{34.70} & $+5.04$ & 39.68 & \textbf{45.50} & $+5.82$ & 41.59 & \textbf{47.55} & $+5.96$ & 43.44 & \textbf{50.10} & $+6.66$ \\
\phantom{$-$}0.750 & 1,102 & 55.10 & 32.37 & \textbf{37.20} & $+4.83$ & 44.19 & \textbf{50.25} & $+6.06$ & 46.45 & \textbf{52.55} & $+6.10$ & 48.62 & \textbf{55.45} & $+6.83$ \\
\bottomrule
\end{tabular*}
\caption{\textbf{API routing for ShowUI-2B.} We use the marked thresholds in Figure~\ref{fig:api-tau-sweep}. Calls and rates cover 2,000 queries. We report accuracy (\%) and the gain $\Delta$ over Random in pp. Shading marks the default.}
\label{tab:api-sweep-5-marked}
\end{table*}

\begin{table*}[tp]
\centering
\small
\begin{tabular*}{\textwidth}{@{\extracolsep{\fill}}c@{}c@{}c@{}c@{}c@{}c@{}c@{}c@{}c@{}c@{}c@{}c@{}c@{}c@{}c@{}}
\toprule
 &  &  & \multicolumn{3}{c}{\textbf{GPT-6 Luna}} & \multicolumn{3}{c}{\textbf{GPT-6.1 Terra}} & \multicolumn{3}{c}{\textbf{GPT-6.2 Sol}} & \multicolumn{3}{c}{\textbf{GPT-6.3 Astra}} \\
\cmidrule(lr){4-6}\cmidrule(lr){7-9}\cmidrule(lr){10-12}\cmidrule(l){13-15}
\makebox[28.7pt][c]{$\phantom{-}\tau$} & \makebox[25.1pt][c]{Calls} & \makebox[34.2pt][c]{Rate (\%)} & \makebox[31.5pt][c]{Random} & \makebox[21pt][c]{\textbf{TOR}} & \makebox[24.1pt][c]{$\Delta$} & \makebox[31.5pt][c]{Random} & \makebox[21pt][c]{\textbf{TOR}} & \makebox[24.1pt][c]{$\Delta$} & \makebox[31.5pt][c]{Random} & \makebox[21pt][c]{\textbf{TOR}} & \makebox[24.1pt][c]{$\Delta$} & \makebox[31.5pt][c]{Random} & \makebox[21pt][c]{\textbf{TOR}} & \makebox[24.1pt][c]{$\Delta$} \\
\midrule
$-$4.000 & 0 & 0.00 & 15.20 & 15.20 & $0.00$ & 15.20 & 15.20 & $0.00$ & 15.20 & 15.20 & $0.00$ & 15.20 & 15.20 & $0.00$ \\
\cmidrule{1-15}
$-$0.500 & 186 & 9.30 & 18.14 & \textbf{19.80} & $+1.66$ & 20.14 & \textbf{22.05} & $+1.91$ & 20.52 & \textbf{22.25} & $+1.73$ & 20.89 & \textbf{22.60} & $+1.71$ \\
\phantom{$-$}0.000 & 446 & 22.30 & 22.25 & \textbf{25.00} & $+2.75$ & 27.04 & \textbf{31.20} & $+4.16$ & 27.95 & \textbf{31.90} & $+3.95$ & 28.83 & \textbf{32.85} & $+4.02$ \\
\phantom{$-$}0.250 & 603 & 30.15 & 24.73 & \textbf{28.25} & $+3.52$ & 31.20 & \textbf{35.90} & $+4.70$ & 32.44 & \textbf{36.85} & $+4.41$ & 33.63 & \textbf{38.05} & $+4.42$ \\
\phantom{$-$}0.500 & 763 & 38.15 & 27.26 & \textbf{31.50} & $+4.24$ & 35.45 & \textbf{40.80} & $+5.35$ & 37.01 & \textbf{42.05} & $+5.04$ & 38.52 & \textbf{43.45} & $+4.93$ \\
\phantom{$-$}0.750 & 933 & 46.65 & 29.95 & \textbf{34.15} & $+4.20$ & 39.96 & \textbf{45.55} & $+5.59$ & 41.87 & \textbf{47.00} & $+5.13$ & 43.72 & \textbf{49.00} & $+5.28$ \\
\bottomrule
\end{tabular*}
\caption{\textbf{API routing for OS-Atlas-4B.} We use the marked thresholds in Figure~\ref{fig:api-tau-sweep}. Calls and rates cover 2,000 queries. We report accuracy (\%) and the gain $\Delta$ over Random in pp. Shading marks the default.}
\label{tab:api-sweep-6-marked}
\end{table*}

\begin{table*}[tp]
\centering
\small
\begin{tabular*}{\textwidth}{@{\extracolsep{\fill}}c@{}c@{}c@{}c@{}c@{}c@{}c@{}c@{}c@{}c@{}c@{}c@{}c@{}c@{}c@{}}
\toprule
 &  &  & \multicolumn{3}{c}{\textbf{GPT-6 Luna}} & \multicolumn{3}{c}{\textbf{GPT-6.1 Terra}} & \multicolumn{3}{c}{\textbf{GPT-6.2 Sol}} & \multicolumn{3}{c}{\textbf{GPT-6.3 Astra}} \\
\cmidrule(lr){4-6}\cmidrule(lr){7-9}\cmidrule(lr){10-12}\cmidrule(l){13-15}
\makebox[28.7pt][c]{$\phantom{-}\tau$} & \makebox[25.1pt][c]{Calls} & \makebox[34.2pt][c]{Rate (\%)} & \makebox[31.5pt][c]{Random} & \makebox[21pt][c]{\textbf{TOR}} & \makebox[24.1pt][c]{$\Delta$} & \makebox[31.5pt][c]{Random} & \makebox[21pt][c]{\textbf{TOR}} & \makebox[24.1pt][c]{$\Delta$} & \makebox[31.5pt][c]{Random} & \makebox[21pt][c]{\textbf{TOR}} & \makebox[24.1pt][c]{$\Delta$} & \makebox[31.5pt][c]{Random} & \makebox[21pt][c]{\textbf{TOR}} & \makebox[24.1pt][c]{$\Delta$} \\
\midrule
$-$4.000 & 0 & 0.00 & 34.05 & 34.05 & $0.00$ & 34.05 & 34.05 & $0.00$ & 34.05 & 34.05 & $0.00$ & 34.05 & 34.05 & $0.00$ \\
\cmidrule{1-15}
$-$0.500 & 105 & 5.25 & 34.72 & \textbf{35.70} & $+0.98$ & 35.85 & \textbf{37.45} & $+1.60$ & 36.06 & \textbf{37.60} & $+1.54$ & 36.27 & \textbf{38.10} & $+1.83$ \\
\phantom{$-$}0.000 & 245 & 12.25 & 35.61 & \textbf{37.65} & $+2.04$ & 38.24 & \textbf{41.05} & $+2.81$ & 38.75 & \textbf{41.40} & $+2.65$ & 39.23 & \textbf{42.55} & $+3.32$ \\
\phantom{$-$}0.250 & 326 & 16.30 & 36.13 & \textbf{38.55} & $+2.42$ & 39.63 & \textbf{42.80} & $+3.17$ & 40.30 & \textbf{43.25} & $+2.95$ & 40.94 & \textbf{44.85} & $+3.91$ \\
\phantom{$-$}0.500 & 420 & 21.00 & 36.73 & \textbf{39.60} & $+2.87$ & 41.24 & \textbf{45.10} & $+3.86$ & 42.10 & \textbf{46.05} & $+3.95$ & 42.93 & \textbf{47.90} & $+4.97$ \\
\phantom{$-$}0.750 & 534 & 26.70 & 37.45 & \textbf{40.90} & $+3.45$ & 43.19 & \textbf{47.90} & $+4.71$ & 44.29 & \textbf{49.05} & $+4.76$ & 45.34 & \textbf{51.65} & $+6.31$ \\
\bottomrule
\end{tabular*}
\caption{\textbf{API routing for GUI-G$^{2}$-3B.} We use the marked thresholds in Figure~\ref{fig:api-tau-sweep}. Calls and rates cover 2,000 queries. We report accuracy (\%) and the gain $\Delta$ over Random in pp. Shading marks the default.}
\label{tab:api-sweep-7-marked}
\end{table*}

\begin{table*}[tp]
\centering
\small
\begin{tabular*}{\textwidth}{@{\extracolsep{\fill}}c@{}c@{}c@{}c@{}c@{}c@{}c@{}c@{}c@{}c@{}c@{}c@{}c@{}c@{}c@{}}
\toprule
 &  &  & \multicolumn{3}{c}{\textbf{GPT-6 Luna}} & \multicolumn{3}{c}{\textbf{GPT-6.1 Terra}} & \multicolumn{3}{c}{\textbf{GPT-6.2 Sol}} & \multicolumn{3}{c}{\textbf{GPT-6.3 Astra}} \\
\cmidrule(lr){4-6}\cmidrule(lr){7-9}\cmidrule(lr){10-12}\cmidrule(l){13-15}
\makebox[28.7pt][c]{$\phantom{-}\tau$} & \makebox[25.1pt][c]{Calls} & \makebox[34.2pt][c]{Rate (\%)} & \makebox[31.5pt][c]{Random} & \makebox[21pt][c]{\textbf{TOR}} & \makebox[24.1pt][c]{$\Delta$} & \makebox[31.5pt][c]{Random} & \makebox[21pt][c]{\textbf{TOR}} & \makebox[24.1pt][c]{$\Delta$} & \makebox[31.5pt][c]{Random} & \makebox[21pt][c]{\textbf{TOR}} & \makebox[24.1pt][c]{$\Delta$} & \makebox[31.5pt][c]{Random} & \makebox[21pt][c]{\textbf{TOR}} & \makebox[24.1pt][c]{$\Delta$} \\
\midrule
$-$4.000 & 0 & 0.00 & 39.40 & 39.40 & $0.00$ & 39.40 & 39.40 & $0.00$ & 39.40 & 39.40 & $0.00$ & 39.40 & 39.40 & $0.00$ \\
\cmidrule{1-15}
$-$0.500 & 71 & 3.55 & 39.66 & \textbf{39.75} & $+0.09$ & 40.42 & \textbf{41.05} & $+0.63$ & 40.57 & \textbf{40.95} & $+0.38$ & 40.71 & \textbf{41.10} & $+0.39$ \\
\phantom{$-$}0.000 & 153 & 7.65 & 39.96 & \textbf{40.55} & $+0.59$ & 41.60 & \textbf{43.10} & $+1.50$ & 41.92 & \textbf{43.00} & $+1.08$ & 42.22 & \textbf{43.50} & $+1.28$ \\
\phantom{$-$}0.250 & 227 & 11.35 & 40.24 & \textbf{41.00} & $+0.76$ & 42.67 & \textbf{44.60} & $+1.93$ & 43.14 & \textbf{44.55} & $+1.41$ & 43.59 & \textbf{45.40} & $+1.81$ \\
\phantom{$-$}0.500 & 309 & 15.45 & 40.54 & \textbf{41.40} & $+0.86$ & 43.85 & \textbf{46.05} & $+2.20$ & 44.49 & \textbf{46.45} & $+1.96$ & 45.10 & \textbf{47.70} & $+2.60$ \\
\phantom{$-$}0.750 & 415 & 20.75 & 40.93 & \textbf{42.20} & $+1.27$ & 45.38 & \textbf{47.85} & $+2.47$ & 46.23 & \textbf{48.80} & $+2.57$ & 47.05 & \textbf{50.80} & $+3.75$ \\
\bottomrule
\end{tabular*}
\caption{\textbf{API routing for UI-TARS-1.5-7B.} We use the marked thresholds in Figure~\ref{fig:api-tau-sweep}. Calls and rates cover 2,000 queries. We report accuracy (\%) and the gain $\Delta$ over Random in pp. Shading marks the default.}
\label{tab:api-sweep-8-marked}
\end{table*}

\clearpage

\begin{table*}[tp]
\centering
\small
\begin{tabular*}{\textwidth}{@{\extracolsep{\fill}}l@{}c@{}c@{}c@{}c@{}c@{}c@{}c@{}c@{}c@{}c@{}c@{}c@{}c@{}}
\toprule
 &  & \multicolumn{3}{c}{\textbf{GPT-6 Luna}} & \multicolumn{3}{c}{\textbf{GPT-6.1 Terra}} & \multicolumn{3}{c}{\textbf{GPT-6.2 Sol}} & \multicolumn{3}{c}{\textbf{GPT-6.3 Astra}} \\
\cmidrule(lr){3-5}\cmidrule(lr){6-8}\cmidrule(lr){9-11}\cmidrule(l){12-14}
\textbf{Actor model} & Calls & Random & \textbf{TOR} & $\Delta$ & Random & \textbf{TOR} & $\Delta$ & Random & \textbf{TOR} & $\Delta$ & Random & \textbf{TOR} & $\Delta$ \\
\midrule
\multicolumn{14}{@{}l}{\textit{ScreenSpot-Pro}} \\
Qwen2-2B & 55 & 39.88 & \textbf{41.40} & $+1.52$ & 43.73 & \textbf{46.60} & $+2.87$ & 43.95 & \textbf{47.00} & $+3.05$ & 44.43 & \textbf{47.60} & $+3.17$ \\
Qwen2-7B & 45 & 46.01 & \textbf{47.40} & $+1.39$ & 49.16 & \textbf{52.20} & $+3.04$ & 49.34 & \textbf{51.80} & $+2.46$ & 49.74 & \textbf{52.40} & $+2.66$ \\
Qwen2.5-3B & 63 & 44.08 & \textbf{47.40} & $+3.32$ & 48.49 & \textbf{53.20} & $+4.71$ & 48.74 & \textbf{53.80} & $+5.06$ & 49.30 & \textbf{54.60} & $+5.30$ \\
Qwen2.5-7B & 48 & 49.84 & \textbf{51.40} & $+1.56$ & 53.20 & \textbf{54.40} & $+1.20$ & 53.39 & \textbf{55.80} & $+2.41$ & 53.81 & \textbf{56.20} & $+2.39$ \\
ShowUI-2B & 290 & 34.49 & \textbf{36.60} & $+2.11$ & 54.79 & \textbf{60.00} & $+5.21$ & 55.95 & \textbf{60.20} & $+4.25$ & 58.50 & \textbf{63.80} & $+5.30$ \\
\bottomrule
\end{tabular*}
\caption{\textbf{API routing by benchmark at $\tau=0.875$.} Each actor is evaluated on 500 examples per benchmark. Random matches the call count for each actor and benchmark. Overall reports total calls and mean accuracy (\%) across eight actors. Bold marks the higher accuracy. $\Delta$ gives the gain over Random in pp.}
\label{tab:api-datasets}
\end{table*}

\end{document}